\documentclass[11pt]{article}

\usepackage[a4paper,margin=1in]{geometry}
\usepackage[utf8]{inputenc}
\usepackage[T1]{fontenc}
\usepackage{lmodern}
\usepackage{microtype}
\usepackage{amsmath,amssymb,amsfonts,amsthm,mathtools}
\usepackage{bm}
\usepackage{graphicx}
\usepackage{booktabs}
\usepackage{enumitem}
\usepackage{xcolor}
\usepackage{hyperref}
\usepackage[nameinlink,capitalize]{cleveref}
\usepackage{authblk}
\usepackage{tikz}
\newcommand{\figfont}{\fontfamily{DejaVuSans-TLF}\fontsize{9}{11}\selectfont}
\usepackage[style=numeric-comp,natbib=true,doi=false,isbn=false,url=false, maxbibnames=99]{biblatex}
\usepackage{todonotes}
\hypersetup{
  colorlinks=true,
  linkcolor=blue!50!black,
  citecolor=blue!50!black,
  urlcolor=blue!50!black
}

\title{When Independent Noise Outranks Correlated Signal: Max-Selection Bias in Random Forests}
\author{Alison Durst}
\author{Benedikt Fr\"ohlich}
\author{Merle Behr}
\affil{Faculty of Informatics and Data Science, University of Regensburg, Germany\newline
\texttt{alison.durst@ur.de}, \texttt{benedikt.froehlich@ur.de}, \texttt{merle.behr@ur.de}}
\date{December 23, 2026}

\newtheorem{theorem}{Theorem}
\newtheorem{lemma}[theorem]{Lemma}
\newtheorem{proposition}[theorem]{Proposition}

\theoremstyle{definition}

\newtheorem{assumption}{Assumption}
\newtheorem{example}{Example}
\theoremstyle{remark}
\newtheorem{remark}{Remark}

\newcommand{\R}{\mathbb{R}}

\newcommand{\E}{\mathbb{E}}
\newcommand{\PP}{\mathbb{P}}
\newcommand{\Pb}{\mathbb{P}}
\newcommand{\1}{\mathbf{1}}
\newcommand{\Var}{\operatorname{Var}}
\newcommand{\Cov}{\operatorname{Cov}}
\newcommand{\Corr}{\operatorname{Corr}}
\newcommand{\MDI}{\operatorname{MDI}}

\newcommand{\pto}{\xrightarrow{\;\Pb\;}}
\newcommand{\Prob}{\mathbb{P}}
\newcommand{\dw}{\widetilde{\Delta}}

\providecommand{\E}{\mathbb{E}}
\providecommand{\PP}{\mathbb{P}}
\providecommand{\R}{\mathbb{R}}
\providecommand{\1}[1]{\mathbf{1}\{#1\}}
\providecommand{\Var}{\operatorname{Var}}
\providecommand{\Cov}{\operatorname{Cov}}
\providecommand{\Corr}{\operatorname{Corr}}

\newcommand{\dto}{\xrightarrow{\;d\;}}

\newcommand{\MDIlo}{\mathrm{MDI}^{\mathrm{Losaw}}_{T}}

\DeclareSourcemap{\maps[datatype=bibtex]{%
  \map{\step[fieldset=urldate, null]}%
  \step[fieldset=eprint, null]}%
}

\begin{document}
\maketitle
\begin{abstract}
Random forests (RF) grow trees greedily, choosing at every node the candidate split with the largest impurity decrease. We show that this max-selection step is a source of bias when features are correlated, and that the bias carries over to feature-importance (FI) scores. Correlated features induce similar candidate impurity decreases and therefore compete for splits as though they were fewer, whereas independent features keep the advantage of nearly independent draws. Consequently, independent noise features can win more splits, and be ranked as more important, than correlated signal features. 

We make this precise for a response that is independent of the features. Then every candidate split has the same marginal law, and the bias arises solely from the joint law of the competing decreases. For a decision stump with response-independent thresholds and a block of $c$ perfectly correlated features, we show that each independent feature is asymptotically selected $c$ times as often as each block feature. We use mean decrease in impurity (MDI), the built-in FI method of RF, to quantify the consequence for importance. Each independent feature earns asymptotically $c$ times the expected MDI of each block feature, and for jointly Gaussian and symmetric Bernoulli features this ratio is increasing in the correlation.

In simulations and a genomic case study, the bias persists in RFs at low signal-to-noise ratio (SNR) and appears for MDI, permutation importance and TreeSHAP. Finally, we prove that local sample weighting, which decorrelates each candidate feature from the others, inflates the scale of the impurity decreases of correlated features. With a calibrated effective-sample-size threshold, the resulting importance is unbiased under an independent response in our simulations and substantially less biased at low SNR.
\end{abstract}

\section{Introduction}
\label{sec:introduction}
Since its introduction in 2001, the random forest (RF) algorithm \cite{breimanRandomForests2001} has become a widely used off-the-shelf machine learning method for regression and classification tasks and as such has been applied across a variety of domains, ranging from bioinformatics \cite{mehrmohamadiIntegrativeModellingTumour2016} to image recognition~\cite{fanelliRandomForestsReal2013}. Part of its advantage is its predictive performance in low signal-to-noise ratio (SNR) regimes~\cite{mentchRandomizationRegularizationDegrees2020}, which makes it attractive in many application areas. In some of those areas
the features also arrive in correlated groups, e.g., linkage-disequilibrium
blocks in genetics \cite{doi:10.1126/science.1069424, wallHaplotypeBlocksLinkage2003} and co-expression modules in transcriptomics \cite{ZhangHorvath2005}.

The fitted forest is not used for prediction alone. The model is also
interpreted as an empirical proxy for the data-generating process, and the features
that contribute most to prediction are taken as (candidate) drivers of the
response. Feature importance (FI) scores are one way to quantify the contribution of
a feature to the prediction. Among them, mean decrease in impurity (MDI) is particularly attractive to practitioners because it is computed during tree construction and is available in standard implementations of RF. 

Reading high MDI values as evidence of a response driver is delicate, as MDI is known to be biased toward features with many potential split points \cite{stroblBiasRandomForest2007}, and toward features that are correlated with the signal \cite{stroblConditionalVariableImportance2008,gregoruttiCorrelationVariableImportance2017}. 
While these effects have been well studied, the following phenomenon has received less attention. When features compete for a split, correlation is a disadvantage: correlated features produce similar candidate splits and therefore compete as though they were fewer, whereas each independent feature competes on its own. At low SNR, this competition rather than the signal can decide the ranking, so that independent noise outranks correlated signal. We illustrate this with an example in the following.
\begin{figure}[h]
     \begin{minipage}[b]{0.05\textwidth}
        \raggedleft
        \begin{tikzpicture}
            \path (2,0);
            \draw[<-,thick]
                (2,5.86) -- node[midway, fill=white, inner sep=2pt, rotate=90, font=\figfont]
                {more important}
                (2,1.04);
        \end{tikzpicture}
    \end{minipage}
    \hfill
    \centering
    \begin{minipage}[b]{0.38\textwidth}
        \centering
        \includegraphics{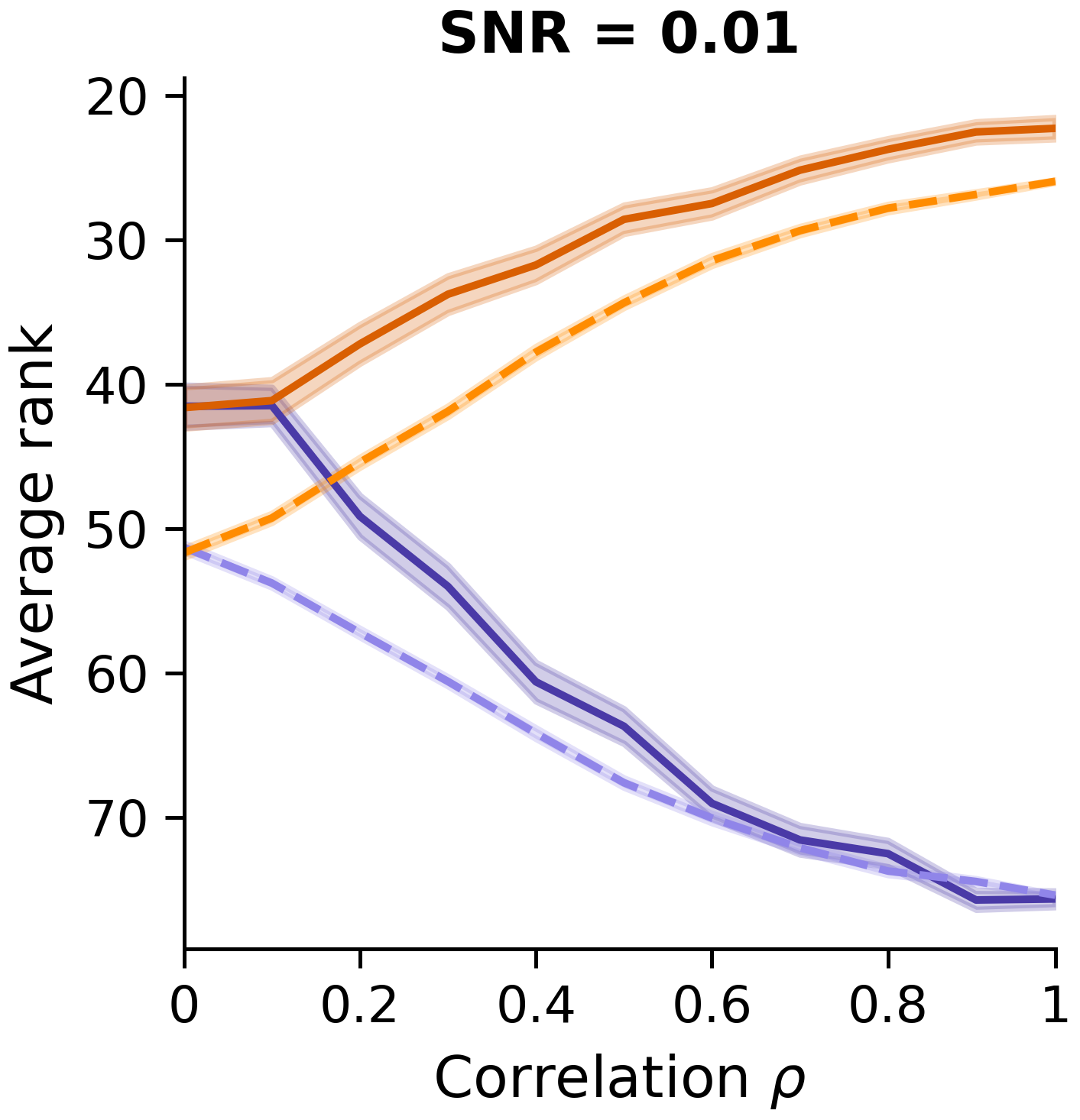}
    \end{minipage}
    \hfill
    \begin{minipage}[b]{0.55\textwidth}
        \centering
        \includegraphics{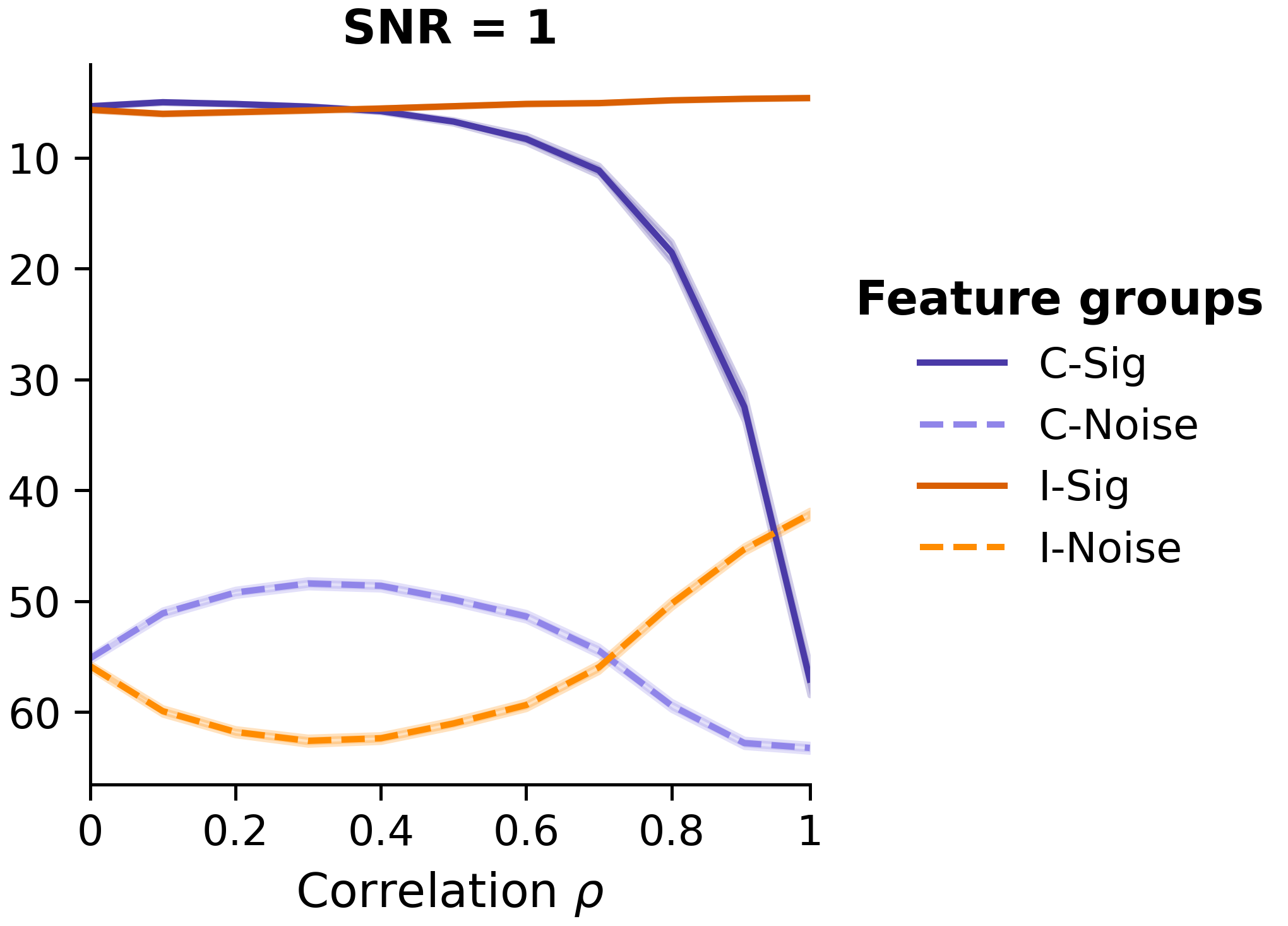}
    \end{minipage}
\caption{Average MDI rank of four feature groups (lower rank means more important) as a function of the correlation $\rho$ within a block of 50 correlated features. The correlated block contains 5 signal features (C-Sig) and 45 noise features (C-Noise), and 50 independent features contain 5 signal features (I-Sig) and 45 noise features (I-Noise). Both signal groups contribute the same signal variance for every $\rho$, so they differ only in their dependence structure (see Example~\ref{ex:mdi-ranks}). Left: $\mathrm{SNR}=0.01$; right: $\mathrm{SNR}=1$. As $\rho$ grows, MDI increasingly ranks the independent signal features ahead of the correlated ones at both SNR levels. At $\mathrm{SNR}=0.01$ the same holds for the noise features, and independent noise even outranks correlated signal for all $\rho\geq0.2$.}
    \label{fig:mdi_ranks}
\end{figure}
\begin{example}\label{ex:mdi-ranks}  We consider $P=100$ features. Let $Z\sim\mathcal N(0,\Sigma_r)$ with $\Sigma_r\in\R^{100\times 100}$ having unit diagonal, off-diagonal entries $r=\sin(\pi\rho/2)$ on the correlated block $C=\{1,\ldots,50\}$ and $0$ otherwise, and binarize coordinatewise via $X_p=\mathbf 1\{Z_p>0\}$. Then $X_p$ is Bernoulli distributed with probability 0.5 for every $p$ and every $\rho$, $\Corr(X_p,X_q)=\rho$ for $p\neq q$ in $C$, and the features in $U=\{51,\ldots,100\}$ are independent of each other and of all features in $C$. We simulate the response from $\E[Y\mid X]=\beta_\rho\sum_{p=1}^{5}X_p+\sum_{p=51}^{55}X_p$ with $\beta_\rho=(1+4\rho)^{-1/2}$, and independent, additive noise $\varepsilon\sim\mathcal N(0,\sigma^2)$ with $\sigma^2=\Var(\E[Y\mid X])/\mathrm{SNR}$, where $\mathrm{SNR}=0.01$ (see left panel of Figure~\ref{fig:mdi_ranks}) and $\mathrm{SNR}=1$ (see right panel of Figure~\ref{fig:mdi_ranks}). The factor $\beta_\rho$ ensures that the five correlated signal features jointly contribute the same variance to the signal as the five independent ones, for every $\rho$. The response therefore carries two signal groups of the same size and with the same signal variance, five features inside the correlated block and five features in the independent block, which differ only in their dependence structure. We generate $N=1{,}000$ samples and vary the correlation strength of the correlated features across $\rho\in\{0,0.1,\ldots,0.9,0.99\}$. For the correlated signal features $X_1,\ldots,X_5$ we write $\text{C-Sig}$, for the correlated noise features $X_6,\ldots,X_{50}$ we write $\text{C-Noise}$, for the independent signal features $X_{51},\ldots,X_{55}$ we write $\text{I-Sig}$, and for the independent noise features $X_{56},\ldots,X_{100}$ we write $\text{I-Noise}$. Over $100$ Monte Carlo repetitions we train an RF regressor with 100 estimators, a maximum depth of five and otherwise default parameters on this data, and compute the MDI importances, transform them into ranks, and average the ranks within the four feature groups. The resulting group ranks are shown in Figure~\ref{fig:mdi_ranks}.

Dilution of importance is mainly visible in the high-SNR regime (see right panel of
Figure~\ref{fig:mdi_ranks}). For $\rho<0.5$, C-Noise gains rank by sharing the credit
of C-Sig, while I-Sig has no correlated proxies and stays at the top of the ranking.
The bias toward independent features, in contrast, is visible in both regimes.
Although C-Sig and I-Sig carry the same signal variance, I-Sig is ranked ahead of
C-Sig once $\rho$ is large enough. In the high-SNR regime this costs no rank against
noise until $\rho=0.99$, where C-Sig falls behind I-Noise. In the low-SNR regime (see left
panel of Figure~\ref{fig:mdi_ranks}) it does, and from $\rho=0.2$ onward, I-Noise is
ranked ahead of C-Sig.
\end{example}

The importance ranking result of Figure~\ref{fig:mdi_ranks} is not a statement about what correlated features can explain. In the setting where the response is independent of the features, we show that every candidate split obeys the same marginal
law, so no candidate is intrinsically worth less than any other. The entire difference is
produced by the {joint} law of the competing decreases. Correlated features induce similar candidate impurity decreases and therefore
enter the max-selection step as though they were fewer, whereas independent features retain the advantage
of many nearly independent tries. Section~\ref{sec:null-law} makes this precise and quantifies
the bias in the asymptotic regime: for a perfectly correlated block of size $c$, each independent feature earns asymptotically
$c$ times the expected MDI of each block feature, and we show that under Gaussian or symmetric Bernoulli features the ratio is increasing in the within-block correlation and tends to $c$. The distinction from the familiar dilution effect is therefore that dilution concerns how a signal's credit is shared among its proxies, whereas the effect studied here concerns which feature gets to make the split at all, and it is present even when no signal is present.

The mechanism also shows where a correction must act. The bias arises in split selection, since independent features win more splits than correlated ones. In-sample attribution then converts these unequal split counts into unequal importance. A correction can therefore act on the attribution, on the selection, or on both. In our simulations, changing the scoring rule while keeping in-sample evaluation did not remove the bias. Permutation importance and TreeSHAP score the same trees on the same training data as MDI, and both inherit the bias (see Section~\ref{sec:simulation}). Held-out methods instead compute the scores on data that were not used to fit the trees. MDI-oob~\cite{liDebiasedMDIFeature2019a}, for instance, evaluates the splits on the out-of-bag sample, so that the attribution no longer rewards a split for fitting noise in the training data. In our simulations, MDI-oob overcorrects the bias and ranks correlated features above independent ones at $\mathrm{SNR}=0$ (see Appendix~\ref{app:classification-importance-study}). Rescoring, whether in-sample or held-out, leaves the fitted trees unchanged. It therefore cannot recover signal from splits that are never made. Only a correction of the split selection changes which features are split at all.

LosawRF, the RF with local sample weighting (Losaw)~\cite{frohlichDecorrelatedFeatureImportance2025}, acts on both steps. It reweights the observations in each node so that the candidate feature becomes independent of the remaining features, and it selects and scores the split on that reweighted sample. Since the bias stems from the dependence between competing candidates, LosawRF is a natural candidate for its correction. We show that the weighting can indeed effectively reduce the bias, but for a different reason than its construction suggests. In general it does not decorrelate the competing impurity decreases, but inflates their scale for correlated features. This scale inflation acts twice: in the selection step it raises the chance that a correlated feature wins a split, and in the attribution step it raises the importance a correlated feature earns per split. For small to moderate correlation the split counts are then approximately balanced, and for strong correlation the remaining split deficit is compensated in the importance. The amount of inflation is set by the effective-sample-size threshold of LosawRF, which thereby becomes a calibration parameter for the bias rather than only a device for variance control.

\paragraph{Relation to existing work.}
MDI is one of the standard built-in FI methods for RFs, and several of its biases are
well documented. Classical work shows that impurity-based split selection favors features with many admissible split points \cite{stroblBiasRandomForest2007,sandriBiasCorrectionAlgorithm2008,nembriniRevivalGiniImportance2018}. This
bias is a within-feature multiplicity effect, where high-cardinality features are favored because the CART
algorithm maximizes over more possible splits. The mechanism we describe is the between-feature counterpart of exactly this mechanism: the extra
competitors arise not from the additional admissible split points within one feature, but from the mutual
independence of features across the design. It is also well known that correlation can dilute
importance onto proxy features~\cite{stroblConditionalVariableImportance2008,nicodemusBehaviourRandomForest2010,gregoruttiCorrelationVariableImportance2017,genuerhal-00755489}, which inherit predictive power through the correlation structure. In our theoretical setting we eliminate both biases by considering only one split point per feature and using a response independent of the features, where no feature has any predictive power. Both sources
of bias have received dedicated attention. By contrast, the specific interaction between feature correlation, low-SNR regimes and bias toward independent features appears to have been discussed less explicitly. Closely related empirical observations are reported by \citet{nicodemusPredictorCorrelationImpacts2009}, who find that Gini-based MDI can favor uncorrelated predictors over strongly correlated predictors. Further, \citet{agarwalIntegratingRandomForests2025} observe that MDI for regression RFs favors uncorrelated features in low-SNR settings and that in this regime the RF splits more often on independent features in a block design close to ours. They explain this informally through competition over splits between correlated features. We take this intuition as our starting point. We prove it in a setting where the response is independent of the features and importance dilution plays no role. We quantify this bias and its monotone dependence on $\rho$, and we analyze how existing variations of MDI are affected by this bias.

A separate line of work studies theoretical properties of MDI. \citet{louppeUnderstandingRandomForests2015}
characterizes MDI for totally randomized trees and obtains an information-theoretic
decomposition of MDI of infinitely many trees in population. \citet{scornetTreesForestsImpuritybased2023} shows that, under
independent features and no interactions, MDI admits a variance-decomposition interpretation.
\citet{liDebiasedMDIFeature2019a} derive nonasymptotic bounds for the expected MDI bias of noisy
features and show that deep trees have a higher bias. More recently,
\citet{agarwalIntegratingRandomForests2025} reinterpret MDI through decision-stump features and
identify a bias term that is proportional to the number of splits assigned
to a feature. Our analysis complements this by theoretically identifying one mechanism that increases
the split counts of independent features. Combining both results suggests that the bias toward independent features is a combination of two effects: (i) the max-selection advantage of independent features during split selection, and (ii) the additive noise-fitting term in MDI that is proportional to the number of splits assigned to a feature.

Greedy split selection is also central to a recent line of consistency theory for classification and regression trees (CART), in which prediction guarantees are obtained by lower-bounding the maximal impurity decrease at a node by the decrease of a single well-chosen candidate split \cite{klusowskiLargeScalePrediction2024, klusowskiSparseLearningCART2020, chiAsymptoticPropertiesHighdimensional2022}. Such bounds depend only on the value of the maximum, not on which feature attains it, whereas MDI credits the realized decrease to the winning feature. 

A different methodological line on FI methods attributes importance from the
predictions of the fitted forest instead. Permutation importance scores a
feature by the loss the forest incurs when that feature's values are
permuted \citep{breimanRandomForests2001, fisher}. TreeSHAP computes a Shapley
value per feature and observation from the paths of the fitted trees, and
averages the absolute values into a global score
\citep{lundbergUnifiedApproachInterpreting2017, lundbergLocalExplanationsGlobal2020}. Correlation effects in RF feature importance have also motivated
corrections of the impurity-based method itself \citep{frohlichDecorrelatedFeatureImportance2025}. LosawRF, instead of changing the attribution alone, adjusts tree construction, and splits are chosen on a weighted sample in which the target feature is independent of all other
features \citep{frohlichDecorrelatedFeatureImportance2025}. Additionally, there exists a line of methodological work that evaluates the importance of features on held-out data, such as MDI-oob~\cite{liDebiasedMDIFeature2019a}, MDI+~\cite{agarwalIntegratingRandomForests2025}, mean decrease in accuracy (MDA)~\cite{breimanRandomForests2001} and conditional feature importance (CFI)~\cite{stroblConditionalVariableImportance2008, Knig2020RelativeFI}.

\newpage
\paragraph{Main contributions.}

\begin{itemize}
    \item We identify greedy max-selection as a source of bias in the split selection of RFs and quantify it. For a decision stump with response-independent thresholds at $\mathrm{SNR}=0$ and a block of $c$ perfectly correlated features, each independent feature is asymptotically selected $c$ times as often as each block feature, and therefore earns asymptotically $c$ times the expected MDI of each block feature (see Theorem~\ref{thm:null-mdi-perfect-block}). For Gaussian and symmetric Bernoulli features, this ratio is increasing in the correlation $\rho$ (see Theorem~\ref{prop:ratio-increasing-in-rho}).

    \item We show in simulations and in a genomic case study that the bias persists in RFs with adaptive splits at low SNR. MDI, permutation importance and TreeSHAP all rank independent (or the least dependent) features above correlated features, signal and noise alike, so that independent noise can outrank correlated signal (see Section~\ref{sec:simulation}).

       \item Since the bias stems from the dependence between competing candidate splits, a natural correction is to decorrelate the features during split selection, as Losaw~\cite{frohlichDecorrelatedFeatureImportance2025} does. We analyze how this acts on the bias (see Section~\ref{sec:losaw}). We prove that the weighting inflates the scale of the impurity decreases of correlated features by a factor set by the dispersion of the weights (see Theorem~\ref{thm:losaw}), and show by example that this, rather than a decorrelation of the competing impurity decreases, can be what drives the correction. This makes the effective sample size (ESS) threshold of LosawRF a calibration parameter for the bias. Based on this, we propose a calibration that uses only the features and simulated independent responses. In simulations, the calibrated LosawMDI substantially reduces the bias and is unbiased under an independent response.
\end{itemize}
We first introduce the necessary background in Section~\ref{sec:setup}. In Section~\ref{sec:null-law} we identify the mechanism of the bias and quantify it for MDI. In Section~\ref{sec:simulation} we show that the bias persists beyond the idealized setting of the theory and affects other FI methods as well. In Section~\ref{sec:losaw} we analyze to what extent and how LosawRF corrects the bias, and we conclude with a discussion in Section~\ref{sec:discussion}.

\section{Preliminaries}
\label{sec:setup}

Throughout the following, we assume that $\mathcal D=(X_i,Y_i)_{i=1}^N$ is a data set consisting of $N$ samples from a random vector $(X,Y)$ where $X=(X_1,\ldots,X_P)^\top\in\R^P$ are $P$ input features and $Y\in\R$ is the response. The $p$-th feature of sample $i$ is denoted by $X_{i,p}$, and by abuse of notation we drop the subscript $p$ to denote the whole feature vector. Let $\Omega := \Omega_1 \times \cdots \times \Omega_P$, where $\Omega_p \subseteq \mathbb{R}$ is the support of $X_p$, and let $m : \Omega \to \mathbb{R}$ be the regression function with $m(X) = \mathbb{E}[Y \mid X]$ almost surely. We call $X_p$ a \emph{signal feature} if there exist $x, x' \in \Omega$ with $m(x) \neq m(x')$, $x_q = x'_q$ for all $q \neq p$ and $x_p \neq x'_p$. Otherwise, we call $X_p$ a \emph{noise feature}.

A regression tree is a binary partitioning algorithm that recursively splits the feature space into axis-aligned rectangles, which results in a model represented by a tree structure $T$ \cite{breimanClassificationRegressionTrees1984}. Each node $t$ of the tree corresponds to a subset of the feature space, where the root node corresponds to the entire feature space. A split of the node $t$ is associated with a pair $(p,S_p)$ where $p\in\{1,\ldots,P\}$ is a feature index and $S_p\in\R$ is a threshold. Note that $S_p$ is random and may depend on the data. The left child of node $t$ corresponds to the subset $t_L:=\{X\in t:X_{p}\le S_p\}$ and the right child to $t_R:=\{X\in t:X_{p}>S_p\}$. 
For a node $t$, we write $I_t:=\{i\in\{1,\ldots,N\}:X_i\in t\}$ for its index set with size $n_t:=|I_t|$. A candidate split $(p,S_p)$ sends observations to
\[
I_{t_L}=\{i\in I_t:X_{i,p}\le S_p\},\qquad
I_{t_R}=\{i\in I_t:X_{i,p}>S_p\}.
\]
When candidate splits on several features are
compared at the same node, we make the feature explicit and write $I^p_{t_L}$,
$I^p_{t_R}$, $n^p_{t_L}$ and $n^p_{t_R}$.
A regression tree is built recursively by choosing at each node $t$ a split $(p,S_p)$ that reduces the within-node sample variance
$\delta(t):=\frac{1}{n_t}\sum_{i\in I_t}(Y_i-\bar Y_t)^2$ the most, where $\bar Y_t$ is the empirical mean of the responses in node $t$. This decrease in (mean squared) impurity is given by
\begin{equation}
\label{eq:empirical-delta}
\widehat\Delta_t(p)
:=\delta(t)-\frac{n_{t_L}}{n_t}\delta(t_L)-\frac{n_{t_R}}{n_t}\delta(t_R).
\end{equation}
If a split leaves one child empty, we set $\widehat\Delta_t(p):=0$, and if several features attain the maximal decrease, the tree selects one of them
uniformly at random, independently of the data. This is also the default behavior of the \texttt{scikit-learn} implementation of RF \cite{pedregosaScikitlearnMachineLearning}.
The tree is grown until a stopping criterion is met, such as a maximum depth
or a minimal leaf size, or until no split is possible because the node is
pure in $Y$ or all features are constant within it.
Single trees typically suffer from high variance. RFs are ensembles of trees built on bootstrap samples and random subsets of the features, where the predictions are averaged across trees \cite{breimanRandomForests2001}. 

MDI~\cite{breimanClassificationRegressionTrees1984, breimanRandomForests2001} aggregates the empirical impurity decreases of the splits of a tree. The MDI of feature $p$ in a tree $T$ is
\begin{equation}
\label{eq:tree-mdi}
\MDI_T(p)=\sum_{t\in T:v(t)=p}\frac{n_t}{N}\widehat\Delta_t(p),
\end{equation}
where $v(t)$ is the splitting feature at node $t$, and $S_{v(t)}$ is the splitting threshold. The MDI of a forest is the average over its trees.

\section{Theoretical investigation of the max-selection mechanism}
\label{sec:null-law}
We isolate a mechanism by which feature correlation inflates split selection, and hence MDI, of independent features at $\mathrm{SNR}=0$. To do this, we adopt a block data-generating model and a randomized split procedure combined with an independent response. In this setting, all candidate impurity decreases have identical marginal null distributions.
\begin{assumption}[Data-generating process] \label{ass:dgp} For the data set $\mathcal D$ we consider the following:
    \begin{enumerate}[leftmargin=2.8em, label=\textup{(M\arabic*)}, ref=M\arabic*, start=0]
    \item \emph{(Data generation.)} Let $(X_i,Y_i)_{i=1}^N$ be i.i.d.\ copies of $(X,Y)$ with $X\in\R^P$ and $Y\in\R$.
    \item \emph{(Independent Gaussian response.)} Assume that $Y\sim\mathcal{N}(0,\sigma^2)$, $\sigma^2>0$, and
      $X$ is independent of $Y$.
    \item \emph{(Dependence structure.)} Let $\{1,\dots,P\}=C\sqcup U$, with
    $c:=|C|>0$ and $u:=|U|>0$. The features in $U$ are mutually independent and
    independent of $(X_p)_{p\in C}$, and the features in $C$ are pairwise correlated with correlation strength $\rho$.
    \end{enumerate}
\end{assumption}
\begin{assumption}[Splitting process] \label{ass:splitting}
At a node $t$ we consider the following:
\begin{enumerate}[leftmargin=2.8em, label=\textup{(A\arabic*)}, ref=A\arabic*, start=0]
\item \emph{(One candidate split per feature.)} Each feature \(p\in\{1,\ldots,P\}\) contributes one candidate split $(p,S_p)$,
which induces a (random) partition of the node sample.
  \item \emph{(Response-independent splitting.)}
    $\sigma(I^1_{t_L},\dots,I^P_{t_L})$ is independent of $(Y_1,\dots,Y_N)$.
  \item \label{ass:A2} \emph{(Block collapse.)} Under the model of (M1)--(M2) and
    if $\rho=1$, then $I^p_{t_L}=I^q_{t_L}$ almost surely for all $p,q\in C$.
  \item \label{ass:A3} \emph{(Balance.)} There is $\varepsilon\in(0,\tfrac12)$ with
    $\Pb\big(\varepsilon\le n_{t_L}^p/n_t\le1-\varepsilon\big)\to1$ for every $p$ as $n_t\to\infty$.
\end{enumerate}
\end{assumption}
Conditions (A0)--(A3) hold in particular for binary features at the root node, which is the setting of the decision stumps studied below. A binary feature admits a single nontrivial split, $I^p_{t_L} = \{i \in I_t : X_{i,p} = 0\}$, which gives (A0). This split does not depend on $Y$, so (A1) follows from (M0) and (M1). If $\rho = 1$, two binary features in $C$ coincide almost surely and produce identical partitions, which is (A2). Assumption (A3) excludes degenerate splits by keeping both child sizes of order $n_t$, and holds for every binary feature with nondegenerate marginal law. For CART with features that have several admissible split points, (A1) fails, because the threshold maximizes an objective that depends on $Y$. Assumption (A1) is a tractability assumption that is standard in the theory of RF and holds, for instance, for totally randomized trees \cite{louppeUnderstandingRandomForests2015} and purely random trees \cite{biauAnalysisRandomForests}. Unlike these models, we keep the greedy competition between features, so the split feature is still the one with the largest impurity decrease. Note that for features with several split points, (A2) is a genuine restriction, since response-independent thresholds of perfectly correlated features may still differ.

Conditions (M0)--(M2) and (A0)--(A3) rule out the two well-known sources of MDI bias.
First, each feature contributes exactly one candidate split, so no feature can gain from having more admissible split points than another, which excludes the cardinality bias \citep{stroblBiasRandomForest2007}. Second, the response is independent of all features, so no feature carries signal that could be shared among correlated proxies, which excludes the importance dilution effect \citep{stroblConditionalVariableImportance2008,gregoruttiCorrelationVariableImportance2017}. In addition, (M0), (M1) and (A0), (A1) imply that every candidate impurity decrease has the same marginal law (see Lemma~\ref{lem:gauss-rep}). Any remaining difference between features can therefore only come from the joint law of the competing decreases, that is, from the dependence between the features. This makes the setting a clean test case for the bias we study, the max-selection bias.

\begin{theorem}[Null MDI bias under a perfectly correlated block] \label{thm:null-mdi-perfect-block} 
    Let Assumption~\ref{ass:dgp} hold with $\rho=1$, let $T$ be a decision stump with root node $t$ and let Assumption~\ref{ass:splitting} hold. Then, for every \(p\in U\) and every \(q\in C\) and sufficiently large $N$, \[ \frac{ \mathbb E[\operatorname{MDI}_T(p)] }{ \mathbb E[\operatorname{MDI}_T(q)] }  =\underbrace{\frac{\Pb(v(t)=p)}{\Pb(v(t)=q)}}_{\text{selection}}
      \cdot
      \underbrace{\frac{\E\big[\widehat\Delta_t(p)\mid v(t)=p\big]}{\E\big[\widehat\Delta_t(q)\mid v(t)=q\big]}}_{\text{attribution}}{\xrightarrow{N\rightarrow \infty} }c, \]
      where the selection term converges to $c$ and the attribution term converges to $1$.
\end{theorem}
Theorem~\ref{thm:null-mdi-perfect-block} writes the MDI ratio as a selection factor times an attribution factor. The selection factor compares how often each feature wins the split. At $\rho = 1$, the $c$ features of the correlated block induce the same candidate decrease by (A2) and act as a single competitor in the maximum. By Lemma~\ref{lem:limit-indep}, this competitor and the $u$ independent features have asymptotically i.i.d.\ rescaled decreases. By exchangeability
(Lemma~\ref{lem:exch-selection}), each of the $u+1$ competitors therefore wins the root split with probability tending to $1/(u+1)$. Ties inside the block are broken uniformly at random, so each correlated feature is selected with probability tending to $1/(c(u+1))$, and the selection factor tends to $c$. The attribution factor compares what a split is worth once a feature has won it. By the same exchangeability, the expected winning decrease, rescaled by $N/\sigma^2$, tends to the same value whichever competitor wins, so this factor tends to 1. %
Hence,
Theorem~\ref{thm:null-mdi-perfect-block} is a statement about how often a
feature is selected and not about what a split is worth.

Split counts are also the quantity through which this effect enters existing accounts of
MDI. Conditional on a fixed tree structure, \citet{agarwalIntegratingRandomForests2025}
show that the expected MDI of a feature exceeds its noiseless value by a term proportional
to the number of splits that feature receives. Their decomposition takes the split
allocation as given and prices it. Theorem~\ref{thm:null-mdi-perfect-block} supplies the
other half by quantifying the allocation itself.
\begin{example}
To see whether the selection effect of Theorem~\ref{thm:null-mdi-perfect-block} carries over to fitted forests, we count how often each feature group is used for splitting. We train an RF ($100$ trees of maximal depth $5$) on the block-equicorrelated Bernoulli design of Example~\ref{ex:mdi-ranks} and record, for each feature group, its share of all splits in the forest. We divide this split share by the group's share of all features, $|G|/P$ for a group $G$. A normalized split share of $1$ means that a group receives exactly the number of splits its size warrants, and values above $1$ mean that it is selected more often. Since every split counts once, regardless of its impurity decrease, the normalized split share is the empirical counterpart of the selection factor in Theorem~\ref{thm:null-mdi-perfect-block}.

\begin{figure}[ht]
    \centering
    \includegraphics{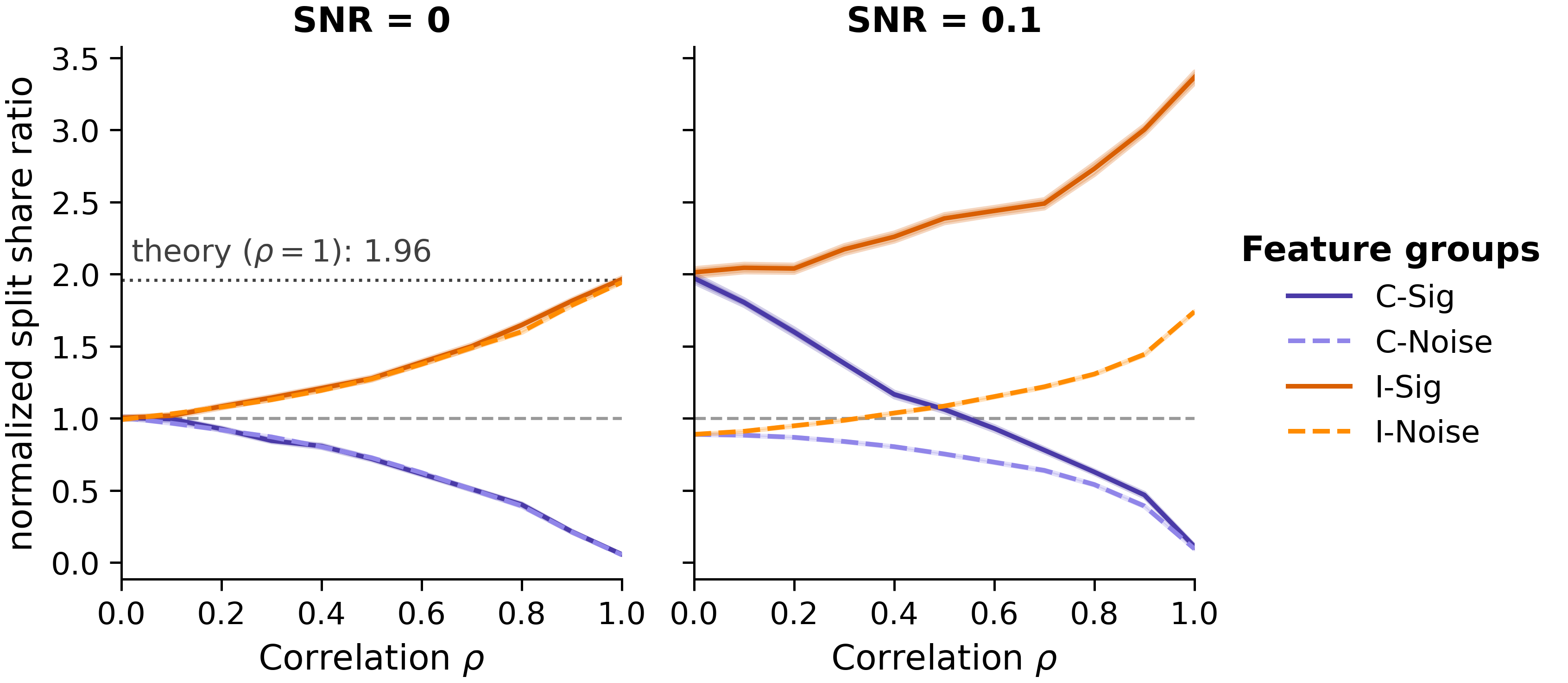}
    \caption{Share of splits that an RF assigns to each of the four feature groups of Figure~\ref{fig:mdi_ranks}, divided by the group's share of all features, as a function of $\rho$. A value of $1$ (dashed line) means that a group receives as many splits as its size warrants. Left: $\mathrm{SNR}=0$, with the value that Theorem~\ref{thm:null-mdi-perfect-block} predicts for the independent features of a stump at $\rho=1$ (dotted line). Right: $\mathrm{SNR}=0.1$. As $\rho$ grows, the independent features take an increasing share of the splits at the expense of the correlated ones. At $\mathrm{SNR}=0.1$, independent noise even receives more splits per feature than correlated signal for all $\rho\geq0.5$.}
    \label{fig:split-fraction}
\end{figure}
At $\mathrm{SNR}=0$ (see left panel of Figure~\ref{fig:split-fraction}), all features are noise, so I-Sig and I-Noise coincide, as do C-Sig and C-Noise. At $\rho=0$ all groups receive the number of splits their size warrants. As $\rho$ grows, the independent features take an increasing share of the splits at the expense of the correlated block. At $\rho=1$, Theorem~\ref{thm:null-mdi-perfect-block} predicts the size of this effect for a stump. With $u=c=50$, each independent feature is selected $50$ times as often as each correlated feature, so the independent features take an expected share of $u/(u+1)=50/51\approx0.98$ of all splits. Relative to their size-implied share of $0.5$, this gives a normalized split share of $1.96$. The fitted forest attains this value, even though it is grown greedily to depth five rather than as a single stump.

At $\mathrm{SNR}=0.1$ (see right panel of Figure~\ref{fig:split-fraction}), the signal features receive more splits than their size warrants at $\rho=0$, as they should. As $\rho$ grows, however, the split share of C-Sig decreases, while that of I-Sig increases. From about $\rho=0.5$ on, C-Sig even receives fewer splits than I-Noise, so that independent noise is selected more often than correlated signal.
\end{example}
In both panels, the shift of splits toward the independent features grows with $\rho$.
This suggests that the selection factor of Theorem~\ref{thm:null-mdi-perfect-block}, which tends to $c$ at $\rho = 1$, does not decrease in $\rho$ and never exceeds $c$.
We formalize this in Theorem~\ref{prop:ratio-increasing-in-rho} below, together with the same statement for the MDI ratio.

\begin{theorem}
    \label{prop:ratio-increasing-in-rho}
    Let $T$ be a decision stump with root node $t$ and assume that $S_p=\theta$ for every feature, with
    $\theta\in\R$ deterministic. Assume that the
    features are either
    \begin{enumerate}[leftmargin=2.8em, label=\textup{(\roman*)}]
      \item jointly Gaussian with standard normal marginals, or
      \item symmetric Bernoulli on $\{0,1\}$, and $\theta\in[0,1)$.
    \end{enumerate}
    For $\rho\in[0,1]$, let Assumption~\ref{ass:dgp} hold with correlation
    strength $\rho$. Then for every \(p\in U\) and every \(q\in C\)
    \[
f(\rho) := \lim_{N\to\infty}\frac{\mathbb{E}[\mathrm{MDI}_T(p)]}{\mathbb{E}[\mathrm{MDI}_T(q)]}
= \underbrace{\lim_{N\to\infty}\frac{\mathbb{P}(v(t)=p)}{\mathbb{P}(v(t)=q)}}_{\text{selection}}
\cdot
\underbrace{\lim_{N\to\infty}\frac{\mathbb{E}\bigl[\widehat{\Delta}_t(p)\mid v(t)=p\bigr]}{\mathbb{E}\bigl[\widehat{\Delta}_t(q)\mid v(t)=q\bigr]}}_{\text{attribution}},
\]
        where all three limits exist for every $\rho\in[0,1]$.
    The limit $f$ is increasing on $[0,1]$, with $f(0)=1$, $f(1)=c$, and $\lim_{\rho\uparrow1}f(\rho)=c$, and the same holds for the selection limit.
    Moreover, $f$ and the selection limit admit explicit representations~\eqref{eq:f-representation}, which are given in the proof of the theorem in Appendix~\ref{app:proofthm2}.
\end{theorem}
 
Theorem~\ref{prop:ratio-increasing-in-rho} covers the whole range between an uncorrelated block, $\rho=0$, and the perfectly correlated block of Theorem~\ref{thm:null-mdi-perfect-block}.
At $\rho=0$ every feature is asymptotically selected equally often and earns the same expected MDI.
As the block becomes more tightly correlated, neither the ratio nor the selection factor decreases, and both approach the value $c$ of Theorem~\ref{thm:null-mdi-perfect-block} from below.
The factor $c$ is therefore the worst case over all correlation strengths, both for how often a feature is selected and for its importance.
The attribution factor tends to $1$ at both endpoints, but the theorem does not imply that it equals $1$ in between.
The monotonicity of the ratio is therefore carried by the selection factor.

The bias is also not an
artifact of tie-breaking. Theorem~\ref{thm:null-mdi-perfect-block} is stated at
$\rho=1$, where the block acts as a single competitor. For $\rho<1$ the maximizer is almost surely unique in the population limit, no tie-breaking is
invoked, and the ratio still tends to $c$. A finite-sample simulation of Theorem~\ref{thm:null-mdi-perfect-block} and Theorem~\ref{prop:ratio-increasing-in-rho} is shown in Figures~\ref{fig:stump-simulation} and~\ref{fig:rho-simulation} in Appendix~\ref{app:additional-simulations} for $N=100$.

\begin{remark}[Other feature distributions]
\label{rem:other-distributions}
Theorem~\ref{prop:ratio-increasing-in-rho} can be extended to every family of feature laws that satisfies Assumption~\ref{ass:dgp} with correlation strength $\rho$ for each $\rho\in[0,1]$ and the following conditions.
\textup{(a)} For every $\rho$, $\mathbb P(X_p\le\theta)\in(0,1)$ for all $p$, with a common value for all $p\in C$.
\textup{(b)} For $\rho\in[0,1)$, the indicators $\mathbf 1\{X_p\le\theta\}$, $p\in C$, have a common pairwise correlation $g_\theta(\rho)$. It is increasing in $\rho$, with $g_\theta(0)=0$, $g_\theta(\rho)<1$ and $g_\theta(\rho)\to1$ as $\rho\uparrow1$.
\textup{(c)} At $\rho=1$, Assumption~\textup{(A2)} holds.
The proof uses nothing else. Conditions (a) and (b) give (T1) to (T3) of Lemma~\ref{lem:threshold-limit} and the properties of $g_\theta$ needed in Theorem~\ref{prop:ratio-increasing-in-rho}. Conditions (a) and (c) make Theorem~\ref{thm:null-mdi-perfect-block} applicable at $\rho=1$. Lemma~\ref{lem:block-laws} verifies (a) and (b) for the Gaussian and Bernoulli cases.
\end{remark}
\begin{remark}
Even though this theory applies only to regression trees with response-independent thresholds, simulations suggest the effect extends to adaptive thresholds as well as classification trees (see Figures~\ref{fig:additional-simulations} and~\ref{fig:additional-simulations-classification} in Appendix~\ref{app:additional-simulations}). We leave the extension of this theory to classification trees for future work.
\end{remark} 

\section{Simulation study}
\label{sec:simulation}
\begin{figure}[ht]
 \begin{minipage}[b]{0.07\textwidth}
        \raggedleft
        \begin{tikzpicture}
            \path (2,0);
            \draw[<-,thick]
                (2,9.37) -- node[midway, fill=white, inner sep=2pt, rotate=90, font=\figfont]
                {more important}
                (2,0.95);
        \end{tikzpicture}
    \end{minipage}
    \hfill
    \centering
    \begin{minipage}[b]{0.92\textwidth}
        \centering
        \includegraphics{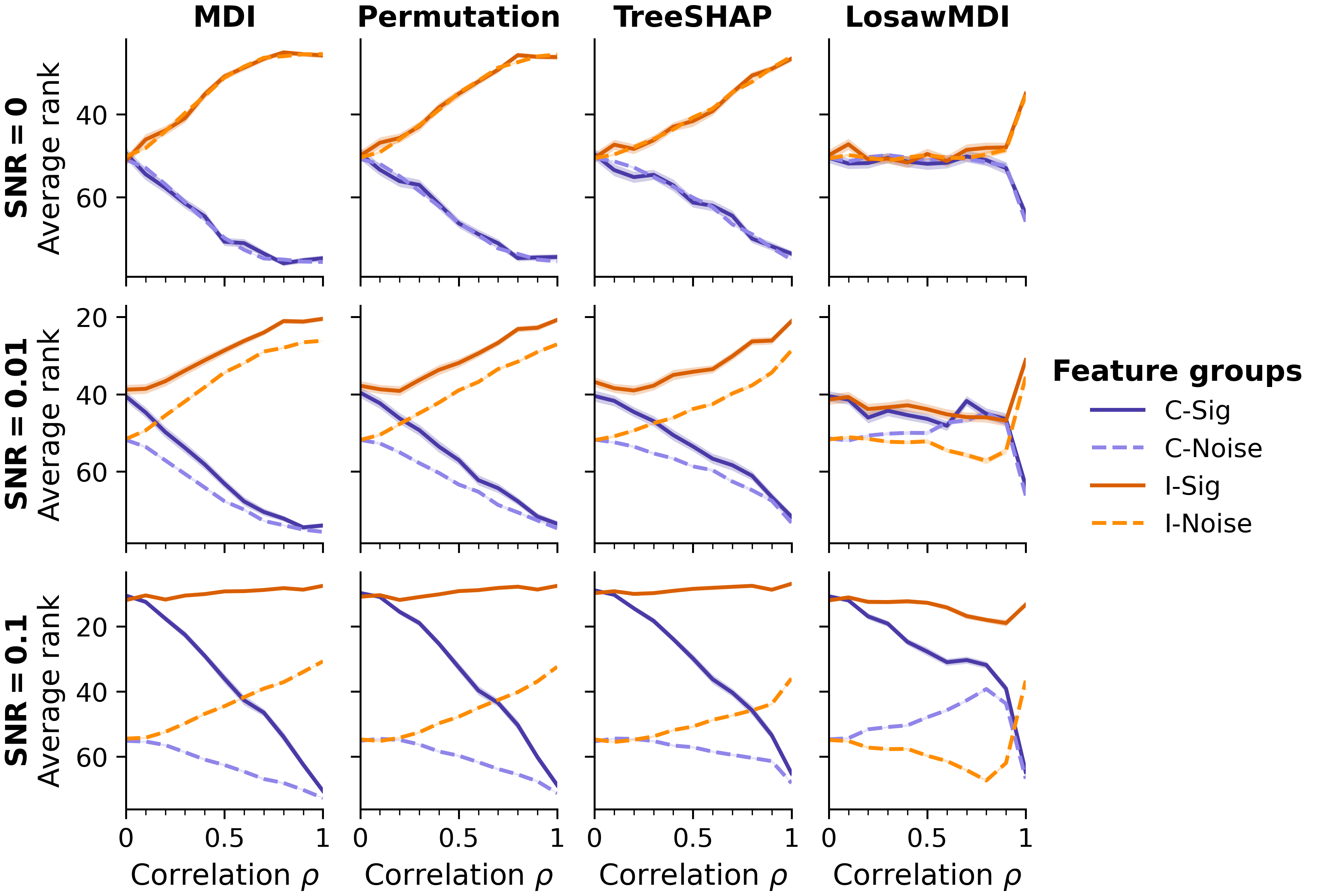}
    \end{minipage}

    \caption{Average rank (lower rank means more important) of the four feature groups of Figure~\ref{fig:mdi_ranks} as a function of $\rho$, for four FI methods (columns) and three SNR levels (rows). At $\mathrm{SNR}=0$ no feature carries signal, so an unbiased method ranks all groups alike. MDI, permutation importance and TreeSHAP instead increasingly rank the independent features ahead of the correlated ones as $\rho$ grows. Under all three, independent noise outranks correlated signal for all $\rho\geq0.4$ at $\mathrm{SNR}=0.01$ and for all $\rho\geq0.9$ at $\mathrm{SNR}=0.1$. LosawMDI is discussed in Section~\ref{sec:losaw-simulation}.}

    \label{fig:importance-study}

\end{figure}

Section~\ref{sec:null-law} isolates the bias in an idealized split competition, where we considered a single decision stump, response-independent thresholds and an independent response. This section asks whether the bias survives once these idealizations are dropped, and if it manifests across different FI methods. We proceed in two steps.
We first keep the correlated and independent feature blocks of Section~\ref{sec:null-law}, but fit a finite-sample RF with adaptive CART splits, at $\mathrm{SNR}=0$ and then at low positive SNR. On this design we also ask whether alternative importance methods show the same ranking bias. We then move to a semi-synthetic example on real genotypes. The features are real genotypes and the response is simulated. There we ask whether MDI, permutation importance and TreeSHAP also favor the less correlated features, and whether this ranks noise above the signal features. Figures~\ref{fig:importance-study} and \ref{fig:case-study-crossover} also show LosawMDI, which we discuss in Section~\ref{sec:losaw-simulation}.

\subsection{Equicorrelated block design}
\label{sec:synthetic}
We stay in the setting of Example~\ref{ex:mdi-ranks}, vary the SNR and additionally compare MDI with permutation importance and TreeSHAP.

\paragraph{Data-generating model.}
We use the same setting as in the design of Example~\ref{ex:mdi-ranks}, with the four feature groups C-Sig, C-Noise, I-Sig and I-Noise, and $\text{SNR}\in\{0, 0.01, 0.1\}$. For $\mathrm{SNR}=0$ the response is drawn from $\mathcal{N}(0,1)$, independently of $X$. Each setting uses $N=1{,}000$ training observations and $100$ Monte Carlo repetitions.

\paragraph{Feature-importance methods.}
For each data set we compute three FI methods. Besides MDI, we use permutation importance, which measures the increase in prediction error of the fitted forest when a feature is randomly permuted \cite{breimanRandomForests2001, fisher}, and TreeSHAP, which computes Shapley values from the paths of the fitted trees and averages their absolute values over the sample into a global score \cite{lundbergUnifiedApproachInterpreting2017, lundbergLocalExplanationsGlobal2020}. Like MDI, both are evaluated in-sample, on the training data of the forest. Permutation importance is computed with $5$ repetitions and the $R^2$ score. TreeSHAP is computed with the \texttt{shap} package using the tree-path-dependent explainer. For all FI methods, we compute the average rank of features within each group (C-Sig, C-Noise, I-Sig, I-Noise), where a lower average rank indicates higher importance.
In all cases we train an RF regressor using the \texttt{scikit-learn} \cite{pedregosaScikitlearnMachineLearning} package with $100$ trees,
\texttt{max\_features=1.0} (\texttt{mtry=P}), \texttt{max\_depth=5}, and default settings otherwise. 
We note that restricting \texttt{max\_features} shrinks the candidate-split pool at each node and thereby reduces, but does not remove, the ranking bias (see Figure~\ref{fig:max-features-study} in Appendix~\ref{app:additional-simulations}).

\paragraph{Results.}
The row $\mathrm{SNR}=0$ is our comparative baseline, where the response is independent of every feature, so I-Sig carries no
more information than I-Noise and the two groups coincide (similarly C-Noise and C-Sig). The difference
is the dependence structure of the correlated and the independent block, and an unbiased method should rank all features alike. However, MDI, permutation importance and TreeSHAP clearly rank the
independent features as more important than the correlated features, with a separation that widens monotonically
in $\rho$. This persists at $\mathrm{SNR}\in\{0.01,0.1\}$ for higher correlation, where it costs signal identification. MDI, permutation importance and TreeSHAP evaluate the same trees on the training sample. Correlated features win fewer splits in these trees. On the training sample a split on a noise feature receives positive attribution, so every split adds importance to the feature even under an independent response. All three methods therefore inherit the bias.

\begin{remark}
This comparison across FI methods extends to classification in a similar way (see Figure~\ref{fig:classification-importance-study} in Appendix~\ref{app:additional-simulations}). 
\end{remark}

\subsection{Case study: variant prioritization in genomic fine-mapping}
\label{sec:case-study}
Assumption~\ref{ass:dgp} imposes a restrictive correlation structure that real data do not have. We therefore repeat the ranking experiment on a real correlation matrix. Genome-wide association studies routinely point to a region of the genome associated with a trait, and the question that follows is which variants inside that region are worth following up experimentally. This fine-mapping step is hard because variants that sit close together are inherited together and are therefore highly correlated. We study this setting on \emph{Arabidopsis thaliana} genotypes from the 1001 Genomes project \citep{alonso-blanco1135Genomes2016}.

\paragraph{Data and methods.} We use $936$ \emph{Arabidopsis thaliana} accessions genotyped at the \emph{FRIGIDA} flowering-time locus on chromosome 4, reduced to $P=50$ variants by association-ranked selection under a correlation cap (see Appendix~\ref{app:case-study} for details). These $50$ variants carry irregular linkage disequilibrium, with absolute pairwise correlations of median $0.27$ and maximum $0.79$
(see Figure~\ref{fig:case-study-corr} for the full correlation structure). The design is
semi-synthetic. $X$ is
the real genotype matrix, and $Y$ is simulated. We take
$m(X)=X_{j_1}+X_{j_2}+X_{j_3}+X_{j_4}+X_{k_1}+X_{k_2}+X_{k_3}+X_{k_4}$.
Both signal groups are chosen by the $R^2$ of the least-squares regression
of a variant on all other variants. The first signal group
$j_1,\ldots,j_4$ are the four variants with the largest $R^2$, between
$0.80$ and $0.90$. The second signal group $k_1,\ldots,k_4$ are the four
variants with the smallest $R^2$, between
$0.41$ and $0.55$. The first group plays the role of C-Sig and the second group plays the role of I-Sig in
Section~\ref{sec:synthetic}. We then generate $Y=m(X)+\varepsilon$, with $\varepsilon$
independent Gaussian noise, set to match
$\mathrm{SNR}\in\{0,0.005,0.01,0.02,0.03,0.05,0.075,0.1,0.15\}$, and use 100
replications per SNR. The SNR values chosen here 
are small, as weak signal is common in fine mapping \cite{PMID:29844615}.  All FI methods use the same RFs, configured as in
Section~\ref{sec:synthetic}. 
All $50$
variants are binary (see Appendix~\ref{app:case-study}), so they do not
differ in cardinality. We group the noise
variants by the $R^2$ of regressing on the other features, keeping the bottom and the top
third by the same $R^2$ and dropping the middle third. They play the role of I-Noise (least correlated noise) and C-Noise (most correlated noise). 

\paragraph{Results.} MDI, permutation importance and TreeSHAP show the same bias as in
Section~\ref{sec:synthetic}. At low SNR the least correlated features are
ranked most important, and importance falls as the dependence of a variant on all
other variants rises, already at $\mathrm{SNR}=0$.

\begin{figure}[ht]
    \centering
    \includegraphics{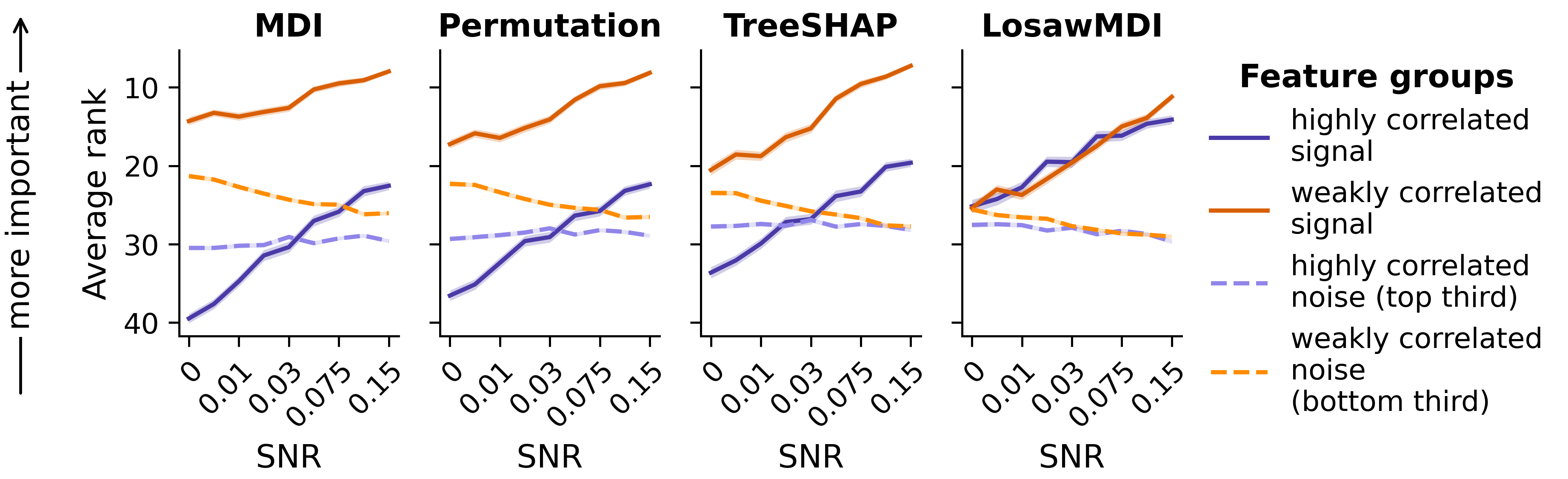}
    \caption{Average rank (lower rank means more important) of four groups of genotype variants as a function of the SNR, for four FI methods. Correlation is measured by the $R^2$ of regressing a variant on all other variants. The signal groups are the four variants with the highest and the four with the lowest $R^2$, and the noise groups are the top and bottom third of the noise variants. At low SNR, MDI, permutation importance and TreeSHAP rank the weakly correlated variants ahead of the highly correlated ones. Under all three, weakly correlated noise even outranks highly correlated signal for all $\mathrm{SNR}\leq0.03$. LosawMDI is discussed in Section~\ref{sec:losaw-simulation}.}

    \label{fig:case-study-crossover}
\end{figure}

\begin{remark}[In-sample and held-out methods]
\label{rem:inbag-focus}
In Figures~\ref{fig:importance-study} and~\ref{fig:case-study-crossover} we only compared in-sample FI methods. These score the features on the sample that selected the splits and differ only in the scoring rule, which shows that the bias arises from the tree structure and not from MDI specifically. Our focus is on this structural bias. The max-selection bias acts on the split selection, and hence on the structure of every fitted tree and on the fitted model as a whole, not only on the importance scores derived from it. Held-out methods, such as MDI-oob~\cite{liDebiasedMDIFeature2019a}, MDI+~\cite{agarwalIntegratingRandomForests2025}, MDA~\cite{breimanRandomForests2001} and CFI~\cite{stroblConditionalVariableImportance2008, Knig2020RelativeFI}, rescore the features on unseen data after the model has been fitted. This can correct part of the bias in the scores, but it leaves the split selection, and hence the fitted model, unchanged. For CFI in particular, the evaluation is closer to a conditional independence test on new data, for which the fitted forest serves mainly as a test statistic. In principle, a forest unrelated to the prediction model could be used for this purpose as well. Held-out methods therefore combine an interpretation of the fitted model with an independent assessment on unseen data. This can be useful in practice, but it does not reveal the intrinsic bias of the fitted model that we study here. For completeness, Appendix~\ref{app:classification-importance-study} reports the held-out methods on the same designs. They do not generally remove the bias either: MDI-oob, MDI+ and MDA reverse it at $\mathrm{SNR}=0$ and favor the correlated block, MDA strongly and still clearly at $\mathrm{SNR}=0.01$. CFI ranks all groups alike at $\mathrm{SNR}=0$, but barely separates signal from noise at $\mathrm{SNR}=0.01$.
\end{remark} %

\section{How Losaw acts on the max-selection bias}
\label{sec:losaw}

Section~\ref{sec:null-law} shows that independent features win more splits than correlated features. As rescoring cannot give correlated signal features the splits they lost, a
correction should intervene in the selection step and not only in the importance attribution step. We have seen that dependent features induce dependent splits which then act as fewer competitors in the max-selection step. Therefore, a natural way to debias MDI is to decorrelate the features themselves during split selection. This is the idea behind LosawRF \cite{frohlichDecorrelatedFeatureImportance2025}, which reweights the observations in each node to make a candidate split-feature independent of the remaining features, and then evaluates the candidate split on that pseudo-population. 
The last columns of Figures~\ref{fig:importance-study} and \ref{fig:case-study-crossover} suggest that this works, as LosawMDI shows almost no bias up to a feature correlation of $\rho=0.9$. %

We first define LosawRF in Section~\ref{sec:losawrf} and introduce the necessary notation. In Section~\ref{sec:weighted-competition} we start with a simple example of correlated Bernoulli features, in which the effect of the weighting on the split competition can be computed explicitly. It shows that the weighting need not decorrelate the competing impurity decreases, but changes their scale. We then prove more generally that the weighting inflates the scale of the impurity decreases of correlated features, by a factor that is closely related to the inverse relative ESS (rESS) of the weights, and can therefore counteract the max-selection bias. In Section~\ref{sec:ess-calibration} we use this link to turn the rESS threshold of LosawRF into a calibration parameter for the bias, and propose a calibration procedure that requires only the features.
In Section~\ref{sec:losaw-simulation} we evaluate the calibrated LosawMDI in the simulation designs of Section~\ref{sec:simulation}.

\subsection{LosawRF}
\label{sec:losawrf}
LosawRF \cite{frohlichDecorrelatedFeatureImportance2025} is a variant of RF that modifies the split-selection step to address feature dependence. At each node, the impurity decrease of a candidate split is evaluated and attributed on a locally weighted pseudo-population, where the weights are designed to decorrelate the candidate split-feature from the remaining features.
The weights are constructed as follows. For a given feature $p$, we consider the conditional law of $X_p$ given the remaining features $X_{-p}$. If this conditional law and the marginal law of $X_p$ are mutually absolutely continuous, we can define the Losaw weights for feature $p$ as
\begin{equation}
\label{eq:losaw-weight}
w_p(x_p,x_{-p}) :=\left(\frac{d\Pb_{X_p\mid X_{-p}=x_{-p}}}{d\Pb_{X_p}}(x_p)\right)^{-1}.
\end{equation}
Reweighting $\Pb_X$ with $w_p$ yields the product measure $\Pb_{X_p}\otimes \Pb_{X_{-p}}$, i.e., $X_p$ is independent of the remaining features, while the marginal laws stay unchanged.
For an observation $X_i=(X_{i,p},X_{i,-p})$ we write $w_p(X_i) := w_p(X_{i,p},X_{i,-p})$. The weights define a weighted impurity decrease. Fix a node $t$ and write
\[
W^p_t:=\sum_{i\in I_t}w_p(X_i),\quad\widetilde Y^p_t:=\frac{1}{W^p_t}\sum_{i\in I_t}w_p(X_i)\,Y_i, \quad \text{and} \quad 
\widetilde \delta^{\,p}(t):=\frac{1}{W^p_t}\sum_{i\in I_t}w_p(X_i)\bigl(Y_i-\widetilde Y^p_t\bigr)^2 .
\]
Let $(p,S_p)$ be a candidate split at node $t$ with children ${t_L}$ and ${t_R}$. The Losaw-weighted
impurity decrease is the weighted analogue of Equation~\eqref{eq:empirical-delta} given by
\[
\widetilde\Delta_t(p):=\widetilde \delta^{\,p}(t)-\frac{W^p_{t_L}}{W^p_t}\,\widetilde \delta^{\,p}(t_L)
-\frac{W^p_{t_R}}{W^p_t}\,\widetilde \delta^{\,p}(t_R).
\]
If a child weight mass $W^p_{t_L}$ or $W^p_{t_R}$ vanishes, we set $\widetilde\Delta_t(p):=0$. LosawRF selects at
each node the candidate split with the largest $\widetilde\Delta_t$, and ties are broken uniformly as
for RF. LosawMDI is the MDI of a LosawRF, where the impurity decreases are computed on the weighted pseudo-population. The LosawMDI of feature $p$ in a tree $T$ is
\begin{equation}
\label{eq:tree-losaw-mdi}
\mathrm{MDI}^{\mathrm{Losaw}}_T(p)=\sum_{t\in T:\,v(t)=p}\frac{n_t}{N}\,\widetilde\Delta_t\bigl(p\bigr).
\end{equation}

In practice, LosawRF replaces the population weights by estimates, obtained from the stabilized propensity of $X_p$ given $X_{-p}$ on the node sample. Losaw weights can concentrate on few observations, which lowers the ESS \cite{kish} and the rESS, defined as
\[
  \mathrm{ESS}_t(w_p) := \frac{\bigl(\sum_{i\in I_t} w_p(X_i)\bigr)^2}{\sum_{i\in I_t} w_p(X_i)^2} \in [1, n_t],
  \qquad
  \mathrm{rESS}_t(w_p) := \frac{\mathrm{ESS}_t(w_p)}{n_t} \in [0,1].
\]
Therefore, LosawRF takes a threshold $\eta \in (0,1]$ as a hyperparameter. If the estimated weights at node $t$ have $\mathrm{rESS}_t(w_p) < \eta$, they are mixed with uniform weights until $\mathrm{rESS}_t(w_p) = \eta$. Note that, for population weights at the root, $\mathrm{rESS}_t(w_p)$ converges almost surely to the inverse of the weights' second moment $\mathrm{rESS}(w_p) := 1/\mathbb{E}[w_p(X)^2] \in [0,1]$, with $1/\infty := 0$.
At $\rho=1$ the conditional law is degenerate, and therefore the Losaw
weights do not exist. We refer to \cite{frohlichDecorrelatedFeatureImportance2025} for further details on Losaw. 
For our analysis, we also need the following notation.
We define the
weighted contrast between two child nodes as
\[\widetilde Y^p_{t_L}-\widetilde Y^p_{t_R}=\sum_{i\in I_t} u^p_i\,Y_i, \quad \text{ where } \quad
u^p_i := w_p(X_i)\left(
      \frac{\mathbf 1\{i\in I_{t_L}^p\}}{W^p_{t_L}}
    - \frac{\mathbf 1\{i\in I_{t_R}^p\}}{W^p_{t_R}}\right)
\]
and the respective scale of the contrast as
\begin{equation}
  c^p := \sum_{i\in I_t}\bigl(u^p_i\bigr)^2,
  \qquad
  \kappa^p := \frac{W^p_{t_L}\,W^p_{t_R}}{(W^p_t)^2}\,c^p.
  \label{eq:kappa}
\end{equation}

At the root node, with $X_1,\ldots, X_N$ i.i.d.\ and $S_p$ deterministic, we also
define the population counterpart of the scale $\kappa^p$ as
\begin{equation}
  \lambda^p:=\pi^p_{t_R}\,m^p_{t_L}+\pi^p_{t_L}\,m^p_{t_R},
  \label{eq:lambda}
\end{equation}
with population split fractions $\pi^p_{t_L}:=\Prob(X_p\le S_p)$ and $\pi^p_{t_R}:=1-\pi^p_{t_L}$, and conditional weight dispersions $m^p_{t_L}:=\E[w_p(X)^2\mid X_p\le S_p]$ and $m^p_{t_R}:=\E[w_p(X)^2\mid X_p> S_p]$, where we assume that $\pi^p_{t_L}\in(0,1)$. Note that there is a close connection between $\lambda^p$ and the rESS of the weights, $\mathrm{rESS}(w_p)$. With the split imbalance $r^p:=\max\{\pi^p_{t_L}/\pi^p_{t_R},\,\pi^p_{t_R}/\pi^p_{t_L}\}$ we have
\begin{equation}
  \frac{1}{r^p} \cdot \frac{1}{\,\mathrm{rESS}(w_p)}\;\le\;\lambda^p\;\le\; r^p \cdot \frac{1}{\mathrm{rESS}(w_p)},
  \label{eq:lambda-ress}
\end{equation}
and $\lambda^p=1/\mathrm{rESS}(w_p)$ if the splits are balanced, i.e., $\pi^p_{t_L}=\tfrac12$, or if the dispersion of the weights is the same on both child nodes, i.e., $m^p_{t_L}=m^p_{t_R}$.
For simplicity we set all quantities to zero when a child weight mass vanishes.

\subsection{Weighted split competition}
\label{sec:weighted-competition}
Before the general result, we start with a simple example, where the effect of the weighting can be computed explicitly.
\begin{example}
\label{ex:bernoulli}
Let $(X_1,X_2,X_3)\in\{0,1\}^3$ have symmetric Bernoulli marginals, and let
Assumption~\ref{ass:dgp} hold with $C=\{1,2\}$, $U=\{3\}$ and correlation strength
$\rho\in(0,1)$. So $X_3$ is independent of $(X_1,X_2)$, $\Corr(X_1,X_2)=\rho$, and the
response is independent of the features.
We consider the three possible splits $(1,\tfrac12)$, $(2,\tfrac12)$, and $(3,\tfrac12)$ at the root node. The
population Losaw weight for $X_1$ depends on $x$ only through $(x_1,x_2)$ and is
\[
  w_1(x)=
  \begin{cases}
    (1+\rho)^{-1}, & x_1=x_2,\\
    (1-\rho)^{-1}, & x_1\neq x_2,
  \end{cases}
\]
and $w_2$ is given by the same expression. For the independent feature,
$w_3\equiv 1$. 
At the root node one can show that (see Appendix~\ref{app:proof-ex} for details)
\[\Corr\bigl(\widehat\Delta_t(1),\widehat\Delta_t(2)\bigr)\to\rho^2
\quad\text{and}\quad
\Corr\bigl(\dw_t(1),\dw_t(2)\bigr)\to\rho^2, \quad\text{as } N\to\infty.\]
Hence, asymptotically, the weighting leaves the correlation structure of the two block decreases unchanged.
On the other hand, for the relative expected decreases of the correlated vs.\ the independent features one has that
\begin{equation}
  \frac{\E[\widehat\Delta_t(1)]}{\E[\widehat\Delta_t(3)]}=1 \text{ for every } N
\quad\text{and}\quad
\frac{\E[\dw_t(1)]}{\E[\dw_t(3)]}\to\frac{1}{1-\rho^2}=\frac{1}{\mathrm{rESS}(w_1)}=\lambda^1,
\quad \text{as } N \to \infty.
  \label{eq:bern-ratios}
\end{equation}
Thus, without weighting, all candidate decreases have the same expectation, as they have the same conditional law (see Lemma~\ref{lem:gauss-rep}). With weighting, however, the decreases of the correlated features are asymptotically inflated by the factor $1/(1-\rho^2)=1/\mathrm{rESS}(w_1)$, the inverse rESS of their weights.

This example shows how Losaw can counteract the max-selection bias. By Theorem~\ref{thm:null-mdi-perfect-block}, with $c=2$ and $u=1$, the independent feature $X_3$ asymptotically receives twice the expected MDI of each block feature at $\rho=1$, because the two block features act as a single competitor in the max-selection step, and by Theorem~\ref{prop:ratio-increasing-in-rho} this ratio lies between $1$ and $2$ for $\rho\in(0,1)$. The weighting does not counteract this by decorrelating the competing decreases, as their correlation stays $\rho^2$. Instead, it inflates the scale of the decreases of the correlated features $X_1$ and $X_2$, whereas that of the independent feature $X_3$ is unchanged. Since the split feature is the one with the largest decrease, the correlated features are then more likely to be selected. The strength of this correction is controlled by the rESS threshold $\eta$ of LosawRF. In this example, mixing the weights with uniform weights until their population rESS equals $\eta$, whenever it is below $\eta$, gives the inflation factor $1/\max(\eta,1-\rho^2)$ (see Appendix~\ref{app:proof-ex}). For $\eta=1$ the weights are uniform and there is no correction. Without a threshold, in contrast, the inflation overcorrects for strong correlation. If a decision stump selects among the three candidate splits by $\dw$, the ratio of the expected LosawMDI of $X_3$ to that of $X_1$ converges as $N\to\infty$, and its limit tends to zero as $\rho\uparrow1$ (see Appendix~\ref{app:proof-ex}). This motivates calibrating $\eta$ such that the max-selection bias is removed under an independent response, as we discuss below.
\end{example} The following
theorem generalizes the findings of the above example, by giving the scale of the Losaw-weighted impurity decreases for arbitrary feature distributions (compare with Lemma~\ref{lem:gauss-rep} in the appendix for the unweighted case).
\begin{theorem}[Null law and scaling of Losaw-weighted decreases]
\label{thm:losaw}
Let Assumptions (M0) and (M1) hold. Fix a node $t$ whose index set $I_t$ is
$\sigma(X_1,\dots,X_N)$-measurable, and let each feature $p$ contribute one candidate split $(p,S_p)$, whose partition is $\sigma(X_1,\dots,X_N)$-measurable. Then,
\begin{enumerate}
\item[\textup{(i)}] \emph{(Null law.)} For every feature $p$, a.s.\ on the event $\{W^p_{t_L},W^p_{t_R}>0\}$,
\[
  \dw_t(p)\mid X_1,\dots,X_N \;\sim\; \sigma^2\,\kappa^p\,\chi^2_1,
\]
so that
$\E[\dw_t(p)\mid X_1,\ldots,X_N]=\sigma^2\kappa^p$. 

\item[\textup{(ii)}] \emph{(Root-node scale.)} Let $t$ be the root node and let $S_p$
  be deterministic with $\pi^p_{t_L} \in (0,1)$, and assume $\mathbb{E}[w_p(X)^2] < \infty$.
Then $N\,\kappa^p\pto\lambda^p$, and consequently
\begin{equation}
  N\,\E[\dw_t(p)\mid X_1,\ldots,X_N]\pto\sigma^2\lambda^p,\text{ as }N\to \infty.
  \label{eq:asymp}
\end{equation}
\item[\textup{(iii)}] \emph{(Inflation.)} Under the assumptions of (ii), it also follows that
  \[
    \lambda^p
    = 1 + \pi^p_{t_R}\operatorname{Var}\big(w_p(X) \mid X_p \le S_p\big)
        + \pi^p_{t_L}\operatorname{Var}\big(w_p(X) \mid X_p > S_p\big)
    \;\ge\; 1,
  \]
  with equality if and only if $X_p$ is independent of $X_{-p}$.
\end{enumerate}
\end{theorem}

Example~\ref{ex:bernoulli} shows that the weighting need not decorrelate the competing impurity decreases. Theorem~\ref{thm:losaw} shows what it does instead. Without weighting, the conditional null mean of a candidate decrease
is $\sigma^2/n_t$, since uniform weights give $n_t\kappa^p=1$ in
part~(i) (see Remark~\ref{rem:general-weights}). By part~(i), the weighting multiplies the null mean of each candidate decrease by $n_t\kappa^p$, and by part~(ii) asymptotically by $\lambda^p$. Under Assumption~\ref{ass:dgp} with $c\ge2$ and $\rho\in(0,1)$, part~(iii) gives $\lambda^p=1$ for every independent feature $p\in U$ and $\lambda^q>1$ for every correlated feature $q\in C$ with $\E[w_q(X)^2]<\infty$. The weighting therefore inflates the scale of exactly those decreases that are disadvantaged in the max-selection step. Since the split feature is the one with the largest decrease, a larger scale raises a feature's chance of winning the split, and Losaw can thereby offset the max-selection advantage of independent features.
Part~(ii) also shows how strong this inflation is. Up to the split imbalance $r^p$, the inflation factor $\lambda^p$ is the inverse rESS of the weights, and for balanced splits it equals it exactly. The more the weights are dispersed, the smaller is their ESS, and the more the scale of the decrease is inflated. This links the correction of the max-selection bias directly to the rESS threshold of LosawRF, from which we motivate a calibration procedure of this parameter in the following.

\begin{remark}[General weights]\label{rem:general-weights}
Part (i) of Theorem~\ref{thm:losaw} does not depend on the form of the Losaw
weights and its proof only uses that the weights are nonnegative and $\sigma(X_1,\ldots,X_N)$-measurable, and
that both child weight masses are positive. Nonnegativity and positive
child weight masses give $c^p > 0$ and hence $\kappa^p > 0$. In particular, for uniform
weights we have $n_t \kappa^p= 1$. Parts (ii) and (iii) use the Losaw form of the weights only through the marginal preservation $\mathbb{E}[w_p(X)\mid X_p]=1$ almost surely, and therefore hold for every nonnegative weight with this property and $\mathbb{E}[w_p(X)^2]<\infty$. The only exception is the equality claim in (iii), where only for the Losaw weights $w_p(X)=1$ almost surely implies independence of $X_p$ and $X_{-p}$.
\end{remark}

\begin{remark}[When does the finite second-moment assumption hold?]
\label{rem:losaw-moment}
Since $\E[w_p(X)]=1$, the moment condition of part~(ii) can be rewritten as $1/\E[w_p(X)^2]=\mathrm{rESS}(w_p)>0$, meaning that the population rESS is positive. This does not hold in general. For example, let $X$ be centered Gaussian with unit variances.
For an equicorrelated block of size $c=2$ with $\rho\ge 1/2$ we have that $\mathrm{rESS}(w_p)=0$. In
Example~\ref{ex:bernoulli}, by contrast, $\mathrm{rESS}(w_1)=1-\rho^2$ is positive
for every $\rho<1$.
\end{remark}

\subsection{Calibration of the rESS threshold}
\label{sec:ess-calibration}
The rESS threshold $\eta$ was introduced in LosawRF as a variance control \cite{frohlichDecorrelatedFeatureImportance2025}. Theorem~\ref{thm:losaw} gives it a second role. At a finite sample, the scale of a weighted decrease can be written in terms of the effective sizes of the child nodes as
\begin{equation*}
  \kappa^p=\frac{W^p_{t_L}\,W^p_{t_R}}{(W^p_t)^2}\Bigl(\frac{1}{\mathrm{ESS}_{t_L}(w_p)}+\frac{1}{\mathrm{ESS}_{t_R}(w_p)}\Bigr),
\end{equation*}
so dispersed weights shrink the effective child sizes and thereby inflate the scale. The threshold limits this dispersion. If the weights have $\mathrm{rESS}<\eta$, LosawRF mixes them with uniform weights until $\mathrm{rESS}=\eta$. The mixed weights still satisfy $\E[w_p(X)\mid X_p]=1$, so Theorem~\ref{thm:losaw}(ii) and the bounds~\eqref{eq:lambda-ress} apply to them as well (see Remark~\ref{rem:general-weights}). In the population limit at the root, an active threshold therefore caps the inflation factor at $\lambda^p\le r^p/\eta$, with $\lambda^p=1/\eta$ for balanced splits. The threshold thus decides how strongly the scale of the correlated decreases is inflated, from no inflation at $\eta=1$ up to $1/\mathrm{rESS}(w_p)$ without a threshold, which is $1/(1-\rho^2)$ in Example~\ref{ex:bernoulli}.

Equal scales may look like the fair choice, but they are not. At $\eta=1$ all scales equal one, LosawRF is the RF, and the independent features keep the max-selection advantage of Theorems~\ref{thm:null-mdi-perfect-block} and~\ref{prop:ratio-increasing-in-rho}. To offset this advantage, the correlated features need a larger scale than the independent features. Too much inflation, however, overcorrects, as Example~\ref{ex:bernoulli} shows without a threshold at strong correlation. The right amount of inflation depends on the dependence structure of the features, but not on the response, since the max-selection bias is already present under an independent response. We therefore calibrate $\eta$ under an independent response: we choose $\eta^*$ such that at $\mathrm{SNR}=0$ the LosawMDI of a feature does not depend on how strongly the feature depends on the others. This criterion uses only the features and simulated independent responses, and is therefore available in practice. In principle, this criterion can be turned into a procedure in many ways. The general idea is as follows. For a candidate threshold $\eta$, we fit LosawRF to the observed features together with several responses that are drawn independently of the features. We then measure how strongly the resulting LosawMDI of a feature varies with the strength of this feature's dependence on the other features. If the correlated features receive too little importance, $\eta$ undercorrects. If they receive too much, it overcorrects. Since lowering $\eta$ moves LosawRF from under- to overcorrection, the calibrated threshold $\eta^*$ is the value at which this dependence vanishes, and it can be found by a search over $\eta$. In Appendix~\ref{app:eta-star} we describe the specific implementation we use in this paper. There, we compare the importance shares with those obtained on a column-permuted copy of the features, measure the dependence of each feature on the others by the $R^2$ of regressing it on the remaining features, and determine $\eta^*$ as the root of the resulting slope on a grid of thresholds.

\begin{figure}[ht]
 \begin{minipage}[b]{0.07\textwidth}
        \raggedleft
        \begin{tikzpicture}
            \path (2,0);
            \draw[<-,thick]
                (2,3.67) -- node[midway, fill=white, inner sep=2pt, rotate=90, font=\figfont]
                {more important}
                (2,0.44);
        \end{tikzpicture}
    \end{minipage}
    \hfill
    \centering
    \begin{minipage}[b]{0.92\textwidth}
        \centering
    \includegraphics{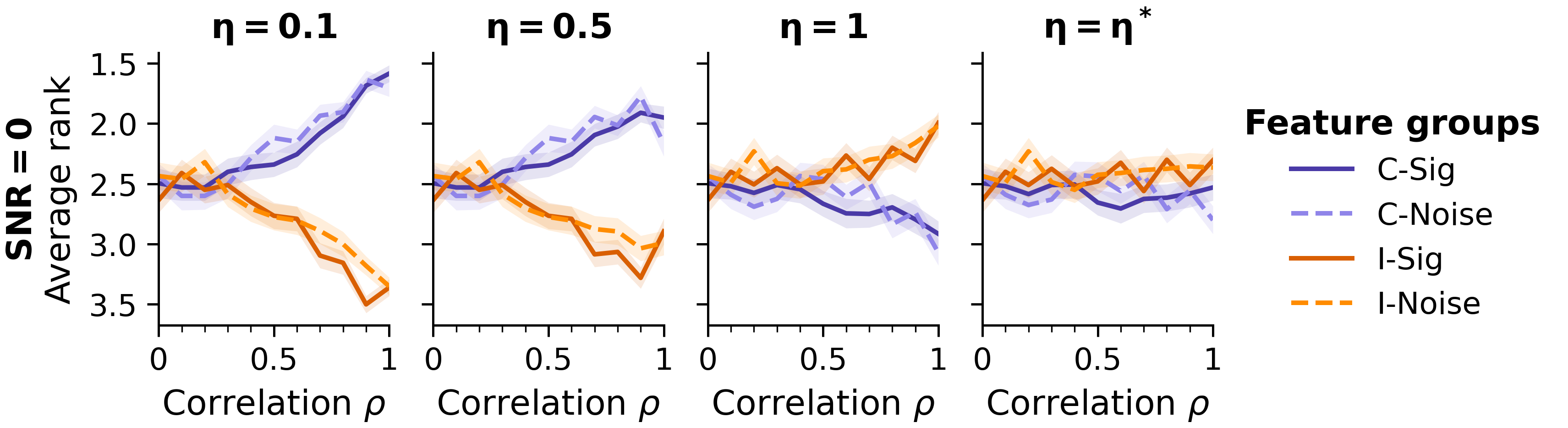}
    \end{minipage}
    \caption{Average LosawMDI rank (lower rank means more important) of two correlated and two independent features as a function of $\rho$ at $\mathrm{SNR}=0$ of decision stumps, for three fixed rESS thresholds $\eta$ and the calibrated threshold $\eta^*$. No feature carries signal, so an unbiased method gives every feature the average rank $2.5$. At $\eta=1$, LosawRF is the RF and ranks the independent features ahead as $\rho$ grows. The smaller thresholds overcorrect and rank the correlated features ahead. The calibrated threshold $\eta^*$ keeps all four features close to rank $2.5$.}

    \label{fig:ess-sweep}
\end{figure}

To illustrate the calibration, we fit LosawRF with $100$ decision stumps in the design of Example~\ref{ex:bernoulli}, extended by a second independent feature, and otherwise as in Section~\ref{sec:simulation}. At $\mathrm{SNR}=0$ no feature carries signal, so an unbiased method gives all four features the average rank $2.5$. We compare the thresholds $\eta\in\{0.1,0.5,1, \eta^*\}$, where $\eta^*$ is the calibrated threshold for the design of each Monte Carlo run.
Figure~\ref{fig:ess-sweep} shows that fixed rESS thresholds can over- and undercorrect, depending on the correlation. At $\eta=1$ all weights are uniform, LosawRF is the RF, and we see the bias of Section~\ref{sec:null-law}. Small rESS thresholds reverse this ordering and therefore overcorrect, ranking the correlated features as more important with increasing correlation. The calibrated threshold removes the bias without reversing it, and ranks all features as equally important across all levels of correlation.

\begin{example}
\label{ex:split-share-losawrf}
We repeat the split-share experiment of Figure~\ref{fig:split-fraction}
with LosawRF in place of the RF. We ask whether the scaling effect of Losaw restores the balance of the split competition in a fitted forest. We use the data-generating process of
Section~\ref{sec:synthetic} and train a LosawRF with $100$ trees of maximum
depth $5$, propensity-based Losaw weights, the null-calibrated rESS
threshold $\eta^*$ and the settings of Section~\ref{sec:losaw-simulation}. For each feature group we report its
share of all splits, divided by its size-implied share, so that $1$ means that
the group receives exactly the splits its size warrants.
\begin{figure}[ht]
    \centering
    \includegraphics{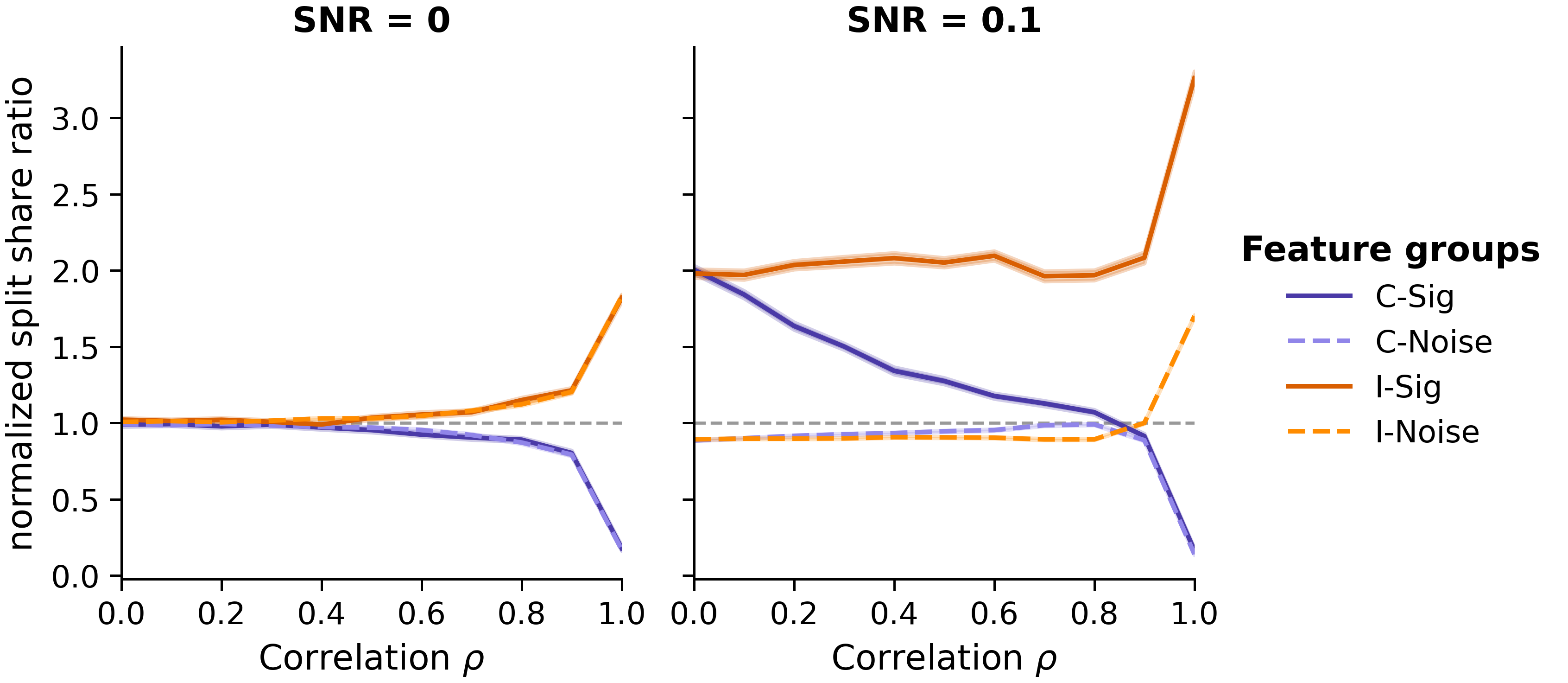}
    \caption{As Figure~\ref{fig:split-fraction}, but for LosawRF with the calibrated threshold $\eta^*$. Left: $\mathrm{SNR}=0$. Right: $\mathrm{SNR}=0.1$. At $\mathrm{SNR}=0$, the splits are allocated nearly in proportion to group size for $\rho\leq0.5$. For larger $\rho$ the independent features regain an advantage, which is smaller than for the RF but close to it at $\rho=0.99$. At $\mathrm{SNR}=0.1$, correlated signal receives more splits per feature than independent noise for all $\rho\leq0.8$, compared to $\rho\leq0.4$ for the RF.}
    \label{fig:split-share-losawrf}
\end{figure}
At $\mathrm{SNR}=0$ (see left panel of Figure~\ref{fig:split-share-losawrf}) LosawRF allocates splits approximately in proportion to group size for $\rho\le0.5$. For larger $\rho$ a residual advantage of the independent features remains, but it is considerably smaller than for RF (see Figure~\ref{fig:split-fraction}). Both effects are due to the scale inflation of Theorem~\ref{thm:losaw}. It raises the chance that a correlated feature wins a split, and since LosawMDI credits the inflated decrease, it also raises the importance a correlated feature earns per split. The calibrated threshold $\eta^*$ balances LosawMDI and not the split shares themselves. For strong correlation the second effect therefore compensates for the remaining split deficit, so that the overall importance is neutral at $\mathrm{SNR}=0$ for all $\rho<0.99$. At $\rho=0.99$ the Losaw weights are close to degenerate and LosawRF is close to the RF.
At $\mathrm{SNR}=0.1$ (see right panel of Figure~\ref{fig:split-share-losawrf}) we do see a clear improvement over the RF, as the signal features are used for more splits than their size-implied share across $\rho<0.9$ and both noise feature groups are used for splits equally. Nevertheless, C-Sig declines, while I-Sig keeps its split share. 
\end{example}

\subsection{LosawMDI in the simulation study}
\label{sec:losaw-simulation}
We now return to the simulation designs of Section~\ref{sec:simulation} and evaluate LosawMDI, shown in the last column of Figures~\ref{fig:importance-study} and~\ref{fig:case-study-crossover}. The data-generating models, SNR grids, sample sizes, replications and RF settings are those of Section~\ref{sec:simulation}. 
As in the default implementation of Losaw~\cite{frohlichDecorrelatedFeatureImportance2025}, weights are estimated on the out-of-bag sample. We use propensity scores and set the number of adjustment features in weight estimation to one.\footnote{The stabilized
propensity does not have to be estimated from all of $X_{-p}$. The number of
adjustment features is a hyperparameter between $1$ and $P-1$, and then $X_p$ is decorrelated from the adjustment features only.} Also unlike the default, we do not truncate the weights, and we require $10$ instead of $100$ out-of-bag samples in a node to estimate them. Smaller nodes use uniform weights. 
For each design, the rESS threshold is calibrated at $\mathrm{SNR}=0$ as in Section~\ref{sec:ess-calibration}, using only the features and simulated independent responses. Since the bias is present without any signal (Theorems~\ref{thm:null-mdi-perfect-block} and~\ref{prop:ratio-increasing-in-rho}), this calibration then settles the strength of the correction at every SNR. For the genotype matrix of Section~\ref{sec:case-study} it gives $\eta^*=0.86$.

\paragraph{Equicorrelated block design.}
At $\mathrm{SNR}=0$, LosawMDI is close to a neutral ranking by design, and falls back to the MDI ordering at $\rho=0.99$, where the correlated block is close to perfectly correlated and the Losaw weights degenerate. At $\mathrm{SNR}=0.01$ and up to $\rho=0.7$ both signal groups are ranked similarly, as the most important features, but only by a small margin. At $\mathrm{SNR}=0.1$ LosawMDI ranks both signal groups ahead of both noise groups up to $\rho=0.9$. Among the noise groups, LosawMDI slightly prefers the more correlated features and ranks C-Noise ahead of I-Noise, which reflects the inflated attribution of Theorem~\ref{thm:losaw}.

\paragraph{Case study.}
At $\mathrm{SNR}=0$, LosawMDI is the only one of the four methods in Figure~\ref{fig:case-study-crossover} without a visible bias, and all features are ranked similarly. LosawMDI ranks the noise features nearly alike regardless of correlation strength and SNR, and ranks the signal features as most important for all $\mathrm{SNR}>0$, independent of their dependence structure.

\section{Discussion}
\label{sec:discussion}
This paper identifies the max-selection bias, a correlation-induced bias of RF that arises in split selection and is distinct from the known cardinality bias and importance dilution. At low SNR the relevant object is not the expected impurity decrease of a single candidate split, but the maximum over competing noisy decreases. Correlated features produce dependent candidates and therefore act like fewer effective competitors in this maximum, whereas independent features keep the advantage of many nearly independent draws. As a consequence, independent features win more splits, which affects the structure of the fitted trees and, through in-sample attribution, every FI method that evaluates these trees on the training data.

The max-selection bias does not replace the known effect of correlation on importance. When the signal is strong, correlation still spreads importance across the features correlated with the signal \citep{stroblConditionalVariableImportance2008,nicodemusBehaviourRandomForest2010,gregoruttiCorrelationVariableImportance2017}. Both effects act at the same time, as Figure~\ref{fig:mdi_ranks} shows. What the SNR determines is not which effect is active, but whether the signal features remain ranked on top or are outranked by independent noise.

The mechanism gives a theoretical explanation for observations that have so far remained empirical \citep{nicodemusPredictorCorrelationImpacts2009, agarwalIntegratingRandomForests2025}. Theorems~\ref{thm:null-mdi-perfect-block} and~\ref{prop:ratio-increasing-in-rho} show that, for response-independent thresholds, no difference in the marginal laws of the impurity decreases is needed to produce this behavior. The bias is generated entirely by the maximum operation acting on dependent candidates, and it enters through the selection factor rather than the attribution factor. \citet{agarwalIntegratingRandomForests2025} show that for a fixed tree structure, the noise-fitting component of MDI is proportional to the number of splits assigned to a feature. Our results complement this by showing how feature dependence makes these split counts unequal.

This has a structural implication for corrections. Since the bias arises in split selection, a correction that only rescores the fitted trees cannot restore the splits that correlated signal features have lost. Held-out FI methods change the scoring, but not the fitted model. In our simulations they do not remove the bias either, but partly reverse it (Appendix~\ref{app:classification-importance-study}). LosawRF instead acts on the selection step. We showed that the weighting need not decorrelate the competing impurity decreases, but inflates the scale of the decreases of correlated features, by a factor closely related to the inverse relative effective sample size of the weights. This links the strength of the correction to the ESS threshold of LosawRF, which thereby becomes a calibration parameter for the bias. Small thresholds overcorrect, and thresholds close to one leave the bias of the RF. With the threshold calibrated under an independent response, LosawMDI is unbiased at $\mathrm{SNR}=0$ in our simulations, and at low SNR it identifies correlated signal up to high correlation. The calibration acts through both selection and attribution. For moderate correlation the split shares are approximately balanced, whereas for strong correlation a residual split deficit of the correlated features remains, which the inflated attribution compensates.

For practitioners, our results suggest caution when interpreting the in-sample FI of RFs at low SNR and with groups of correlated features. A high rank of an independent feature, or a low rank of a feature in a correlated group, can be an artifact of the split competition rather than evidence of signal or its absence. Comparing the ranking with one obtained under simulated independent responses, as in our calibration procedure, is a simple way to detect this.

Several limitations restrict the scope of our results. Our theory concerns the root node of a decision stump with response-independent thresholds and an independent response, whereas CART searches thresholds adaptively and MDI aggregates over all nodes of deep trees. Theorem~\ref{prop:ratio-increasing-in-rho} covers Gaussian and symmetric Bernoulli features. For deeper trees, classification impurities and low but nonzero SNR, we currently only offer simulation evidence. Theorem~\ref{thm:losaw} concerns population weights, whereas LosawRF estimates them, and as $\rho\to1$ the Losaw weights degenerate, so that LosawRF reduces to the RF. Finally, our calibration of the ESS threshold is one of many possible implementations and requires repeated forest fits. Natural next steps are to extend the theory to nonzero SNR, adaptive thresholds and deeper trees. Since the bias affects the structure of the fitted trees, it would also be interesting to study its consequences for prediction.

\section{Code availability}
Python code of the simulations mentioned in this paper can be found at \url{https://git.uni-regensburg.de/behr-group-public/max-selection-bias-in-rf}.

\section{Acknowledgments}
We thank Bin Yu and Zachary Rewolinski for helpful discussions that inspired this project. 
This project was funded by the Deutsche Forschungsgemeinschaft (DFG, German Research Foundation), project number 509149993, TRR 374, and project number 426795949, RTG 2620.
\printbibliography

\appendix

\newpage
\section{Additional simulations for the max-selection bias of MDI}
\label{app:additional-simulations}
In this section, we include additional simulation results to supplement Section~\ref{sec:null-law}. We first show finite-sample approximations to Theorem~\ref{thm:null-mdi-perfect-block} and Theorem~\ref{prop:ratio-increasing-in-rho}, and then show how the bias of Figure~\ref{fig:importance-study} extends to classification, other feature distributions and smaller \texttt{max\_features} choices. 

\begin{figure}[hbp]
    \centering
    \includegraphics{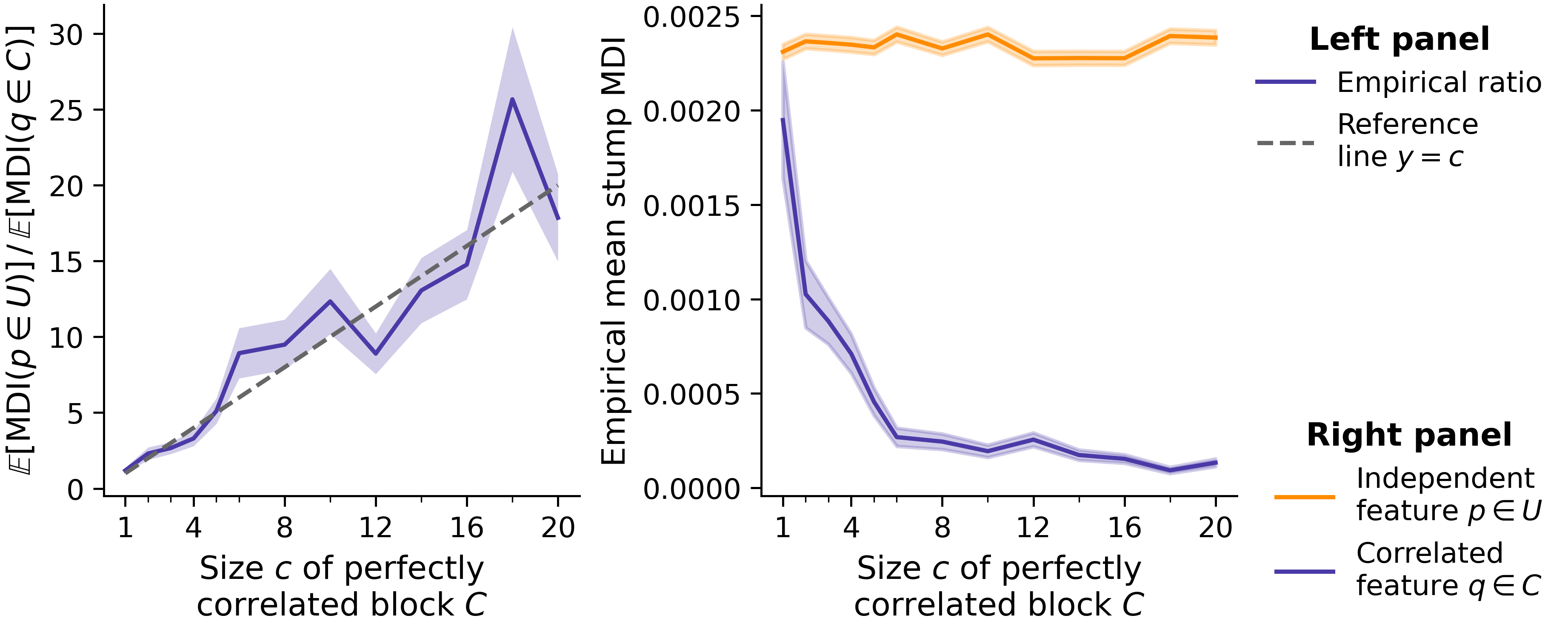}
    \caption{MDI of a decision stump with $u=20$ independent and $c$ perfectly correlated Bernoulli features as a function of $c$, for an independent response and $N=100$. Left: ratio of the mean MDI of an independent feature to that of a correlated feature, with the limit $c$ of Theorem~\ref{thm:null-mdi-perfect-block} (dashed line). Right: the two mean MDI values. The ratio follows the limit $c$ up to Monte Carlo error. The MDI of an independent feature stays constant in $c$, while that of a correlated feature decays as the block shares its MDI among more features.}
    \label{fig:stump-simulation}
\end{figure}

To validate Theorem~\ref{thm:null-mdi-perfect-block} beyond the asymptotic limit, we conduct a finite-sample simulation with binary features at a decision stump. We consider symmetric Bernoulli features, with $u=20$ independent features and $c\in\{1, 2, 3, 4, 5, 6, 8, 10, 12, 14, 16, 18, 20\}$ perfectly correlated features, and an independent standard normally distributed response. We draw $N=100$ samples. Figure~\ref{fig:stump-simulation} plots the empirical MDI ratio between independent and correlated features as a function of block size $c$. The ratio increases approximately linearly in $c$, tracking the theoretical prediction of $c$ from Theorem~\ref{thm:null-mdi-perfect-block}. Notably, this holds at finite $N$, confirming that the bias manifests already at finite sample size, here $N=100$. 

\begin{figure}
    \centering
    \includegraphics{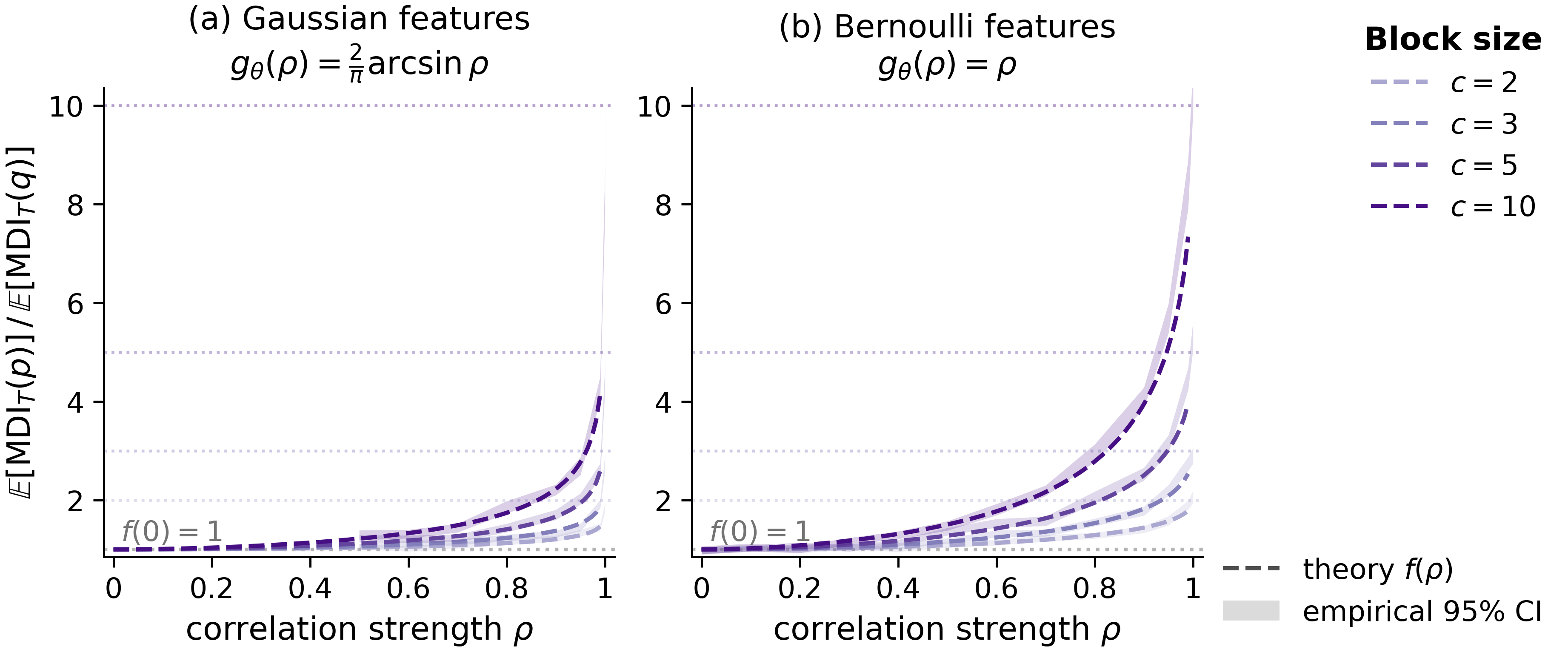}
    \caption{Ratio of the mean MDI of an independent feature to that of a correlated feature in a decision stump as a function of $\rho$, for $u=1$, block sizes $c\in\{2,3,5,10\}$, an independent response and $N=100$. (a) Gaussian features with $\theta=0$. (b) Symmetric Bernoulli features with $\theta=\tfrac12$. The empirical ratio (shaded $95\%$ confidence bands) increases in $\rho$ and tracks the limit $f(\rho)$ of Theorem~\ref{prop:ratio-increasing-in-rho} (dashed curves, computed from \eqref{eq:f-integrals}). The two limits differ only through the split-indicator correlation, which is $g_0(\rho)=\tfrac{2}{\pi}\arcsin\rho$ in (a) and $g_{1/2}(\rho)=\rho$ in (b).}
    \label{fig:rho-simulation}
\end{figure}

For Theorem~\ref{prop:ratio-increasing-in-rho}, we conduct a finite-sample simulation with Gaussian and symmetric Bernoulli features at a decision stump with split threshold $\theta=0$ and $\theta=\tfrac12$, respectively. We consider $u=1$ independent feature, $c\in\{2,3,5,10\}$ correlated features and an independent standard normally distributed response. We draw $N=100$ samples in each of $10{,}000$ Monte Carlo repetitions. Figure~\ref{fig:rho-simulation} plots the ratio of the Monte Carlo mean MDI of the independent feature to that of a correlated feature as a function of the correlation strength $\rho$. The ratio increases monotonically in $\rho$, closely tracking the theoretical prediction $f(\rho)$ from Theorem~\ref{prop:ratio-increasing-in-rho}. The dashed curves in Figure~\ref{fig:rho-simulation} evaluate
\eqref{eq:f-representation}. By Lemma~\ref{lem:blockmax}(iii) and (iv), with $F_U = G^u$ and $G'$ the density of $\chi^2_1$,
\begin{equation}\label{eq:f-integrals}
  \mu_U(s) = \int_0^\infty x\,G(x)^{u-1}G'(x)\,F_C(x;s)\,\mathrm{d}x,
  \qquad
  \mu_C(s) = \frac{1}{c}\int_0^\infty x\,G(x)^{u}\,
    \partial_x F_C(x;s)\,\mathrm{d}x.
\end{equation}
The representation $Z_p = \sqrt{s}\,Z_0 + \sqrt{1-s}\,\varepsilon_p$, $p \in C$, from the proof of Proposition~\ref{prop:proxy-ratio}
gives
\[
  F_C(x;s) = \mathbb{E}\Bigl[\Bigl(
    \Phi\Bigl(\tfrac{\sqrt{x}-\sqrt{s}\,Z_0}{\sqrt{1-s}}\Bigr)
    - \Phi\Bigl(\tfrac{-\sqrt{x}-\sqrt{s}\,Z_0}{\sqrt{1-s}}\Bigr)
  \Bigr)^{c}\Bigr].
\]
We evaluate this expectation by Gauss--Hermite quadrature with 80 nodes and the integrals over $x$ by Gauss--Legendre quadrature with 400 nodes on $[0,60]$, at $s = g_\theta(\rho)$ for 120 equally spaced values of
$\rho \in [0, 0.99]$.

For Gaussian features (left panel) the ratio increases only slightly up to $\rho=0.5$. For Bernoulli features (right panel) it already grows at moderate correlation. The two panels differ only through $g_\theta(\rho)$, the correlation of the split indicators $\mathbf 1\{X_p\le\theta\}$ and $\mathbf 1\{X_q\le\theta\}$ for distinct $p,q\in C$ (Lemma~\ref{lem:block-laws}). The proof of Theorem~\ref{prop:ratio-increasing-in-rho} shows that $f(\rho)$ depends on the feature law and on $\theta$ only through $g_\theta(\rho)$. For Bernoulli features we have $g_{1/2}(\rho)=\rho$, and for Gaussian features $g_0(\rho)=\tfrac{2}{\pi}\arcsin\rho$. So for the same $c$ and $u$, the limit for Gaussian features at $\rho$ equals the limit for Bernoulli features at $\tfrac{2}{\pi}\arcsin\rho\le\rho$. For example, the Gaussian limit at $\rho=0.5$ equals the Bernoulli limit at $\rho=\tfrac13$. Since $f$ is increasing, the Gaussian limit lies at or below the Bernoulli limit at every $\rho$, with equality at $\rho\in\{0,1\}$. 

We now assess whether the ranking behavior of Figure~\ref{fig:importance-study} extends to classification. We follow the same setting as for Figure~\ref{fig:importance-study}, including the four feature groups C-Sig, C-Noise, I-Sig and I-Noise. For classification we generate the binary response by thresholding a noisy linear signal at zero, in which the C-Sig and I-Sig groups have the same explained variance, with the noise variance scaled to match a target $\mathrm{SNR}\in \{0, 0.01, 0.1\}$. For $\mathrm{SNR}=0$, the response is drawn Bernoulli(0.5) independently of every feature. We train a \texttt{RandomForestClassifier} with 100 trees and all other settings as in Section~\ref{sec:simulation}, and compute the same four FI measures: MDI, in-sample permutation importance, TreeSHAP, and LosawMDI. Permutation importance is scored by accuracy and TreeSHAP explains the predicted class probability. Each setting is averaged over $100$ Monte Carlo repetitions.

\begin{figure}[tbp]
    \centering
    \includegraphics{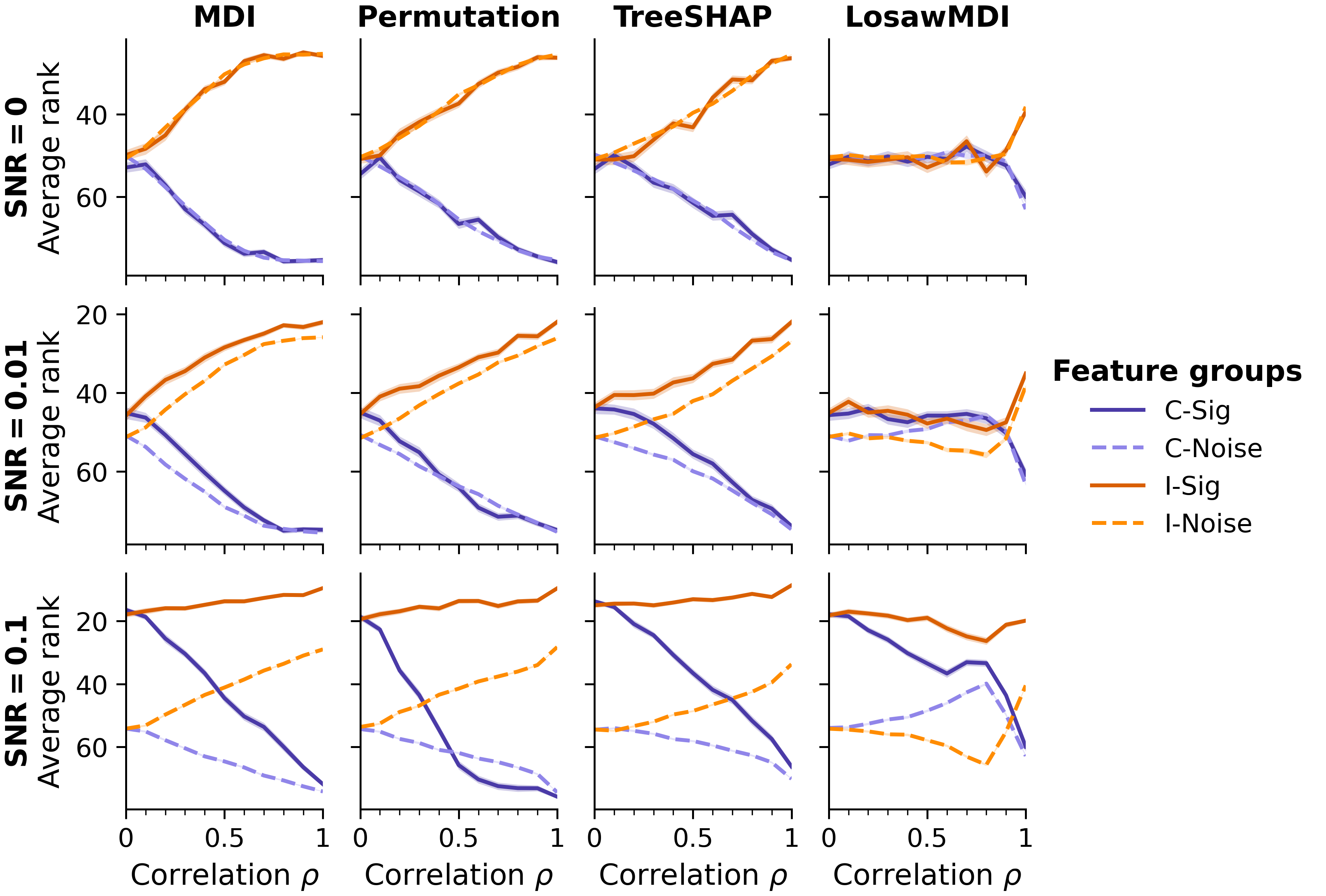}
    \caption{As Figure~\ref{fig:importance-study}, but for classification. MDI, permutation importance and TreeSHAP again increasingly rank the independent features ahead of the correlated ones as $\rho$ grows. Under all three, independent noise outranks correlated signal for all $\rho\geq0.7$ at $\mathrm{SNR}=0.1$. LosawMDI keeps correlated signal ahead of independent noise up to $\rho=0.9$ at this SNR, as in regression.}

    \label{fig:classification-importance-study}
\end{figure}

Figure~\ref{fig:classification-importance-study} shows that the max-selection bias documented for MDI in the regression case (Figure~\ref{fig:importance-study}) also appears for classification MDI: as $\rho$ grows, independent noise is ranked as more important than correlated noise even at $\mathrm{SNR}=0$, where the response is independent of every feature. Permutation importance and TreeSHAP inherit the bias, consistent with the regression results. At $\mathrm{SNR}=0.1$ C-Sig falls behind I-Noise from $\rho=0.4$ for permutation importance, around $\rho=0.5$ for MDI and from $\rho=0.7$ for TreeSHAP. LosawMDI shows the same nonmonotone behavior as in the regression case and correctly separates the signal groups for $\mathrm{SNR}\in\{0.01,0.1\}$ at moderate correlation. At $\mathrm{SNR}=0.1$ it keeps C-Sig ahead of I-Noise up to $\rho=0.9$. The I-Sig group plays the same role as in regression: it carries the same signal as C-Sig but outside the block, and MDI, permutation importance and TreeSHAP do not penalize it as $\rho$ grows, so the classification results too locate the effect in the dependence structure rather than in the signal.

\begin{figure}[tbp]
    \centering
    \includegraphics{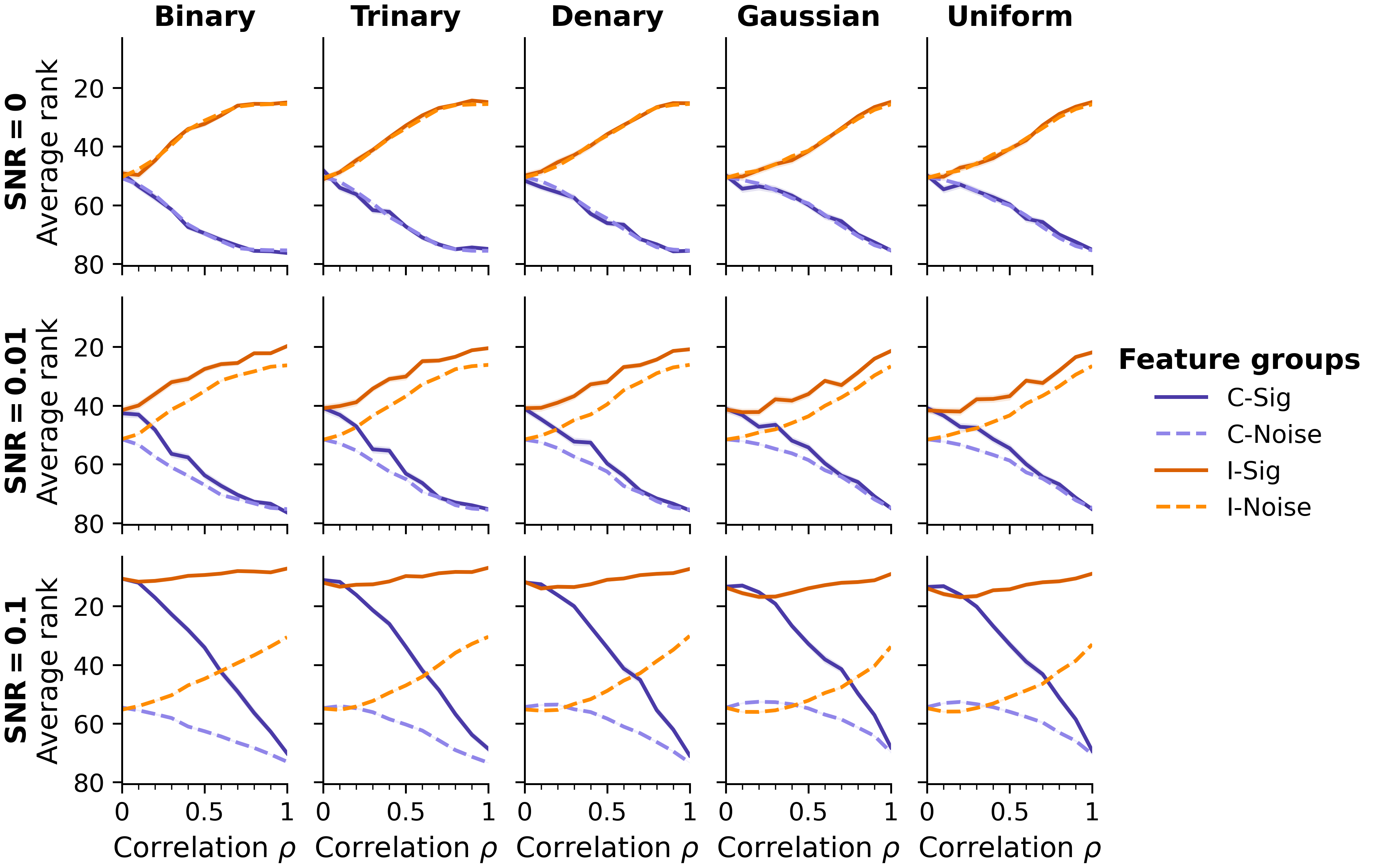}
    \caption{Average MDI rank (lower rank means more important) of the four feature groups of Figure~\ref{fig:mdi_ranks} as a function of $\rho$, for five feature distributions (columns) and three SNR levels (rows). For every distribution, MDI increasingly ranks the independent features ahead of the correlated ones as $\rho$ grows. At $\mathrm{SNR}=0$, the two blocks separate faster in $\rho$ when the features admit fewer split points.}

    \label{fig:additional-simulations}
\end{figure}

\begin{figure}[tbp]
    \centering
    \includegraphics{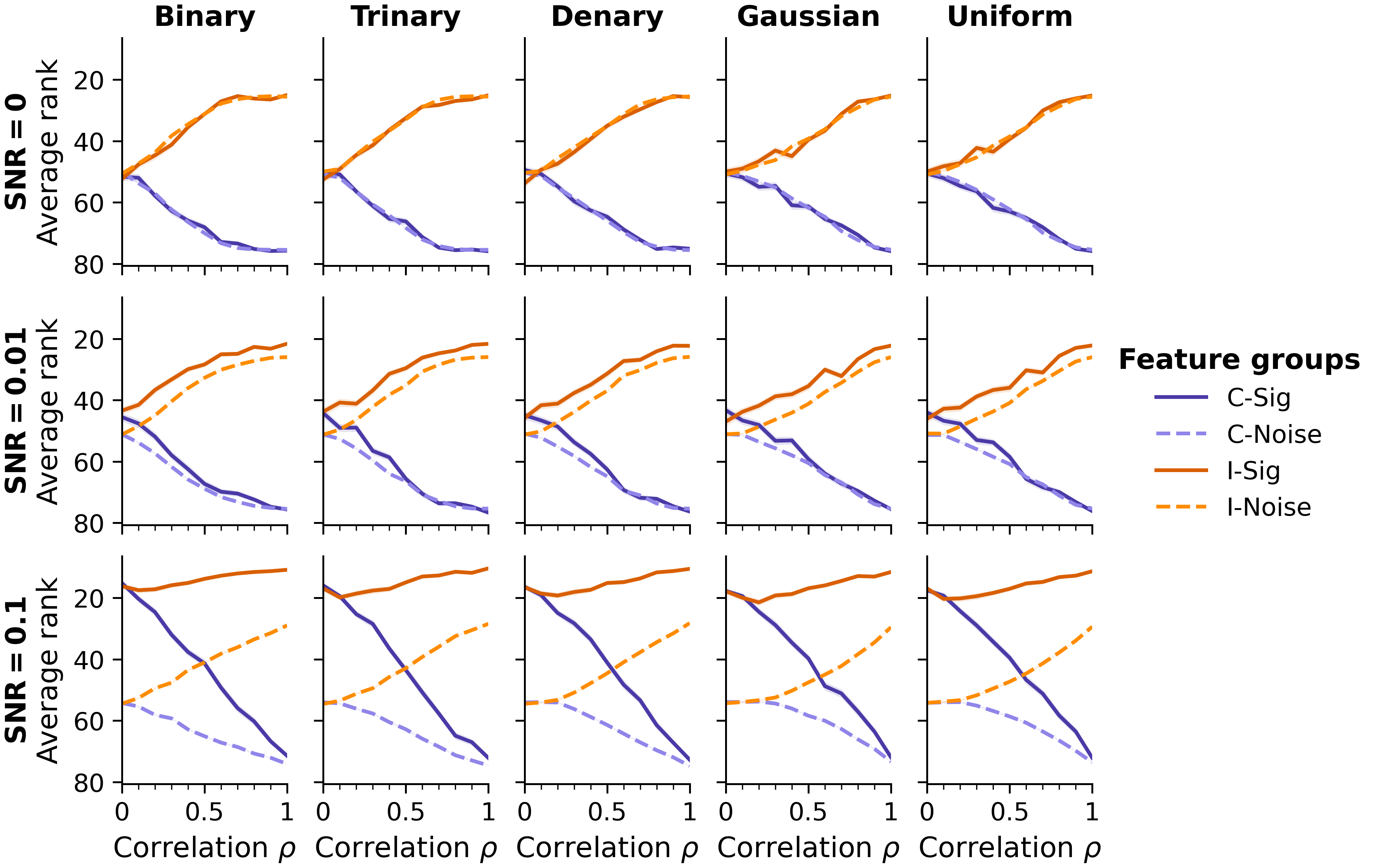}
    \caption{As Figure~\ref{fig:additional-simulations}, but for classification. The bias again appears for every feature distribution. At $\mathrm{SNR}=0$, the two blocks separate faster in $\rho$ when the features admit fewer split points.}
    \label{fig:additional-simulations-classification}
\end{figure}

Furthermore, we show that the max-selection bias is present not only under binary features, where the response-independent randomized split assumption holds, but also extends to features with more admissible split points, namely trinary, denary, Gaussian and uniform features.
We follow the setting of the simulation of Section~\ref{sec:simulation}, except that we vary the feature distribution between binary, trinary, denary, Gaussian and uniform features. With $Z\sim\mathcal N(0,\Sigma_r)$ as in Example~\ref{ex:mdi-ranks} and $r$ chosen such that $\Corr(X_p,X_q)=\rho$ for $p\neq q$ in $C$, we set $X_p=\sum_{j=1}^{k-1}\mathbf 1\{Z_p>\Phi^{-1}(j/k)\}$ with $k=2,3,10$ for binary, trinary and denary features, $X_p=Z_p$ for Gaussian and $X_p=\Phi(Z_p)$ for uniform features, where $\Phi$ is the standard normal distribution function. The results are shown in Figure~\ref{fig:additional-simulations}. We see that the max-selection bias is present for all feature distributions, and therefore is not an artifact of the binary working example or the randomized split assumption. Additionally, we see that at the two endpoints $\rho\in\{0,0.99\}$, the feature ranking is essentially invariant to the number of admissible split points. Nevertheless, the rankings in the feature groups diverge faster for features with fewer admissible split points.
We now consider the case of classification trees. We follow the same setting, including the feature generation, as for regression trees in Figure~\ref{fig:additional-simulations}, but binarize the regression function. We see in Figure~\ref{fig:additional-simulations-classification} that the max-selection bias is present for classification trees as well, and that the bias is more pronounced for features with few admissible split points, which is similar to the regression case.
Theorem~\ref{thm:null-mdi-perfect-block} and Theorem~\ref{prop:ratio-increasing-in-rho} attribute the max-selection bias to the size of the pool of (perfectly) correlated candidate splits competing at a node. Restricting
\texttt{max\_features} (mtry) caps this pool directly, since only a random subset of features is offered as a candidate at each split, so we check whether shrinking it mitigates the bias. We follow the data-generating model and RF settings of Section~\ref{sec:simulation} and compute MDI, while varying \texttt{max\_features} over $\{\sqrt{P}, \log_2 P, P/3, P/2, P\}$.

\begin{figure}[tbp]
    \centering
    \includegraphics{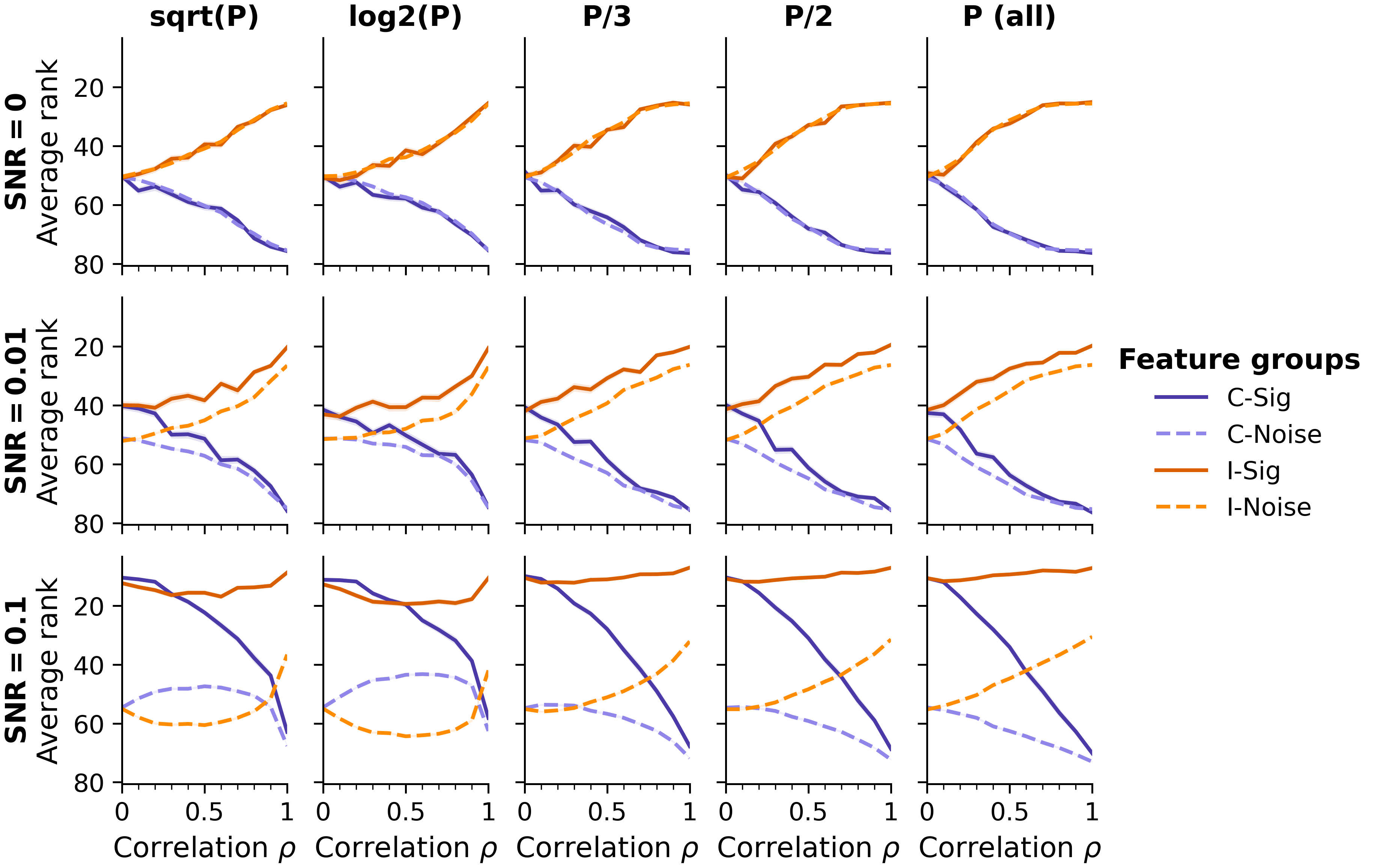}
    \caption{Average MDI rank (lower rank means more important) of the four feature groups of Figure~\ref{fig:mdi_ranks} as a function of $\rho$, for five values of \texttt{max\_features} (columns) and three SNR levels (rows). A smaller \texttt{max\_features} weakens the bias but does not remove it. At $\mathrm{SNR}=0.1$, independent noise outranks correlated signal from about $\rho=0.6$ when all $P$ features are considered, but only at $\rho=0.99$ for $\sqrt{P}$ and $\log_2 P$.}

    \label{fig:max-features-study}
\end{figure}

At $\mathrm{SNR}=0$, $Y$ is independent of every feature, so there is no signal group to speak of: the C-Sig and C-Noise curves coincide, as do the I-Sig and I-Noise curves, and the two blocks diverge from a common rank of $\frac{P+1}{2}$ as soon as $\rho > 0$ regardless of \texttt{max\_features}. The bias is therefore present at every pool size. At $\mathrm{SNR}=0.01$ and $\mathrm{SNR}=0.1$, smaller mtry weakens the bias at a fixed $\rho$ without removing its growth in $\rho$. This mitigation is more pronounced at $\mathrm{SNR}=0.1$. For $\sqrt{P}$ and $\log_2 P$ at $\mathrm{SNR}=0.1$, the dilution effect even dominates among the noise features: C-Noise is ranked ahead of I-Noise up to $\rho=0.8$ and $\rho=0.9$, respectively. C-Sig nevertheless falls behind I-Sig from $\rho=0.4$ and $\rho=0.6$, respectively. I-Sig also loses rank up to moderate $\rho$, so a small pool does not make the ranking neutral either.

\section{Additional simulations for the max-selection bias across different FI methods}
\label{app:classification-importance-study}
We perform the simulations of Section~\ref{sec:simulation} for the four held-out FI methods MDI+, MDI-oob, MDA and CFI. Section~\ref{sec:simulation} shows that the in-sample FI methods inherit the max-selection bias, while LosawRF shows no bias up to $\rho=0.9$. Here we ask whether held-out methods show a similar bias, as they still use the same tree structures as MDI, or if the held-out scoring reduces the bias. We add four such measures and repeat both the equicorrelated block design of Section~\ref{sec:synthetic} and the case study of Section~\ref{sec:case-study}.

All four measures score the same RF as MDI. MDI+ \citep{agarwalIntegratingRandomForests2025} builds on the result that, for a single tree, the MDI of a feature equals the unnormalized $R^2$ of regressing the response on the decision stumps that split on that feature. It replaces this least-squares fit by a regularized generalized linear model and evaluates the fit out of sample. We use ridge regression on the stumps alone, $R^2$ as the similarity metric and leave-one-out predictions. MDI-oob \citep{liDebiasedMDIFeature2019a} evaluates the MDI decomposition of each tree on its out-of-bag (OOB) sample. MDA~\citep{breimanRandomForests2001} is the drop in OOB $R^2$ after permuting a feature, averaged over $5$ permutations and over trees. These three measures are unconditional. Conditional feature importance (CFI) instead replaces a feature by a draw from its conditional law given all other features and records the increase in loss on held-out data. We compute CFI with \texttt{fippy} \cite{stroblConditionalVariableImportance2008, Knig2020RelativeFI}, using its Gaussian conditional sampler, squared-error loss and $5$ draws. Note that here the Gaussian conditional sampler is misspecified for binary features.
\paragraph{Synthetic simulation.}
We use the data-generating model, the designs, the RF settings and the $100$ Monte Carlo repetitions of Section~\ref{sec:synthetic}. For CFI we draw a test sample of $100$ observations from the same design.

\begin{figure}[ht]
    \centering
    \includegraphics{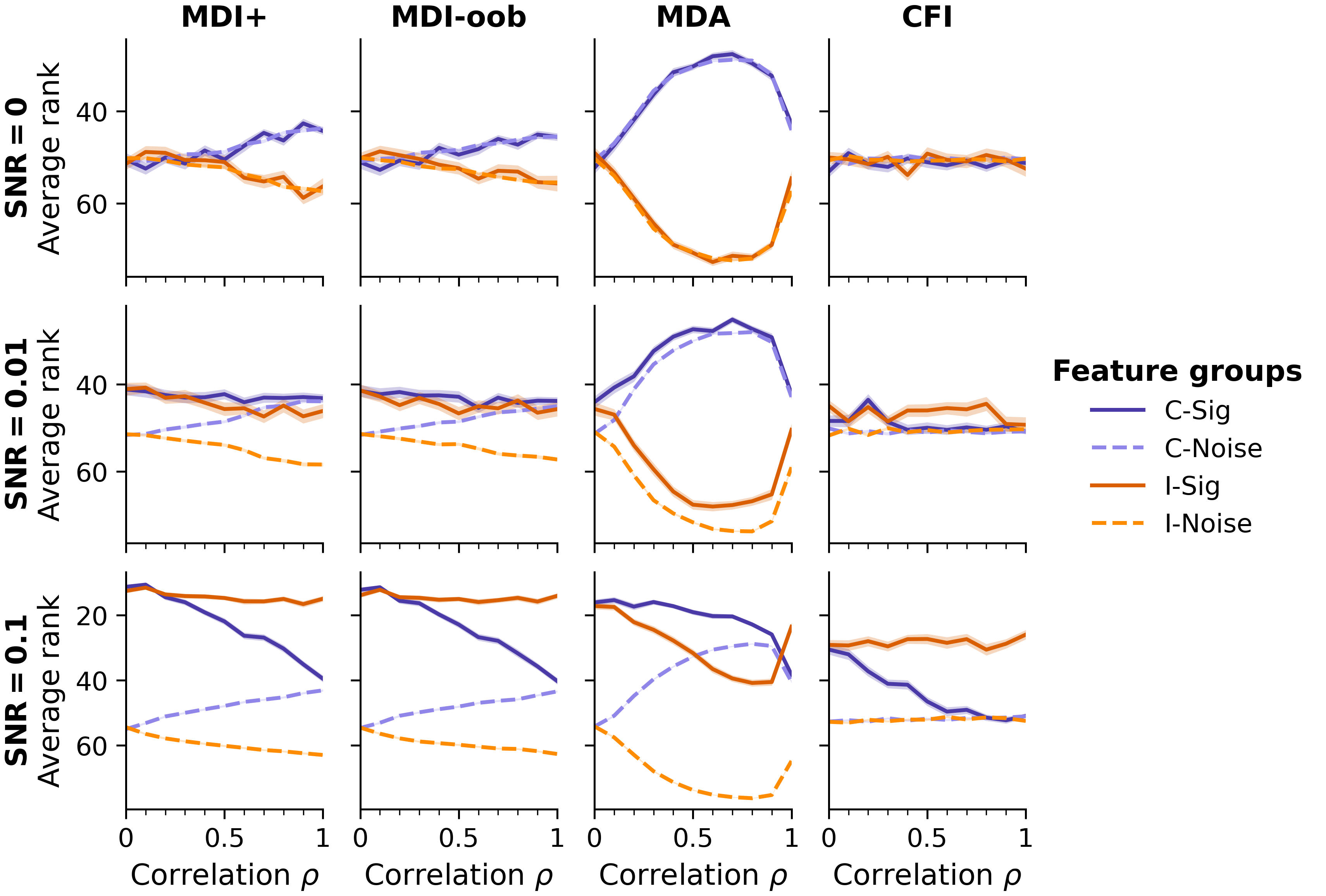}
    \caption{As Figure~\ref{fig:importance-study}, but for four held-out FI methods. At $\mathrm{SNR}=0$, MDI+, MDI-oob and MDA reverse the bias and rank the correlated features ahead of the independent ones for larger $\rho$, whereas CFI ranks all groups alike. The reversal is strongest for MDA, where correlated noise outranks independent signal for all $\rho\geq0.2$ at $\mathrm{SNR}=0.01$. At $\mathrm{SNR}=0.1$, CFI ranks correlated signal closer to the noise as $\rho$ grows.}

    \label{fig:held-out-simulation}
\end{figure}

At $\mathrm{SNR}=0$, CFI is the only method here that ranks the four groups alike (Figure~\ref{fig:held-out-simulation}). MDI-oob behaves almost exactly like MDI+. Both rank the correlated block ahead of the independent block, with a gap that widens in $\rho$. MDA reverses the bias far more strongly. At $\rho=0.7$ the correlated block has average rank about $28$ and the independent block about $72$. Unconditional permutation breaks the dependence within the block, and \citet{stroblConditionalVariableImportance2008} show that this inflates the importance of correlated features. CFI keeps all four groups within about four ranks of each other at every $\rho$.

At positive SNR the held-out measures differ mainly in how they rank C-Sig. For MDI-oob and MDI+ at $\mathrm{SNR}=0.1$, C-Sig loses importance as $\rho$ increases, while C-Noise rises at the same time. Both signal groups nevertheless stay ahead of both noise groups up to moderate correlation. MDA ranks pure noise above signal. C-Noise overtakes I-Sig from $\rho=0.2$ at $\mathrm{SNR}=0.01$ and from about $\rho=0.5$ at $\mathrm{SNR}=0.1$. CFI keeps I-Sig ahead and pulls C-Sig toward the noise as $\rho$ grows. At $\mathrm{SNR}=0.1$, C-Sig falls in ranks to the level of the noise groups from $\rho=0.8$. This is what a conditional measure should report. Given its correlated partners, a C-Sig feature adds little, so the decline reflects a different estimand and not the max-selection bias. The cost shows at $\mathrm{SNR}=0.01$, where CFI separates no group from the noise and all four groups lie between ranks $44$ and $52$.

\paragraph{Case study.}
We repeat the case study of Section~\ref{sec:case-study} with MDI+, MDI-oob, MDA and CFI. The genotype matrix, the signal and noise groups, the RF settings and the $100$ replications per SNR are those of Section~\ref{sec:case-study}. CFI needs held-out data, which the case study does not otherwise set aside. For CFI only, we therefore use an 80/20 train-test split.

\begin{figure}[ht]
    \centering
    \includegraphics{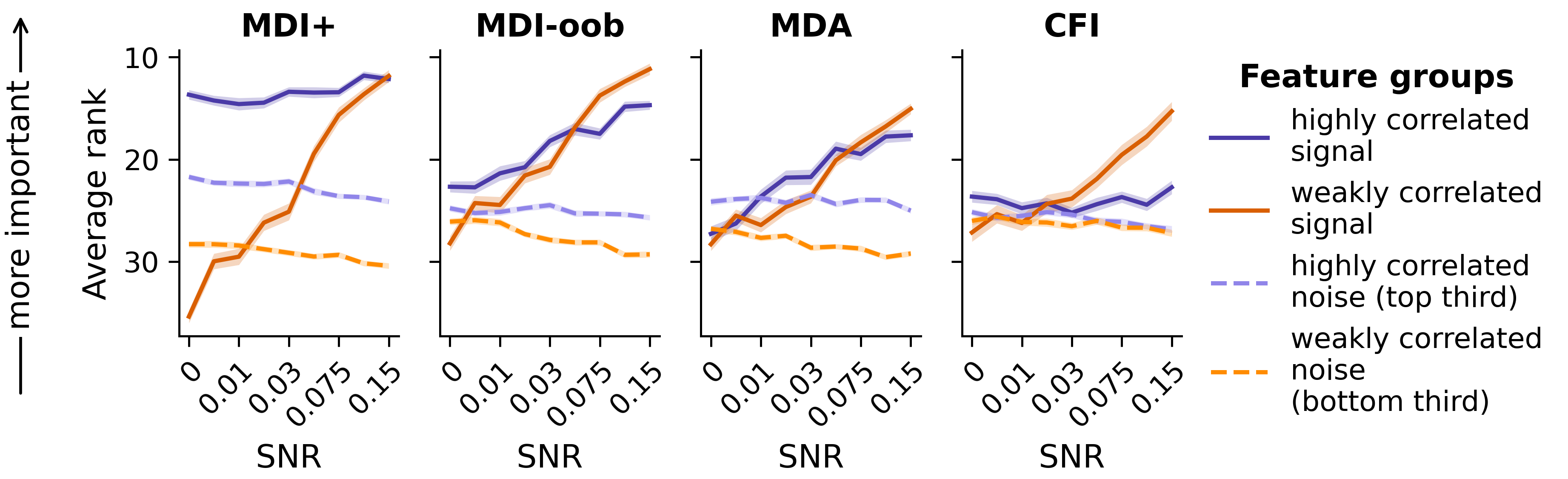}
    \caption{As Figure~\ref{fig:case-study-crossover}, but for four held-out FI methods. MDI+, MDI-oob and MDA rank highly correlated noise ahead of weakly correlated noise at every SNR. CFI ranks the two noise groups alike, but only the weakly correlated signal clearly separates from them as the SNR grows.}

    \label{fig:held-out-case-study}
\end{figure}

On the real genotypes, the unconditional held-out measures again favor the more dependent variants, and CFI comes closest to a neutral ranking (Figure~\ref{fig:held-out-case-study}) at $\mathrm{SNR}=0$. MDI+ ranks the highly correlated signal group on top at every SNR up to $0.1$, including $\mathrm{SNR}=0$. At $\mathrm{SNR}=0.15$ both signal groups have average rank about $12$. The top-third noise is ranked ahead of the bottom-third noise at every SNR. MDI-oob orders the two noise groups in the same way, with smaller gaps. It ranks the highly correlated signal group on top up to $\mathrm{SNR}=0.03$, and the weakly correlated signal group from $\mathrm{SNR}=0.075$. MDA also ranks the top-third noise ahead of the bottom-third noise at every SNR. The highly correlated signal group overtakes the noise groups from $\mathrm{SNR}=0.02$. It is ranked ahead of the weakly correlated signal group from $\mathrm{SNR}=0.01$ to $0.05$, but slightly behind it from $\mathrm{SNR}=0.075$. In Figure~\ref{fig:held-out-simulation}, in contrast, MDA keeps C-Sig ahead of I-Sig up to $\rho=0.9$ at both positive SNRs. Under CFI the two noise groups are ranked alike at every SNR. Only the weakly correlated signal separates from the noise, from $\mathrm{SNR}=0.03$ on, and reaches rank $15$ at $\mathrm{SNR}=0.15$. The highly correlated signal group stays within about four ranks of the noise groups at every SNR.

Holding data out therefore removes the in-sample credit that drives the bias of MDI, but the ranking still depends on the correlation structure. MDI-oob, MDI+ and MDA reverse the bias, and MDA does so strongly enough to rank correlated noise above independent signal. CFI comes closest to neutral at $\mathrm{SNR}=0$, but it answers a conditional question and loses correlated signal as $\rho$ grows.

\section{Curation and feature selection for the genotype case study}
\label{app:case-study}
This section documents the data curation and the feature-selection rule behind the case study of Section~\ref{sec:case-study}, and shows the correlation structure of the retained panel.

The phenotype is DTF1 (AraPheno ID $703$), days until emergence of
visible flowering buds \citep{10.1093/nar/gkw986}. After removing
missing values and duplicate accessions, $936$ accessions remain. For
these accessions we retrieved the regional variant call format file of a window of $\pm50$\,kilobases
around the \emph{FRIGIDA} candidate locus (At4g00650.1, chromosome 4) from
the 1001 Genomes project \citep{alonso-blanco1135Genomes2016}. We chose
\emph{FRIGIDA} over the second candidate locus, \textit{FLOWERING LOCUS C} (\textit{FLC}), for its larger
linkage block. In the \emph{FRIGIDA} window $42$ variants have
$R^2\ge 0.6$ with the local lead variant, against one in the \emph{FLC}
window.

We kept biallelic single nucleotide polymorphisms (SNPs), coded as alternate-allele dosages. We removed
reference-only, non-SNP, multiallelic and invariant rows, and variants
with more than $10\%$ missingness or minor allele frequency below $1\%$.
This leaves $1{,}783$ SNPs, whose missing calls are mean-imputed.
Imputed dosages are then rounded back to $\{0,1,2\}$, and variants with
minor allele frequency below $5\%$ are removed. This leaves $920$
candidate variants.

\begin{figure}[!ht]
    \centering
    \includegraphics{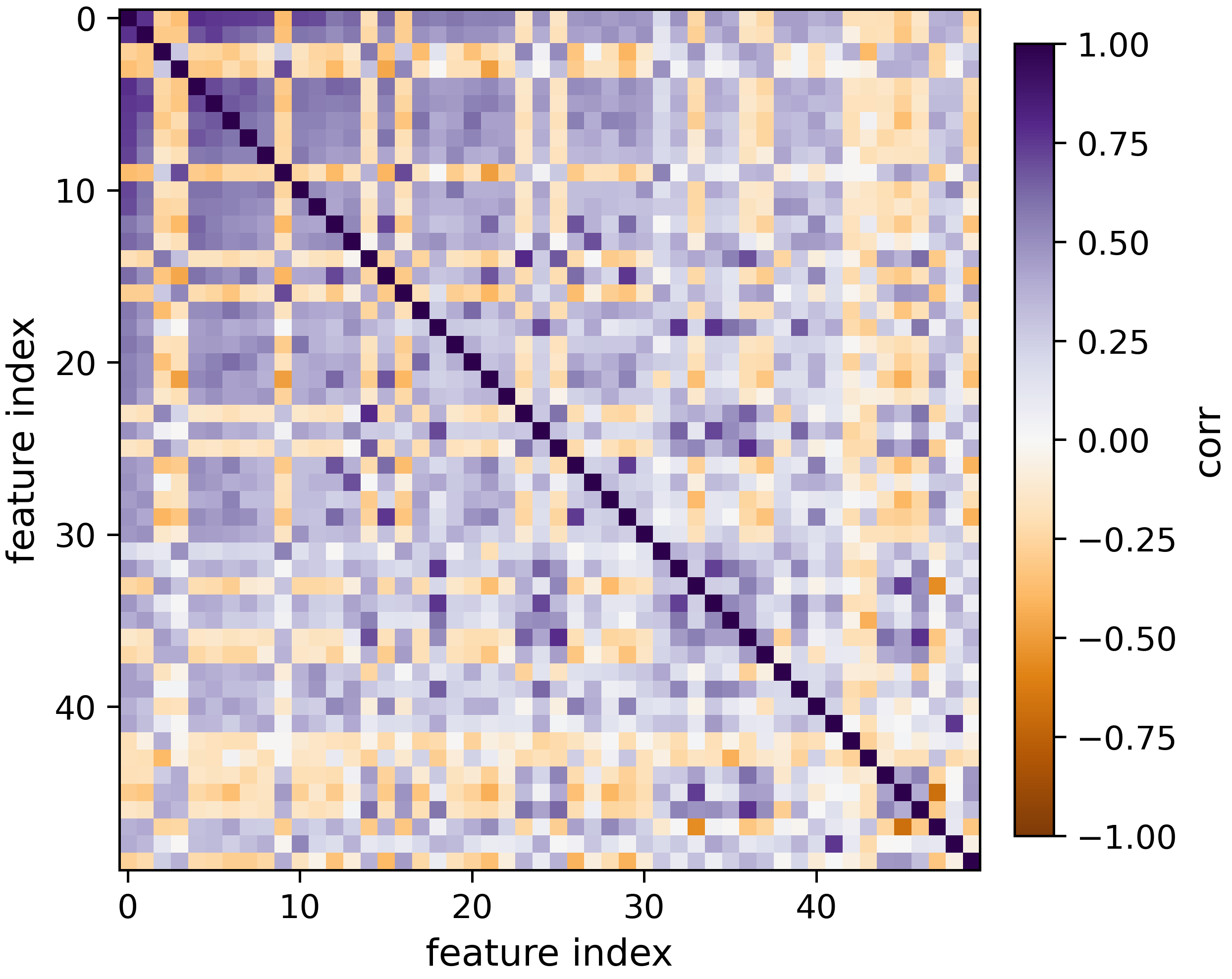}
    \caption{Pearson correlation matrix of the $50$ \emph{FRIGIDA} variants used in Section~\ref{sec:case-study}. The structure is graded and irregular with overlapping partial blocks, unlike the equicorrelated block and independent features of Assumption~\ref{ass:dgp}.}

    \label{fig:case-study-corr}
\end{figure}

The $50$ variants are selected greedily under a hard cap: every pair has
absolute correlation below $0.8$. We first take five anchors, the
variants most correlated with DTF1 in absolute value that satisfy the
cap. We then add the remaining candidates in decreasing order of their
largest absolute correlation with an anchor, skipping any that violate
the cap. Assigning each variant to its most correlated anchor gives
groups of $22$, $9$, $8$, $6$ and $5$ variants. The anchors themselves
correlate up to $0.77$, so the groups overlap
(Figure~\ref{fig:case-study-corr}). For the case study, the missing calls
of the $50$ selected variants are instead imputed with the major-allele
homozygote. Their observed calls are all homozygous, so all $50$ variants
are binary.

DTF1 enters only this selection. The response of
Section~\ref{sec:case-study} is simulated, so the case study uses the
linkage structure of the window and not its association with flowering
time.

\section{Calibration of the rESS threshold}
\label{app:eta-star}
This appendix describes how we find the calibrated threshold $\eta^*$ of Section~\ref{sec:ess-calibration}. We compare two fits at $\mathrm{SNR}=0$. The first fit uses the feature matrix $X$. The second uses a control matrix, in which every column of $X$ is permuted independently. The control keeps all marginal laws and removes the dependence.

For a threshold $\eta$ we fit LosawRF on $X$ and on its control, each to $R$ simulated responses drawn independently of the features. We draw them from $\mathcal N(0,1)$ in the regression case and from $\mathrm{Bernoulli}(0.5)$ in the classification case. Let $\bar\nu_p(\eta)$ and $\bar\nu^{\mathrm{perm}}_p(\eta)$ be the shares of feature $p$ in the total LosawMDI of the two fits, averaged over the $R$ replicates. Let $R^2_p$ be the coefficient of determination of the least-squares regression of $X_p$ on $X_{-p}$. The dependence slope $S(\eta)$ is the least-squares slope of $\log\bigl(\bar\nu_p(\eta)/\bar\nu^{\mathrm{perm}}_p(\eta)\bigr)$ on $R^2_p$ over the features $p=1,\ldots,P$. A negative slope $S(\eta)<0$ indicates undercorrection, and a positive slope $S(\eta)>0$ indicates overcorrection.

A bootstrap resamples the observed and the control replicates independently, $500$ times. It provides the test in step~2 and a $95\%$ percentile interval for $\eta^*$. We select $\eta^*$ in four steps.
\begin{enumerate}
    \item \emph{Grid.} We compute $S$ on a grid of thresholds in $[0.6,1]$, with the same seeds at every $\eta$.
    \item \emph{Gate.} If $S(1)$ is not significantly negative, we set $\eta^*=1$ and stop. The test is a one-sided bootstrap $z$-test with cutoff $1.96$.
    \item \emph{Root.} We fit a nonincreasing isotonic regression of $S$ on the grid. Its root, interpolated linearly between grid points, is $\eta^*$. 
    \item \emph{Extension.} If the fit is negative on the whole grid, we add thresholds below it, in steps of $0.05$ down to $0.05$ and then of $0.01$ down to $0.01$, until the fit has a root. If it stays negative down to $\eta=0.01$, we set $\eta^*=0.01$.
\end{enumerate}

In every simulation study, each Monte Carlo run draws its own feature matrix, which we calibrate with the settings of that study and $R=10$. Table~\ref{tab:eta-star} lists the median of $\eta^*$ over the $100$ feature matrices per $\rho$ for the regression design of Section~\ref{sec:synthetic} and the classification design of Appendix~\ref{app:additional-simulations}. For the genotype matrix of Section~\ref{sec:case-study} we use $R=1{,}000$ and obtain $\eta^*=0.860$, with $95\%$ percentile interval $[0.850,0.870]$.

\begin{table}[ht]
    \centering
    \small
    \setlength{\tabcolsep}{4pt}
    \begin{tabular}{@{}llccccccccccc@{}}
    \toprule
    & $\rho$ & $0$ & $0.1$ & $0.2$ & $0.3$ & $0.4$ & $0.5$ & $0.6$ & $0.7$ & $0.8$ & $0.9$ & $0.99$ \\
    \midrule
    Regression & $\eta^*$ & 1.000 & 0.996 & 0.968 & 0.958 & 0.951 & 0.942 & 0.932 & 0.916 & 0.889 & 0.777 & 0.010 \\
    Classification & $\eta^*$ & 1.000 & 1.000 & 0.963 & 0.952 & 0.942 & 0.932 & 0.919 & 0.900 & 0.855 & 0.602 & 0.010 \\
    \bottomrule
    \end{tabular}
    \caption{For $\rho\ge0.2$ the classification thresholds lie below the regression thresholds, and $\eta^*$ falls from about $0.97$ at $\rho=0.2$ to $0.78$ (regression) and $0.60$ (classification) at $\rho=0.9$. At $\rho=1$, which we evaluate at $\rho=0.99$, $S$ stays negative down to the extension floor and no threshold removes the bias.}
    \label{tab:eta-star}
\end{table}

\section{Proofs}
\label{app:stump-proof}
We prove the three main results of the paper, Theorem~\ref{thm:null-mdi-perfect-block}, Theorem~\ref{prop:ratio-increasing-in-rho} and Theorem~\ref{thm:losaw}. The proofs are based on a series of lemmas, which we state and prove first.
Throughout, for a node $t$ and a feature $p$ with candidate split $(p,S_p)$, let
$E_N^p:=\{n^p_{t_L}\ge1,\ n^p_{t_R}\ge1\}$ be the event that this split is nontrivial, that is, both children are nonempty, and let $E_N:=\bigcap_{p=1}^P E_N^p$.
\subsection{Proof of Theorem~\ref{thm:null-mdi-perfect-block}}
\begin{lemma}[Joint Gaussian representation of the candidate decreases]
\label{lem:gauss-rep}
Assume \textup{(M0)}, \textup{(M1)}, \textup{(A0)}, and \textup{(A1)}. Let $t$ be the root node,
so $I_t=\{1,\dots,N\}$ and $n_t=N$, and write
$\mathcal G:=\sigma(I^1_{t_L},\ldots,I^P_{t_L})$.
For $p\in\{1,\dots,P\}$ and $i\in I_t$ set
\[
a_{p,i}:=
\begin{cases}
1/n^p_{t_L}, & i\in I^p_{t_L} \text{ and } E_N^p \text{ occurs},\\[0.3em]
-1/n^p_{t_R}, & i\in I^p_{t_R} \text{ and } E_N^p \text{ occurs},\\[0.3em]
0, & \text{otherwise},
\end{cases}
\qquad
c_{pq}:=\sum_{i\in I_t}a_{p,i}\,a_{q,i},
\]
and $\rho_{pq}:=c_{pq}/\sqrt{c_{pp}\,c_{qq}}$ on $E_N^p\cap E_N^q$. Define
\[
D_p:=\sum_{i\in I_t}a_{p,i}Y_i
\qquad\text{and}\qquad
Z_p:=
\begin{cases}
D_p/\bigl(\sigma\sqrt{c_{pp}}\bigr) & \text{on } E_N^p,\\[0.3em]
0 & \text{otherwise}.
\end{cases}
\]
On $E_N^p$ we have $D_p=\bar Y^p_{t_L}-\bar Y^p_{t_R}$ and
$c_{pp}=N/(n^p_{t_L}n^p_{t_R})>0$. For every $p$,
\begin{equation}\label{eq:exact-rep}
\frac{N}{\sigma^2}\,\widehat\Delta_t(p)=Z_p^2 .
\end{equation}
Moreover, the following hold.
\begin{enumerate}
\item[\textup{(i)}] \emph{(Joint law.)} For every $p$, conditionally on $\mathcal G$,
$Z_p\sim\mathcal N(0,1)$ almost surely on $E_N^p$. Conditionally on $\mathcal G$,
the vector $(Z_p)_{p=1}^P$ is centered Gaussian with unit variances and correlation
matrix $(\rho_{pq})_{p,q}$ almost surely on $E_N$. In particular, if
$\mathbb P(E_N)>0$, then conditionally on $E_N$ every candidate decrease has the
same marginal law $\tfrac{\sigma^2}{N}\chi^2_1$.
\item[\textup{(ii)}] \emph{(Indicator correlation.)} Put
$\hat\alpha_p:=n^p_{t_L}/N$, and set 
\[
  \delta_{pq}:=\frac{|I^p_{t_L}\cap I^q_{t_L}|}{N}-\frac{n^p_{t_L}\,n^q_{t_L}}{N^2}.
\] On $E_N^p\cap E_N^q$,
\begin{equation}\label{eq:rho-indicator}
\rho_{pq}=\frac{\delta_{pq}}{\sqrt{\hat\alpha_p(1-\hat\alpha_p)\,
\hat\alpha_q(1-\hat\alpha_q)}} .
\end{equation}
Thus $\rho_{pq}$ is the empirical correlation of the split indicators
$\mathbf 1\{i\in I^p_{t_L}\}$ and $\mathbf 1\{i\in I^q_{t_L}\}$.
\item[\textup{(iii)}] \emph{(Correlation of decreases.)} For all $p,q$, almost
surely on $E_N$,
\begin{equation}\label{eq:decrease-corr}
\Corr\bigl(\widehat\Delta_t(p),\widehat\Delta_t(q)\mid\mathcal G\bigr)=\rho_{pq}^2 .
\end{equation}
\end{enumerate}
\end{lemma}

\begin{proof}
\emph{Measurability.} At the root $I^p_{t_R}=I_t\setminus I^p_{t_L}$ for every $p$.
Hence the events $E_N^p$ and $E_N$, the counts $n^p_{t_L},n^p_{t_R}$, the
coefficients $a_{p,i}$ and the quantities $c_{pq}$ are $\mathcal G$-measurable,
and $\rho_{pq}$ is $\mathcal G$-measurable on $E_N^p\cap E_N^q$. Each $I^q_{t_L}$ is a subset of the finite set $I_t$, so $\mathcal G$ is generated by the
finitely many pairwise disjoint events $G_A:=\{I^q_{t_L}=A_q\text{ for all }q\}$,
$A=(A_1,\dots,A_P)$, and $M:=(a_{p,i})_{p,i}$ takes a constant value $M_A$ on each $G_A$.

\emph{Representation.} Fix $p$. On $E^p_N$ both children are nonempty, $D_p=\bar Y^p_{t_L}-\bar Y^p_{t_R}$ by the
definition of $a_{p,i}$, and
\[
c_{pp}=\sum_{i\in I_t}a_{p,i}^2
=\frac{n^p_{t_L}}{(n^p_{t_L})^2}+\frac{n^p_{t_R}}{(n^p_{t_R})^2}
=\frac{1}{n^p_{t_L}}+\frac{1}{n^p_{t_R}}
=\frac{N}{n^p_{t_L}n^p_{t_R}}>0,
\]
because $n^p_{t_L}+n^p_{t_R}=N$. We now apply the standard difference-of-means identity
\begin{equation}\label{eq:diff-of-means}
\widehat\Delta_t(p)=\frac{n^p_{t_L}\,n^p_{t_R}}{n_t^2}\bigl(\bar Y^p_{t_L}-\bar Y^p_{t_R}\bigr)^2,
\end{equation}
which gives
\[
\widehat\Delta_t(p)
=\frac{n^p_{t_L}n^p_{t_R}}{N^2}\,D_p^2
=\frac{n^p_{t_L}n^p_{t_R}}{N^2}\,\sigma^2c_{pp}\,Z_p^2
=\frac{\sigma^2}{N}\,Z_p^2 .
\]
On the complement of $E_N^p$ we have $\widehat\Delta_t(p)=0$ by convention, and $Z_p=0$ by definition.
Hence Equation~\eqref{eq:exact-rep} holds everywhere.

\emph{(i)} By \textup{(M0)} and \textup{(M1)} the vector
$Y:=(Y_1,\dots,Y_N)^\top$ is $\mathcal N(0,\sigma^2I_N)$, and by \textup{(A1)} it
is independent of $\mathcal G$. Fix $A$ with
$\mathbb P(G_A)>0$. Conditionally on $G_A$, the vector $Y$ is
still $\mathcal N(0,\sigma^2I_N)$. Hence $(D_1,\dots,D_P)^\top=M_AY$ is
conditionally centered Gaussian with covariance matrix
$\sigma^2M_AM_A^\top=\sigma^2(c_{pq})_{p,q}$. This law may be
degenerate, for example when two features induce the same split.

If $G_A\subset E_N^p$, then $c_{pp}>0$ on $G_A$ and
$Z_p=D_p/(\sigma\sqrt{c_{pp}})$ is conditionally $\mathcal N(0,1)$. If
$G_A\subset E_N$, then all $c_{pp}>0$ on $G_A$. The vector
$(Z_p)_p$ is then the image of $(D_p)_p$ under the constant diagonal matrix
$\operatorname{diag}\bigl((\sigma\sqrt{c_{pp}})^{-1}\bigr)_p$, so it is again
conditionally centered Gaussian, with
\[
\Var(Z_p\mid G_A)=1
\qquad\text{and}\qquad
\Cov(Z_p,Z_q\mid G_A)=\frac{c_{pq}}{\sqrt{c_{pp}\,c_{qq}}}=\rho_{pq}.
\]
Every $G_A$ is either contained in $E_N^p$ or disjoint from it, and
likewise for $E_N$. This proves the first
two claims.
For the last claim, summing $\Pb(Z_p^2\le x,G_A)=F_{\chi^2_1}(x)\,\Pb(G_A)$ over the
$G_A\subset E_N$ and dividing by $\Pb(E_N)>0$ gives, with Equation~\eqref{eq:exact-rep},
the claim.

\emph{(ii)} On $E_N^p$ we have $0<\hat\alpha_p<1$ and
\[
a_{p,i}=\frac{\mathbf 1\{i\in I^p_{t_L}\}-\hat\alpha_p}{N\hat\alpha_p(1-\hat\alpha_p)},
\]
since for $i\in I^p_{t_L}$ both sides equal $1/n^p_{t_L}$, and for $i\in I^p_{t_R}$ both
sides equal $-1/n^p_{t_R}$. On $E_N^p\cap E_N^q$, expanding the product and
summing over $i$ gives
\[
\sum_{i\in I_t}\bigl(\mathbf 1\{i\in I^p_{t_L}\}-\hat\alpha_p\bigr)
\bigl(\mathbf 1\{i\in I^q_{t_L}\}-\hat\alpha_q\bigr)
=|I^p_{t_L}\cap I^q_{t_L}|-N\hat\alpha_p\hat\alpha_q=N\delta_{pq}.
\]
Hence
\[
c_{pq}=\frac{\delta_{pq}}{N\hat\alpha_p(1-\hat\alpha_p)\,\hat\alpha_q(1-\hat\alpha_q)} .
\]
Since $\delta_{pp}=\hat\alpha_p(1-\hat\alpha_p)$, the case $q=p$ gives
$c_{pp}=1/(N\hat\alpha_p(1-\hat\alpha_p))$. Dividing $c_{pq}$ by
$\sqrt{c_{pp}c_{qq}}$ gives Equation~\eqref{eq:rho-indicator}.

\emph{(iii)} Fix $A$ with $G_A\subset E_N$ and
$\mathbb P(G_A)>0$. By the proof of (i), conditionally on
$G_A$ the pair $(Z_p,Z_q)$ is centered bivariate Gaussian with unit
variances and correlation $\rho_{pq}$. Hence $\mathrm{Corr}(Z_p^2,Z_q^2\mid G_A)=\rho_{pq}^2$, the standard identity for the
squares of a centered Gaussian pair with unit variances.
By Equation~\eqref{eq:exact-rep}, $\widehat\Delta_t(p)=(\sigma^2/N)Z_p^2$ for every $p$.
On $E_N$ the conditional variances
$\Var(\widehat\Delta_t(p)\mid\mathcal G)=2\sigma^4/N^2$ are therefore positive,
and the conditional correlation is well defined. Hence the
identities above hold conditionally on $\mathcal G$ almost surely on $E_N$.
Correlations are invariant under the common positive scaling $\sigma^2/N$, which
gives Equation~\eqref{eq:decrease-corr}.
\end{proof}

\begin{lemma}[Unconditional weak limit]
\label{lem:weak-limit}
Assume \textup{(M0)}, \textup{(M1)}, \textup{(A0)}, and \textup{(A1)}, and let $t$ be the root
node. Let $\rho_{pq}$ and $Z_p$ be defined as in Lemma~\ref{lem:gauss-rep}, and
write $R_N:=(\rho_{pq})_{p,q}$ on $E_N$. Assume $\Pb(E_N)\to1$, and let
$R_\infty$ be a deterministic correlation matrix, possibly singular, with
\[
\Pb\bigl(E_N\cap\{\|R_N-R_\infty\|>\eta\}\bigr)\to0
\qquad\text{for every }\eta>0 .
\]
Let $W\sim\mathcal N(0,R_\infty)$. Then $(Z_p)_{p=1}^P\xrightarrow{d}W$ and
\[
\Bigl(\tfrac{N}{\sigma^2}\,\widehat\Delta_t(p)\Bigr)_{p=1}^P
\xrightarrow{d}\bigl(W_p^2\bigr)_{p=1}^P .
\]
\end{lemma}

\begin{proof}
Fix $f\in C_b(\R^P)$. Let $\mathcal K$ be the set of positive semidefinite
$P\times P$ matrices with unit diagonal, let $\|\cdot\|$ be any matrix norm, and
put $g(R):=\int f\,d\,\mathcal N(0,R)$ for $R\in\mathcal K$. By Lévy's continuity theorem, $R\mapsto\mathcal N(0,R)$ is weakly continuous on
$\mathcal K$, also at singular $R$, so $g$ is continuous with $|g|\le\|f\|_\infty$.

On $E_N$ the matrix $R_N$ lies in $\mathcal K$. By
Lemma~\ref{lem:gauss-rep}(i), $\E[f((Z_p)_p)\mid\mathcal G]=g(R_N)$ almost
surely on $E_N$. Since $E_N$ is $\mathcal G$-measurable, this gives
$\E[\mathbf 1_{E_N}f((Z_p)_p)]=\E[\mathbf 1_{E_N}g(R_N)]$. Consequently
\[
\bigl|\E[f((Z_p)_p)]-g(R_\infty)\bigr|
\le\E\bigl[\mathbf 1_{E_N}\,|g(R_N)-g(R_\infty)|\bigr]
+2\|f\|_\infty\,\Pb(E_N^c).
\]
The second term tends to zero since $\Pb(E_N)\to1$, and the first by continuity of $g$
at $R_\infty$, $|g|\le\|f\|_\infty$ and
$\Pb\bigl(E_N\cap\{\|R_N-R_\infty\|>\eta\}\bigr)\to0$ for every $\eta>0$. Hence
$\E[f((Z_p)_p)]\to g(R_\infty)=\E[f(W)]$, and $(Z_p)_p\xrightarrow{d}W$.
The continuous mapping theorem, applied to coordinatewise squaring, together
with Equation~\eqref{eq:exact-rep}, which holds everywhere, gives the second claim.
\end{proof} %
\begin{lemma}[Limiting independence of the normalized decreases]
\label{lem:limit-indep}
Assume \textup{(M0)}, \textup{(M1)}, and \textup{(M2)} with $\rho=1$, and assume
\textup{(A0)}, \textup{(A1)}, \textup{(A2)} and \textup{(A3)}. Let $t$ be the root node, and enumerate
$U=\{p_1,\dots,p_u\}$. Let $\rho_{pq}$ be defined as in
Lemma~\ref{lem:gauss-rep}. Then $\Pb(E_N)\to1$, and the following hold.
\begin{enumerate}
\item[\textup{(i)}] For all $p,q\in C$ we have $\rho_{pq}=1$ almost surely on $E_N$.
For every pair of distinct $p,q$ not both in $C$ and every $\eta>0$,
\[
\Pb\bigl(E_N\cap\{|\rho_{pq}|>\eta\}\bigr)\to0 .
\]
\item[\textup{(ii)}]
\begin{equation}\label{eq:limit-vector}
\Bigl(\tfrac{N}{\sigma^2}\,\widehat\Delta_t(p)\Bigr)_{p\in C\cup U}
\ \xrightarrow{d}\
\bigl(\,\underbrace{\delta_0,\dots,\delta_0}_{c},\ \delta_1,\dots,\delta_u\,\bigr),
\end{equation}
where $\delta_0,\delta_1,\dots,\delta_u$ are i.i.d.\ $\chi^2_1$ and the $c$
coordinates indexed by $C$ all equal the same $\delta_0$.
\end{enumerate}
\end{lemma}

\begin{proof}
Put $B_N:=\bigcap_{p=1}^P\{\varepsilon\le\hat\alpha_p\le1-\varepsilon\}$. By
\textup{(A3)}, and since there are finitely many features, $\Pb(B_N)\to1$. On
$B_N$ we have $n^p_{t_L}\ge\varepsilon N>0$ and $n^p_{t_R}\ge\varepsilon N>0$ for
every $p$. Hence $B_N\subset E_N$, and $\Pb(E_N)\to1$.

\emph{(i)} Let $p,q\in C$. By \textup{(A2)},
$I^p_{t_L}=I^q_{t_L}$ almost surely. At the root
$I^p_{t_R}=I_t\setminus I^p_{t_L}$, so the two splits then have the same children
and the same counts. Hence $a_{p,i}=a_{q,i}$ for all $i$ almost surely. This gives
$c_{pq}=c_{pp}=c_{qq}$, and therefore $\rho_{pq}=1$ almost surely on $E_N$.
Fix distinct $p,q$ not both in $C$. On $B_N$ we have
$\hat\alpha_r(1-\hat\alpha_r)\ge\varepsilon(1-\varepsilon)$ for every $r$, so
Equation~\eqref{eq:rho-indicator} gives
$\lvert \rho_{pq}\rvert\le\lvert\delta_{pq}\rvert/(\varepsilon(1-\varepsilon))$. By (M2), $X_p$ and $X_q$ are independent, and by assumption \textup{(A0)} each candidate split is a threshold on
its own column. With $\widehat F_p, \widehat F_{pq}$ the empirical and $F_p, F_{pq}$ the population distribution functions of $X_p$ and $(X_p,X_q)$, we have $\delta_{pq} = \widehat F_{pq}(S_p,S_q) - \widehat F_p(S_p)\widehat F_q(S_q)$ and $F_{pq} = F_pF_q$.
Hence $|\delta_{pq}| \le \|\widehat F_{pq} - F_{pq}\|_\infty + \|\widehat F_p - F_p\|_\infty + \|\widehat F_q - F_q\|_\infty \to 0$ almost surely by Glivenko--Cantelli, for any thresholds $S_p, S_q$. For every $\eta>0$,
\[
\Pb\bigl(E_N\cap\{\lvert\rho_{pq}\rvert>\eta\}\bigr)
\le\Pb\bigl(\lvert\delta_{pq}\rvert>\eta\,\varepsilon(1-\varepsilon)\bigr)+\Pb(B_N^c)
\to0 .
\]

\emph{(ii)} Let $R_\infty$ be the deterministic matrix with entry $1$ on the
diagonal and on $C\times C$, and $0$ elsewhere. The diagonal entries of $R_N$ equal
$1$, so part (i) gives
$\Pb\bigl(E_N\cap\{\lVert R_N-R_\infty\rVert>\eta\}\bigr)\to0$ for every $\eta>0$.
Lemma~\ref{lem:weak-limit} applies and gives
$\bigl(\tfrac{N}{\sigma^2}\widehat\Delta_t(p)\bigr)_p\xrightarrow{d}(W_p^2)_p$ with
$W\sim\mathcal N(0,R_\infty)$. The coordinates $W_p$, $p\in C$, have unit variance
and pairwise correlation one, so they coincide almost surely. Fix $p_0\in C$. The
variables $W_{p_0},W_{p_1},\dots,W_{p_u}$ are jointly Gaussian and uncorrelated,
hence i.i.d.\ $\mathcal N(0,1)$. Setting $\delta_0:=W_{p_0}^2$ and
$\delta_j:=W_{p_j}^2$ gives Equation~\eqref{eq:limit-vector}.
\end{proof} %
\begin{lemma}[Exchangeable selection identity]
\label{lem:exch-selection}
Let $\mu$ be a Borel probability measure on $\R$ with $\mu(\{x\})=0$ for every
$x\in\R$ and $\int_\R|x|\,\mu(dx)<\infty$. Let $\delta_0,\delta_1,\dots,\delta_u$
be i.i.d.\ with law $\mu$. Set
\[
M:=\max_{0\le j\le u}\delta_j,
\qquad
K:=\min\Bigl\{j:\ \delta_j=M\Bigr\}.
\]
Then $\delta_0,\dots,\delta_u$ are almost surely pairwise distinct, so the maximum
is almost surely attained at exactly one index. Moreover, $\E|M|<\infty$, and for
every $j\in\{0,1,\dots,u\}$
\begin{equation}\label{eq:exch-prob}
\Pb(K=j)=\frac{1}{u+1},
\end{equation}
\begin{equation}\label{eq:exch-value}
\E\bigl[\delta_j\,\1\{K=j\}\bigr]=\frac{1}{u+1}\,\E[M].
\end{equation}
In particular, $\E[\delta_j\mid K=j]=\E[M]$ for every $j$.
\end{lemma}

\begin{proof}
For $i\ne j$, independence and Fubini's theorem give
$\Pb(\delta_i=\delta_j)=\int\mu(\{x\})\,\mu(\mathrm dx)=0$, so the $\delta_j$ are almost
surely pairwise distinct, and $\E|M|\le\sum_j\E|\delta_j|<\infty$.
On the event of distinct values $\1\{K=j\}=\1\{\delta_j>\delta_i\text{ for all }i\ne j\}$,
so exchangeability of $(\delta_0,\dots,\delta_u)$ shows that $\Pb(K=j)$ and
$\E[\delta_j\1\{K=j\}]$ do not depend on $j$.
Taking expectations in $\sum_j\1\{K=j\}=1$ and $\sum_j\delta_j\1\{K=j\}=M$ gives
Equations~\eqref{eq:exch-prob} and~\eqref{eq:exch-value}, and dividing the second by the
first gives $\E[\delta_j\mid K=j]=\E[M]$.
\end{proof} 
\begin{proof}[Proof of Theorem~\ref{thm:null-mdi-perfect-block}]
Let $t$ be the root node, so $n_t=N$, and enumerate $U=\{p_1,\dots,p_u\}$. At
the root the factor $n_t/N$ in Equation~\eqref{eq:tree-mdi} equals $1$. Hence
$\mathrm{MDI}_T(p)=\widehat\Delta_t(p_N^*)\,\1\{p_N^*=p\}$, where $p_N^*$ is the
feature selected by the stump.

\medskip\noindent\emph{Reduction to $u+1$ competitors.}
By \textup{(A2)}, for $p,q\in C$ the two candidate splits coincide almost surely.
The decrease $\widehat\Delta_t$ depends only on the split and on $Y$, so
$\widehat\Delta_t(p)=\widehat\Delta_t(q)$ almost surely. Fix $p_0\in C$ and put
\[
V_N:=\bigl(V_{N,0},V_{N,1},\dots,V_{N,u}\bigr),
\qquad
V_{N,0}:=\tfrac{N}{\sigma^2}\widehat\Delta_t(p_0),
\qquad
V_{N,j}:=\tfrac{N}{\sigma^2}\widehat\Delta_t(p_j).
\]
Then $\tfrac{N}{\sigma^2}\widehat\Delta_t(q)=V_{N,0}$ for all $q\in C$ almost
surely. The vector $V_N$ is the projection of the left-hand side of Equation~\eqref{eq:limit-vector} onto the coordinates $p_0,p_1,\dots,p_u$. By
Lemma~\ref{lem:limit-indep}(ii) and the continuous mapping theorem,
\begin{equation}\label{eq:VN-limit}
V_N\ \xrightarrow{d}\ V:=(\delta_0,\delta_1,\dots,\delta_u),
\qquad \delta_0,\dots,\delta_u\ \text{i.i.d.}\ \chi^2_1 .
\end{equation}

\medskip\noindent\emph{The selected feature and the block winner.}
Let $\tau$ be a measurable map that assigns to every nonempty
$\mathcal A\subset\{1,\dots,P\}$ and every $x\in[0,1]$ an element
$\tau(\mathcal A,x)\in\mathcal A$, such that $\tau(\mathcal A,\xi)$ is uniform on
$\mathcal A$ for $\xi\sim\mathrm{Unif}[0,1]$. For example, let
$\tau(\mathcal A,x)$ be the $(\lfloor x|\mathcal A|\rfloor+1)$-th smallest element
of $\mathcal A$ for $x<1$ and the largest element of $\mathcal A$ for $x=1$. Let
$\mathcal A_N:=\arg\max_{p}\widehat\Delta_t(p)$ and
$p_N^*:=\tau(\mathcal A_N,\xi)$, where $\xi\sim\mathrm{Unif}[0,1]$ is independent
of $(\mathcal G,Y_1,\dots,Y_N)$. The stump splits on $p_N^*$, so $v(t)=p_N^*$. Define the block winner $K_N:=0$ if
$p_N^*\in C$ and $K_N:=j$ if $p_N^*=p_j$, and put
\[
M_N:=\tfrac{N}{\sigma^2}\widehat\Delta_t(p_N^*)
=\max_{p}\tfrac{N}{\sigma^2}\widehat\Delta_t(p)
=\max_{0\le j\le u}V_{N,j}
\qquad\text{almost surely}.
\]

\medskip\noindent\emph{Convergence of the winner statistics.}
For $y\in\R^{u+1}$ let $\widetilde y\in\R^P$ be given by $\widetilde y_p:=y_0$ for
$p\in C$ and $\widetilde y_{p_j}:=y_j$. Put $k(y,x):=0$ if
$\tau(\arg\max_p\widetilde y_p,x)\in C$ and $k(y,x):=j$ if
$\tau(\arg\max_p\widetilde y_p,x)=p_j$. Define
\[
\Phi_j(y,x):=\Bigl(\max_{0\le i\le u}y_i\Bigr)\,\1\{k(y,x)=j\}.
\]
Almost surely $\tfrac{N}{\sigma^2}\widehat\Delta_t(p)=\widetilde V_{N,p}$ for every
$p$. Hence $K_N=k(V_N,\xi)$ and
$M_N\,\1\{K_N=j\}=\Phi_j(V_N,\xi)$ almost surely. Let $y$ have a unique maximal
coordinate $j^*$. For all $y'$ in a neighborhood of $y$ the set
$\arg\max_p\widetilde y'_p$ equals $C$ if $j^*=0$ and $\{p_{j^*}\}$ otherwise. So
$k(y',x)=j^*$ for all $x$, and near $(y,x)$ the map $\Phi_j$ coincides with
the continuous map $y'\mapsto y'_j\,\1\{j=j^*\}$. The discontinuity set of
$\Phi_j$ is therefore contained in
$\{(y,x):\arg\max_i y_i\ \text{is not unique}\}$.

The $\chi^2_1$ law is nonatomic and integrable. By
Lemma~\ref{lem:exch-selection}, $V$ has an almost surely unique maximizer. Take
$V$ independent of $\xi$. Since $\xi$ is independent of $V_N$, we have
$(V_N,\xi)\xrightarrow{d}(V,\xi)$, and
$\Pb\bigl((V,\xi)\in\mathrm{Disc}(\Phi_j)\bigr)=0$. The mapping theorem gives,
for every $j$,
\begin{equation}\label{eq:winner-limit}
M_N\,\1\{K_N=j\}\ \xrightarrow{d}\ \Phi_j(V,\xi)=\delta_j\,\1\{K=j\},
\end{equation}
with $M$ and $K$ as in Lemma~\ref{lem:exch-selection}.

\medskip\noindent\emph{Uniform integrability.}
By Equation~\eqref{eq:exact-rep}, $\tfrac{N}{\sigma^2}\widehat\Delta_t(p)=Z_p^2$ for
every $p$, so $0\le M_N\le\sum_{p=1}^PZ_p^2$. By
Lemma~\ref{lem:gauss-rep}(i), $Z_p\sim\mathcal N(0,1)$ conditionally on
$\mathcal G$ almost surely on $E_N^p$, and $Z_p=0$ off $E_N^p$. Hence
$\E[Z_p^4]=3\,\Pb(E_N^p)\le3$ for every $N$. The Cauchy--Schwarz inequality gives
$\E[Z_p^2Z_q^2]\le3$, and therefore
\[
\sup_N\E\bigl[M_N^2\bigr]
\le\sup_N\sum_{p,q=1}^P\E\bigl[Z_p^2Z_q^2\bigr]
\le3P^2<\infty .
\]
Thus $(M_N)_N$ is bounded in $L^2$ and hence uniformly integrable. The same holds
for $\bigl(M_N\1\{K_N=j\}\bigr)_N$, since $0\le M_N\1\{K_N=j\}\le M_N$.

\medskip\noindent\emph{Convergence of expectations.}
Convergence in distribution together with uniform integrability implies
convergence of the first moments
\citep[Theorem~3.5]{billingsleyConvergenceProbabilityMeasures1999}. With Equation~\eqref{eq:winner-limit}
and Equation~\eqref{eq:exch-value} we obtain, for every $j$,
\begin{equation}\label{eq:moment-limit}
\E\bigl[M_N\,\1\{K_N=j\}\bigr]\ \xrightarrow[N\to\infty]{}\
\E\bigl[\delta_j\,\1\{K=j\}\bigr]=\frac{1}{u+1}\,\E[M].
\end{equation}

\medskip\noindent\emph{Independent features.}
Fix $p_j\in U$. Since $p_j$ is the only feature of its block,
$\{p_N^*=p_j\}=\{K_N=j\}$. Hence
$\mathrm{MDI}_T(p_j)=\tfrac{\sigma^2}{N}M_N\,\1\{K_N=j\}$, and
by Equation~\eqref{eq:moment-limit}
\[
\frac{N}{\sigma^2}\,\E[\mathrm{MDI}_T(p_j)]
=\E\bigl[M_N\1\{K_N=j\}\bigr]\ \longrightarrow\ \frac{1}{u+1}\,\E[M].
\]

\medskip\noindent\emph{Correlated features.} Since $\xi$ is independent of the
$\sigma(\mathcal G,Y_1,\dots,Y_N)$-measurable $\mathcal A_N$ and $M_N$, and almost surely
$\mathcal A_N$ contains either all of $C$ or no feature of $C$, we have
$\Pb(p^*_N=q\mid\mathcal G,Y_1,\dots,Y_N)=\1\{C\subset\mathcal A_N\}/|\mathcal A_N|$
almost surely, so $\E[M_N\1\{p^*_N=q\}]$ does not depend on $q\in C$.
Since $\mathrm{MDI}_T(q)=\frac{\sigma^2}{N}M_N\1\{p^*_N=q\}$ and
$\sum_{q\in C}\1\{p^*_N=q\}=\1\{K_N=0\}$, Equation~\eqref{eq:moment-limit} with $j=0$ gives
\[
  \frac{N}{\sigma^2}\,\E[\mathrm{MDI}_T(q)]=\frac1c\,\E\bigl[M_N\1\{K_N=0\}\bigr]
  \longrightarrow\frac{1}{c(u+1)}\,\E[M].
\]

\medskip\noindent\emph{Selection probabilities.}
Let $y$ have a unique maximal coordinate $j^*$. As shown above, $k(y',x)=j^*$ for all $x$ and all $y'$ near $y$. So the bounded map $(y,x)\mapsto\1\{k(y,x)=j\}$ is constant near $(y,x)$, and its discontinuity set is also contained in $\{(y,x):\arg\max_i y_i\ \text{is not unique}\}$. Since $K_N=k(V_N,\xi)$ almost surely and $k(V,\xi)=K$ almost surely, the mapping theorem gives $\1\{K_N=j\}\xrightarrow{d}\1\{K=j\}$. Bounded convergence and Equation~\eqref{eq:exch-prob} give, for every $j$,
\[
\Pb(K_N=j)\ \longrightarrow\ \Pb(K=j)=\frac{1}{u+1}.
\]
For $p_j\in U$ we have $\{v(t)=p_j\}=\{K_N=j\}$, so $\Pb(v(t)=p_j)\to 1/(u+1)$. For $q\in C$, the argument for correlated features with $M_N$ replaced by $1$ shows that $\Pb(v(t)=q)$ does not depend on $q\in C$. Since $\sum_{q\in C}\1\{v(t)=q\}=\1\{K_N=0\}$, this gives
\[
\Pb(v(t)=q)=\frac1c\,\Pb(K_N=0)\ \longrightarrow\ \frac{1}{c(u+1)}.
\]

\medskip\noindent\emph{The ratio and its factorization.}
We have $M\ge\delta_0$, and $M\le\sum_{j=0}^u\delta_j$ because the $\delta_j$
are nonnegative. Hence $\E[M]\in[1,u+1]$. In particular, $\E[M]$ is finite and
strictly positive. Fix $p\in U$ and $q\in C$. By the limits above,
$\E[\mathrm{MDI}_T(q)]$, $\Pb(v(t)=p)$ and $\Pb(v(t)=q)$ are strictly positive
for all large $N$. At the root $\mathrm{MDI}_T(r)=\widehat\Delta_t(r)\,\1\{v(t)=r\}$
for every $r$, so
\[
\E[\mathrm{MDI}_T(r)]=\Pb\bigl(v(t)=r\bigr)\,\E\bigl[\widehat\Delta_t(r)\mid v(t)=r\bigr]
\qquad\text{whenever }\Pb\bigl(v(t)=r\bigr)>0 .
\]
This gives the factorization in Theorem~\ref{thm:null-mdi-perfect-block} for all
large $N$. The factors $N/\sigma^2$ and $\E[M]/(u+1)$ cancel in the MDI ratio,
and the factor $1/(u+1)$ cancels in the selection factor. Hence
\[
\frac{\E[\mathrm{MDI}_T(p)]}{\E[\mathrm{MDI}_T(q)]}\ \longrightarrow\ c
\qquad\text{and}\qquad
\frac{\Pb(v(t)=p)}{\Pb(v(t)=q)}\ \longrightarrow\ c
\qquad\text{as }N\to\infty .
\]
The attribution factor is the quotient of these two ratios, so it tends to $1$.
\end{proof} 
\subsection{Proof of Theorem~\ref{prop:ratio-increasing-in-rho}}
\label{app:proofthm2}
\begin{lemma}[Thresholding: correlation link and weak limit]
\label{lem:threshold-limit}
Let Assumption~\ref{ass:dgp} hold with $\rho\in[0,1)$ and let $t$ be the root
node. Assume a common deterministic threshold $\theta\in\R$.
Write $\alpha_p:=\Pb(X_p\le\theta)$, and assume the following.
\begin{enumerate}
\item[\textup{(T1)}] \emph{(Nontrivial split.)} $\alpha_p\in(0,1)$ for every
feature $p$, and $\alpha_p=\alpha$ for every $p\in C$.
\item[\textup{(T2)}] \emph{(Common positive dependence.)} There is
$a_\rho\ge\alpha^2$ with $\Pb(X_p\le\theta,\ X_q\le\theta)=a_\rho$ for all
distinct $p,q\in C$.
\item[\textup{(T3)}] \emph{(No collapse.)} $a_\rho<\alpha$.
\end{enumerate}
Put
\[
  s:=\frac{a_\rho-\alpha^2}{\alpha(1-\alpha)} ,
\]
and let $\rho_{pq}$ be as in Lemma~\ref{lem:gauss-rep}. Then $s\in[0,1)$,
\textup{(A0)} and \textup{(A1)} hold, $\Pb(E_N)\to1$, and the following hold.
\begin{enumerate}
\item[\textup{(i)}] \emph{(Correlation link.)} For every $\eta>0$,
\[
  \Pb\bigl(E_N\cap\{|\rho_{pq}-s|>\eta\}\bigr)\to0
  \quad\text{for all distinct } p,q\in C,
\]
and $\Pb\bigl(E_N\cap\{|\rho_{pq}|>\eta\}\bigr)\to0$ for all distinct $p,q$ not
both in $C$.
\item[\textup{(ii)}] \emph{(Weak limit.)} Order the coordinates so that $C$
precedes $U$. Let $\Sigma_\infty:=\Sigma_C(s)\oplus I_u$, where
$\Sigma_C(s):=(1-s)I_c+s\,\1\1^\top$, and let $W\sim\mathcal N(0,\Sigma_\infty)$.
Then
\[
  \Bigl(\tfrac{N}{\sigma^2}\,\widehat\Delta_t(p)\Bigr)_{p\in C\cup U}
  \ \xrightarrow{d}\ \bigl(W_p^2\bigr)_{p\in C\cup U}.
\]
\end{enumerate}
\end{lemma}
 
\begin{proof} By (T1), $\alpha(1-\alpha)>0$. By (T2), $s\ge0$. By (T3),
$s<(\alpha-\alpha^2)/(\alpha(1-\alpha))=1$, hence $s\in[0,1)$. Since $\theta$ is deterministic, each feature $p$ contributes one candidate split, namely $(p,\theta)$, and therefore assumption \textup{(A0)} holds. Furthermore, every $I^p_{t_L}$ is a
function of $(X_1,\dots,X_N)$. By (M0) and (M1), $(X_1,\dots,X_N)$ is independent
of $(Y_1,\dots,Y_N)$, which gives (A1). Since $\alpha_p\in(0,1)$ for
each of the finitely many $p$ by (T1), this gives $\Pb(E_N)\to1$.

\emph{(i)} Write $\hat\alpha_p:=n^p_{t_L}/N$, and for distinct $p,q$ write
$F_{pq}(\theta,\theta):=\Pb(X_p\le\theta,\ X_q\le\theta)$. By (M0) and the weak law
of large numbers, $\hat\alpha_p\to\alpha_p$ and
$|I^p_{t_L}\cap I^q_{t_L}|/N\to F_{pq}(\theta,\theta)$ in probability. 
On $E_N$, $\rho_{pq}$ is the function \eqref{eq:rho-indicator} of these quantities,
continuous at their limit, since the denominator converges to
$\sqrt{\alpha_p(1-\alpha_p)\alpha_q(1-\alpha_q)}>0$. As $\Pb(E_N)\to1$, the continuous
mapping theorem gives both claims, because the limit
$\bigl(F_{pq}(\theta,\theta)-\alpha_p\alpha_q\bigr)/\sqrt{\alpha_p(1-\alpha_p)
\alpha_q(1-\alpha_q)}$ equals $s$ for distinct $p,q\in C$ by (T1) and (T2), and $0$ for
$p,q$ not both in $C$, where $X_p$ and $X_q$ are independent by (M2).

\emph{(ii)} On $E_N$ the matrix $R_N=(\rho_{pq})_{p,q}$ of
Lemma~\ref{lem:weak-limit} has unit diagonal, and so does $\Sigma_\infty$. Part
\textup{(i)} and a union bound over the finitely many entries give
$\Pb\bigl(E_N\cap\{\|R_N-\Sigma_\infty\|>\eta\}\bigr)\to0$ for every $\eta>0$. The
matrix $\Sigma_C(s)$ has the eigenvalues $1-s>0$ and $1+(c-1)s>0$, so
$\Sigma_\infty$ is a correlation matrix. Since \textup{(A0)} and \textup{(A1)} hold and
$\Pb(E_N)\to1$, Lemma~\ref{lem:weak-limit} applies with $R_\infty=\Sigma_\infty$
and gives the claim.
\end{proof}

\begin{lemma}[Two block laws satisfying (T1) to (T3)]\label{lem:block-laws}
Let (M2) hold. In each of the following cases, (T1) to (T3) hold for every
$\rho\in[0,1)$. Write $g_\theta(\rho)$ for the number $s$ of
Lemma~\ref{lem:threshold-limit}, viewed as a function of $\rho$. Then $g_\theta$ is
increasing on $[0,1)$ with $g_\theta(0)=0$ and $g_\theta(\rho)\to1$ as
$\rho\uparrow1$.
\begin{enumerate}
\item[\textup{(i)}] \emph{(Gaussian block.)} $X$ is jointly Gaussian with standard
normal margins, $\mathrm{Corr}(X_p,X_q)=\rho$ for all distinct $p,q\in C$, and
$\theta\in\R$. Then $\alpha=\Phi(\theta)$, $a_\rho=\Phi_2(\theta,\theta;\rho)$ and
\[
  g_\theta(\rho)=\frac{\Phi_2(\theta,\theta;\rho)-\Phi(\theta)^2}{\Phi(\theta)\bigl(1-\Phi(\theta)\bigr)} .
\]
\item[\textup{(ii)}] \emph{(Bernoulli block.)} Every $X_p$ is symmetric Bernoulli on
$\{0,1\}$, $\mathrm{Corr}(X_p,X_q)=\rho$ for all distinct $p,q\in C$, and
$\theta\in[0,1)$. Then $\alpha=\tfrac12$, $a_\rho=\tfrac14(1+\rho)$ and
$g_\theta(\rho)=\rho$.
\end{enumerate}
\end{lemma}

\begin{proof}
If $c=1$, there is no pair in $C$, and we take $a_\rho$ to be the displayed value.
The computations below show $\alpha^2\le a_\rho<\alpha$ also in this case.

\emph{(i)} The margins are standard normal, so $\alpha_p=\Phi(\theta)\in(0,1)$ for
every $p$, which is (T1). For distinct $p,q\in C$ the pair $(X_p,X_q)$ is standard
bivariate Gaussian with correlation $\rho$, so
$\Pb(X_p\le\theta,X_q\le\theta)=\Phi_2(\theta,\theta;\rho)$ for every such pair. Let
$\lvert \rho\rvert<1$. Then Plackett's identity gives
$\partial_\rho\Phi_2(\theta,\theta;\rho)=\phi_2(\theta,\theta;\rho)>0$, so $a_\rho$ and
$g_\theta$ are increasing on $[0,1)$. At $\rho=0$ the pair is independent, so
$a_0=\Phi(\theta)^2$ and $g_\theta(0)=0$. With monotonicity this gives
$a_\rho\ge\alpha^2$, which is (T2). For $\rho<1$ the pair has a strictly positive
density on $\R^2$, so $\alpha-a_\rho=\Pb(X_p\le\theta<X_q)>0$, which is (T3). 
Since $\rho\mapsto\Phi_2(\theta,\theta;\rho)$ is continuous on $[0,1]$, where
$\Phi_2(\theta,\theta;1)=\Phi(\theta)$, we get $g_\theta(\rho)\to1$ as $\rho\uparrow1$.

\emph{(ii)} First, note that such a block as in (ii) exists for every $c$ and every $\rho\in[0,1)$. Every margin is symmetric Bernoulli, so $\alpha_p=\Pb(X_p=0)=\tfrac12$
for every $p$, which is (T1). Since $\theta\in[0,1)$, the event $\{X_p\le\theta\}$
equals $\{X_p=0\}$. Let $p,q\in C$ be distinct and put $a:=\Pb(X_p=0,X_q=0)$. Then
$\Pb(X_p=1,X_q=1)=1-\Pb(X_p=0)-\Pb(X_q=0)+a=a$. Hence
$\mathrm{Cov}(X_p,X_q)=a-\tfrac14$, while $\mathrm{Var}(X_p)=\mathrm{Var}(X_q)=\tfrac14$.
The correlation condition gives $\rho=4a-1$, so $a=\tfrac14(1+\rho)$ for every such
pair and $g_\theta(\rho)=(a-\tfrac14)/\tfrac14=\rho$. Then (T2) holds because
$a-\alpha^2=\rho/4\ge0$, and (T3) holds because
$\alpha-a=\Pb(X_p\le\theta<X_q)=(1-\rho)/4>0$. The remaining claims follow from
$g_\theta(\rho)=\rho$. 
\end{proof} %
\begin{lemma}[Stump MDI via block maxima in the equicorrelated Gaussian proxy]
\label{lem:blockmax}
Fix $s\in[0,1)$ and let $Z=(Z_p)_{p\in C\cup U}\sim\mathcal N(0,\Sigma_\infty)$ with
$\Sigma_\infty=\Sigma_C(s)\oplus I_u$ as in Lemma~\ref{lem:threshold-limit}. Define
\[
  \mu_U(s):=\frac1u\sum_{p\in U}\E\bigl[Z_p^2\,\1\{Z_p^2>Z_q^2\text{ for all }q\neq p\}\bigr],
  \qquad
  \mu_C(s):=\frac1c\sum_{p\in C}\E\bigl[Z_p^2\,\1\{Z_p^2>Z_q^2\text{ for all }q\neq p\}\bigr],
\]\[\pi_U(s) := \frac{1}{u}\sum_{p\in U}\mathbb{P}\bigl(Z_p^2 > Z_q^2 \text{ for all } q\neq p\bigr), \qquad
\pi_C(s) := \frac{1}{c}\sum_{p\in C}\mathbb{P}\bigl(Z_p^2 > Z_q^2 \text{ for all } q\neq p\bigr),\]
\[
  M_U:=\max_{p\in U}Z_p^2,
  \qquad
  M_C(s):=\max_{p\in C}Z_p^2,
\]
with distribution functions $F_U(x):=\Pb(M_U\le x)$ and $F_C(x;s):=\Pb(M_C(s)\le x)$,
and let $G$ be the distribution function of $\chi^2_1$. Then the following hold.
\begin{enumerate}
\item[\textup{(i)}] Almost surely the $Z_p^2$ are pairwise distinct. In particular,
$\Pb(M_U=M_C(s))=0$.
\item[\textup{(ii)}] The law of $(Z_p^2)_p$ is invariant under permutations within
$C$ and within $U$, and $(Z_p^2)_{p\in C}$ and $(Z_p^2)_{p\in U}$ are independent.
Moreover, $\mu_U(s)$ and $\mu_C(s)$ are finite, and $\mathbb{E}\bigl[Z_p^2\mathbf{1}\{Z_p^2 > Z_q^2 \text{ for all } q\neq p\}\bigr]$ and $\mathbb{P}\bigl(Z_p^2 > Z_q^2 \text{ for all } q\neq p\bigr)$ equal $\mu_U(s)$ and $\pi_U(s)$ for every $p\in U$, and $\mu_C(s)$ and $\pi_C(s)$ for every $p\in C$.
\item[\textup{(iii)}]
\[
  \mu_U(s)=\frac1u\,\E\bigl[M_U\,F_C(M_U;s)\bigr],
  \qquad
  \mu_C(s)=\frac1c\,\E\bigl[M_C(s)\,F_U\bigl(M_C(s)\bigr)\bigr].
\]
\[u\,\pi_U(s) = \mathbb{E}\bigl[F_C(M_U;s)\bigr], \qquad c\,\pi_C(s) = 1 - u\,\pi_U(s).\]
\item[\textup{(iv)}] For every $x\ge0$, $F_U(x)=G(x)^u$ and
$F_C(x;s)=\Pb\bigl(|Z_p|\le\sqrt x\text{ for all }p\in C\bigr)$.
\end{enumerate}
\end{lemma}

\begin{proof}
\emph{(i)} For $p\ne q$ with correlation $r\in\{0,s\}$, the variables $Z_p\mp Z_q$ have the
positive variances $2(1\mp r)$, so $\Pb(Z_p^2=Z_q^2)=0$. A union bound gives the first
claim, and $\{M_U=M_C(s)\}\subset\bigcup_{p\in U,\,q\in C}\{Z_p^2=Z_q^2\}$ the second.

\emph{(ii)} Block diagonality of $\Sigma_\infty$ and the permutation invariance of $\Sigma_C(s)$
and $I_u$ give the invariance and the independence, and finiteness follows from
$0\le Z_p^2\1\{Z_p^2>Z_q^2\ \forall q\ne p\}\le Z_p^2$. A transposition of $p, p'$ in the same block leaves the law of $(Z_r^2)_r$ invariant and exchanges the expectations and the probabilities for $p$ and $p'$, so both are constant on each block.

\emph{(iii)} 
By (i), almost surely exactly one index attains $\max_rZ_r^2$. Hence
$\sum_{p\in U}Z_p^2\1\{Z_p^2>Z_q^2\ \forall q\neq p\}=M_U\1\{M_U>M_C(s)\}$ almost
surely, and
\[
  u\,\mu_U(s)=\E\bigl[M_U\1\{M_C(s)<M_U\}\bigr]=\E\bigl[M_U\,F_C(M_U;s)\bigr],
\]
by independence of $M_U$ and $M_C(s)$ from (ii) and
Fubini's theorem. It also uses that $M_C(s)$ has no atoms, since
$\Pb(M_C(s)=x)\le\sum_{p\in C}\Pb(Z_p^2=x)=0$. In the same way
$\sum_{p\in C}Z_p^2\1\{Z_p^2>Z_q^2\ \forall q\neq p\}=M_C(s)\1\{M_C(s)>M_U\}$
almost surely, and since $M_U$ has no atoms, $c\,\mu_C(s)=\E[M_C(s)\,F_U(M_C(s))]$. In the same way, $\sum_{p\in U}\mathbf{1}\{Z_p^2 > Z_q^2\ \forall q\neq p\} = \mathbf{1}\{M_U > M_C(s)\}$ and $\sum_{p}\mathbf{1}\{Z_p^2 > Z_q^2\ \forall q\neq p\} = 1$ almost surely.
This gives $u\,\pi_U(s) = \mathbb{P}(M_C(s) < M_U) = \mathbb{E}[F_C(M_U;s)]$ and $u\,\pi_U(s) + c\,\pi_C(s) = 1$.

\emph{(iv)} The $Z_p^2$, $p\in U$, are i.i.d.\ $\chi^2_1$, and
$\{M_C(s)\le x\}=\{|Z_p|\le\sqrt x\text{ for all }p\in C\}$.
\end{proof} %

\begin{lemma}[Monotonicity of symmetric rectangle probabilities in the correlation]
\label{lem:FCmono}
Let $Z_C(s)\sim\mathcal N(0,\Sigma_C(s))$ with
$\Sigma_C(s)=(1-s)I_c+s\,\mathbf 1\mathbf 1^\top$. For each $a\ge0$, the map
\[
s\longmapsto\mathbb P\bigl(Z_C(s)\in[-a,a]^{\,c}\bigr)
\]
is increasing on $[0,1)$. Equivalently, for each $x\ge0$, $s\mapsto F_C(x;s)$ is increasing
on $[0,1)$.
\end{lemma}

\begin{proof}
Fix $a\ge0$ and $0\le s_1<s_2<1$. For $s\in[0,1)$ and $w\in\mathbb R$ set
\[
h_s(w):=\mathbb P\bigl(\bigl|\sqrt s\,w+\sqrt{1-s}\,\varepsilon\bigr|\le a\bigr),
\qquad \varepsilon\sim\mathcal N(0,1).
\]

We first write the rectangle probability as an expectation over a single standard normal variable.
Fix $s\in[0,1)$ and let $G,\varepsilon_1,\dots,\varepsilon_c$ be
i.i.d.\ $\mathcal N(0,1)$. Then the vector $V:=\bigl(\sqrt s\,G+\sqrt{1-s}\,\varepsilon_i\bigr)_{i=1}^c$ is
centered Gaussian. Each entry has variance $1$, and distinct entries have covariance $s$.
Hence $V\sim\mathcal N(0,\Sigma_C(s))$, which is the law of $Z_C(s)$. Conditionally on $G$, the
entries of $V$ are independent, and each lies in $[-a,a]$ with probability $h_s(G)$. Therefore
\begin{equation}\label{eq:FCmono-factor}
\mathbb P\bigl(Z_C(s)\in[-a,a]^c\bigr)=\mathbb E\bigl[h_s(G)^c\bigr]
\qquad\text{for every } G\sim\mathcal N(0,1).
\end{equation}

We now couple the two correlation levels $s_1$ and $s_2$. Let $W',U,\varepsilon$ be
i.i.d.\ $\mathcal N(0,1)$. Since $s_2>0$ and $s_1<1$, we may define
\[
W:=\frac{\sqrt{s_1}\,W'+\sqrt{s_2-s_1}\,U}{\sqrt{s_2}},
\qquad
\varepsilon':=\frac{\sqrt{s_2-s_1}\,U+\sqrt{1-s_2}\,\varepsilon}{\sqrt{1-s_1}}.
\]
Both are standard Gaussian, since $s_1+(s_2-s_1)=s_2$ and $(s_2-s_1)+(1-s_2)=1-s_1$,
and $\varepsilon'$ is a function of $(U,\varepsilon)$ and is
therefore independent of $W'$. A direct computation gives
\begin{equation}\label{eq:FCmono-coupling}
\sqrt{s_1}\,W'+\sqrt{1-s_1}\,\varepsilon'
=\sqrt{s_1}\,W'+\sqrt{s_2-s_1}\,U+\sqrt{1-s_2}\,\varepsilon
=\sqrt{s_2}\,W+\sqrt{1-s_2}\,\varepsilon .
\end{equation}

This coupling relates $h_{s_1}$ to $h_{s_2}$. Let
$E:=\bigl\{\bigl|\sqrt{s_2}\,W+\sqrt{1-s_2}\,\varepsilon\bigr|\le a\bigr\}$. By
\eqref{eq:FCmono-coupling} and the independence of $\varepsilon'$ and $W'$, we have
$\mathbb P(E\mid W')=h_{s_1}(W')$ almost surely. Since $(W,W')$ is a function of $(W',U)$, the
variable $\varepsilon$ is independent of $(W,W')$, so $\mathbb P(E\mid W,W')=h_{s_2}(W)$ almost surely.
The tower property yields
\[
h_{s_1}(W')=\mathbb E\bigl[h_{s_2}(W)\,\big|\,W'\bigr]\qquad\text{almost surely.}
\]

Finally, the functions $h_{s_1}$ and $h_{s_2}$ take values in $[0,1]$, and
$x\mapsto x^c$ is convex on $[0,1]$. Conditional Jensen gives
$h_{s_1}(W')^c\le\mathbb E\bigl[h_{s_2}(W)^c\,\big|\,W'\bigr]$ almost surely. Taking expectations
and applying \eqref{eq:FCmono-factor} with $G=W'$ and with $G=W$, we obtain
\[
\mathbb P\bigl(Z_C(s_1)\in[-a,a]^c\bigr)
=\mathbb E\bigl[h_{s_1}(W')^c\bigr]
\le\mathbb E\bigl[h_{s_2}(W)^c\bigr]
=\mathbb P\bigl(Z_C(s_2)\in[-a,a]^c\bigr).
\]
Taking $x=a^2$ gives the statement for $F_C(x;s)$.
\end{proof} 
\begin{proposition}[Monotonicity of the stump bias ratio in the proxy correlation]
\label{prop:proxy-ratio}
Let $C\cup U=\{1,\dots,P\}$ be a disjoint partition with $c:=|C|\ge1$ and
$u:=|U|\ge1$. For $s\in[0,1)$ let
$(Z_p)_{p\in C\cup U}\sim\mathcal N\bigl(0,\Sigma_C(s)\oplus I_u\bigr)$ be the
equicorrelated Gaussian proxy of Lemma~\ref{lem:blockmax}, and let $\mu_U(s)$ and
$\mu_C(s)$ be as defined there. Let $p^*\in\arg\max_p Z_p^2$ be the selected
feature (uniform tie-breaking) and
$\operatorname{MDI}_T(p):=\mathbf 1\{p^*=p\}Z_{p^*}^2$. Then
\[
\mu_U(s)=\mathbb E[\operatorname{MDI}_T(p)]\quad(p\in U),\qquad
\mu_C(s)=\mathbb E[\operatorname{MDI}_T(q)]\quad(q\in C),
\]
and $\pi_U(s) = \mathbb{P}(p^* = p)$ for $p \in U$ and $\pi_C(s) = \mathbb{P}(p^* = q)$ for $q \in C$.
Moreover, $\mu_U$ is increasing on $[0,1)$, $\mu_C$ is decreasing on $[0,1)$,
and both are strictly positive. Consequently
\[
R(s):=\frac{\mu_U(s)}{\mu_C(s)}
\]
is increasing on $[0,1)$, with $R(0)=1$ and $\lim_{s\uparrow1}R(s)=c$. Moreover, $\pi_U$ is increasing and $\pi_C$ is decreasing on $[0,1)$, both are strictly positive, and $\pi_U/\pi_C$ is increasing on $[0,1)$, with value $1$ at $s = 0$ and limit $c$ as $s \uparrow 1$.
\end{proposition}
\begin{proof}
We first identify $\mu_U(s)$ and $\mu_C(s)$ with the expected stump MDI. Fix
$s\in[0,1)$. By Lemma~\ref{lem:blockmax}(i), almost surely exactly one index
attains $\max_r Z_r^2$, and on this event $p^*$ is that index. Hence
$\operatorname{MDI}_T(p)=Z_p^2\mathbf 1\{Z_p^2>Z_q^2\text{ for all }q\ne p\}$
almost surely for every $p$. By Lemma~\ref{lem:blockmax}(ii), the expectation of the
right-hand side equals $\mu_U(s)$ for $p\in U$ and $\mu_C(s)$ for $p\in C$. Likewise $\mathbf{1}\{p^* = p\} = \mathbf{1}\{Z_p^2 > Z_q^2 \text{ for all } q\neq p\}$ almost surely, so $\mathbb{P}(p^* = p)$ equals $\pi_U(s)$ for $p\in U$ and $\pi_C(s)$ for $p\in C$.

Next we express both quantities through the two block maxima. By
Lemma~\ref{lem:blockmax}(iii) and (iv),
\[
\mu_U(s)=\frac1u\,\mathbb E\!\left[M_U\,F_C(M_U;s)\right],
\qquad
\mu_C(s)=\frac1c\,\mathbb E\!\left[M_C(s)\,F_U\!\bigl(M_C(s)\bigr)\right],
\]
where $M_U=\max_{p\in U}Z_p^2$ and $M_C(s)=\max_{p\in C}Z_p^2$ have cdfs
$F_U(x)=G(x)^u$ and $F_C(x;s)$, and $G$ is the cdf of $\chi^2_1$. The law of
$M_U$ does not depend on $s$.

We now show that $\mu_U$ is increasing. By Lemma~\ref{lem:FCmono},
$s\mapsto F_C(x;s)$ is increasing on $[0,1)$ for each fixed $x\ge0$. Since
$M_U\ge0$, for $0\le s_1\le s_2<1$ we have
$M_U F_C(M_U;s_1)\le M_U F_C(M_U;s_2)$ almost surely. Hence
$\mu_U(s_1)\le\mu_U(s_2)$.

Next we show that $\mu_C$ is decreasing. For $x<0$ we have $F_C(x;s)=0$ for
every $s$. Together with Lemma~\ref{lem:FCmono}, the map $s\mapsto F_C(x;s)$
is increasing for every $x\in\mathbb R$. Hence, for $0\le s_1\le s_2<1$, the
variable $M_C(s_2)$ is stochastically dominated by $M_C(s_1)$. The function
$h(x):=x\,F_U(x)$ is increasing on $[0,\infty)$. Indeed, if $0\le x\le y$ then
$xF_U(x)\le xF_U(y)\le yF_U(y)$, as $F_U$ is an increasing $[0,1]$-valued cdf.
Moreover, $0\le h(x)\le x$ for $x\ge0$ and $\mathbb E[M_C(s)]\le c$, so all
expectations below are finite. Therefore
$\mathbb E[h(M_C(s_2))]\le\mathbb E[h(M_C(s_1))]$, that is, $\mu_C$ is decreasing.

The selection probabilities follow the same pattern.
By Lemma~\ref{lem:blockmax}(iii) and Lemma~\ref{lem:FCmono}, $u\,\pi_U(s) = \mathbb{E}[F_C(M_U;s)]$ is increasing on $[0,1)$, so $c\,\pi_C(s) = 1 - u\,\pi_U(s)$ is decreasing.
Both are strictly positive, since $u\,\pi_U(s) \ge \mathbb{E}[G(M_U)^c] > 0$ and $c\,\pi_C(s) = \mathbb{E}[F_U(M_C(s))] > 0$, as $M_U, M_C(s) > 0$ almost surely and $G(x), F_U(x) > 0$ for $x > 0$.
Hence $\pi_U/\pi_C$ is increasing on $[0,1)$.

Both $\mu_C$ and $\mu_U$ are strictly positive, since $M_U,M_C(s)>0$ almost surely and, for $x>0$,
$F_U(x)=G(x)^u>0$ and $F_C(x;s)\ge F_C(x;0)=G(x)^c>0$ by Lemma~\ref{lem:FCmono}.
 
Hence $R=\mu_U\cdot(1/\mu_C)$ is increasing on $[0,1)$, as the product of a nonnegative
increasing and a positive increasing function. At $s = 0$ the law of $(Z_p^2)_p$ is invariant under all permutations of $C \cup U$, so the argument of Lemma~\ref{lem:blockmax}(ii) gives $\mu_U(0) = \mu_C(0)$ and $\pi_U(0) = \pi_C(0)$, hence $R(0) = 1$ and $\pi_U(0)/\pi_C(0) = 1$.

For $s\uparrow1$ we realize the proxy as $Z_p=\sqrt s\,Z_0+\sqrt{1-s}\,\varepsilon_p$,
$p\in C$, with $Z_0$ and $(\varepsilon_p)_{p\in C}$ i.i.d.\ $\mathcal N(0,1)$ and
independent of $(Z_p)_{p\in U}$. As in the proof of Lemma~\ref{lem:blockmax}\,(iii),
$u\,\mu_U(s)=\E[M_U\1\{M_U>M_C(s)\}]$ and $c\,\mu_C(s)=\E[M_C(s)\1\{M_C(s)>M_U\}]$.
With $U=\{p_1,\dots,p_u\}$, $\delta_0:=Z_0^2$ and $\delta_j:=Z_{p_j}^2$, the
$\delta_0,\dots,\delta_u$ are i.i.d.\ $\chi^2_1$, so $\Pb(M_U=\delta_0)=0$ by
Lemma~\ref{lem:exch-selection}. Since $M_C(s)\to\delta_0$ almost surely, both integrands
converge almost surely, and they are dominated by the integrable $M_U$ and
$(|Z_0|+\max_{p\in C}|\varepsilon_p|)^2$. Dominated convergence and
Lemma~\ref{lem:exch-selection} give
\[
  u\,\mu_U(s)\to\sum_{j=1}^u\E\bigl[\delta_j\1\{K=j\}\bigr]=\frac{u\,\E[M]}{u+1},
  \qquad
  c\,\mu_C(s)\to\E\bigl[\delta_0\1\{K=0\}\bigr]=\frac{\E[M]}{u+1}.
\]
The same realization gives $u\,\pi_U(s) = \mathbb{P}(M_U > M_C(s)) \to \mathbb{P}(M_U > \delta_0) = u/(u+1)$ by bounded convergence and Lemma~\ref{lem:exch-selection}.
Hence $c\,\pi_C(s) \to 1/(u+1)$ and $\pi_U(s)/\pi_C(s) \to c$. 
Since $\E[M]\ge\E[\delta_0]=1$, this gives $\lim_{s\uparrow1}R(s)=c$.

\end{proof}

\begin{proof}[Proof of Theorem~\ref{prop:ratio-increasing-in-rho}]
\label{proof:thm2}
We work at the root node, so $n_t=N$, and treat $\rho=1$ and $\rho\in[0,1)$
separately.

We start with $\rho=1$, where the claim follows from
Theorem~\ref{thm:null-mdi-perfect-block}. Assumption~\ref{ass:dgp} holds with
$\rho=1$ by hypothesis. It remains to check Assumption~\ref{ass:splitting}, where
feature $p$ has the candidate split $(p,\theta)$. Assumptions \textup{(A0)} and \textup{(A1)} follow as in the proof of Lemma~\ref{lem:threshold-limit}, which uses only that $\theta$ is deterministic.
For distinct $p,q\in C$, the features $X_p$ and $X_q$ have the same marginal law,
a finite positive variance and correlation one. Hence $X_q=X_p$ almost surely,
so $I^p_{t_L}=I^q_{t_L}$ almost surely, which is (A2). Finally,
$\alpha_p:=\mathbb P(X_p\le\theta)$ equals $\Phi(\theta)$ in case \textup{(i)}
and $\tfrac12$ in case \textup{(ii)}, so $\alpha_p\in(0,1)$ for every $p$. By (M0)
and the strong law of large numbers, $n^p_{t_L}/N\to\alpha_p$ almost surely.
Hence every $\varepsilon\in(0,\tfrac12)$ with
$\varepsilon<\min_p\min\{\alpha_p,1-\alpha_p\}$ satisfies (A3).
Theorem~\ref{thm:null-mdi-perfect-block} now shows that all three limits exist, that $f(1)=c$, and that the selection and attribution limits equal $c$ and $1$.

Now let $\rho\in[0,1)$. We first reduce the problem to the Gaussian proxy. By
Lemma~\ref{lem:block-laws}, (T1) to (T3) hold in both cases. Let $g_\theta$ be
the map of Lemma~\ref{lem:block-laws} and put $s:=g_\theta(\rho)$. By
Lemma~\ref{lem:threshold-limit}, $s\in[0,1)$, assumptions \textup{(A0)} and \textup{(A1)} hold and
$\mathbb P(E_N)\to1$. Order the coordinates so that $C$ precedes $U$. Then
Lemma~\ref{lem:threshold-limit}(ii) gives
\[
  V_N:=\Bigl(\tfrac{N}{\sigma^2}\,\widehat\Delta_t(p)\Bigr)_{p\in C\cup U}
  \ \xrightarrow{d}\
  V:=\bigl(W_p^2\bigr)_{p\in C\cup U},
  \qquad W\sim\mathcal N\bigl(0,\Sigma_C(s)\oplus I_u\bigr).
\]
Thus $W$ has the law of the equicorrelated Gaussian proxy of
Lemma~\ref{lem:blockmax} with parameter $s$.

Next we pass the expected MDI to the limit. Let $\tau$ and $\xi$ be as in the
proof of Theorem~\ref{thm:null-mdi-perfect-block}. So $\xi$ is independent of
the data, and the stump selects $p^*_N:=\tau(\mathcal A_N,\xi)$ with
$\mathcal A_N:=\arg\max_p\widehat\Delta_t(p)$. For a feature $r$, $y\in\R^P$ and
$x\in[0,1]$ put
\[
  \Psi_r(y,x):=\Bigl(\max_p y_p\Bigr)\,
  \mathbf 1\bigl\{\tau(\arg\max_p y_p,\,x)=r\bigr\}.
\]
The map $\Psi_r$ is measurable, since $\tau$ is measurable and
$\arg\max_p y_p$ takes finitely many values on Borel sets. At the root,
$\MDI_T(r)=\widehat\Delta_t(p^*_N)\,\mathbf 1\{p^*_N=r\}$. Since
$\arg\max_p V_{N,p}=\mathcal A_N$, this gives
$\tfrac{N}{\sigma^2}\MDI_T(r)=\Psi_r(V_N,\xi)$.

As for $\Phi_j$ in the proof of Theorem~\ref{thm:null-mdi-perfect-block}, near every $(y,x)$ such that $y$ has a unique maximal coordinate $p^\circ$, the map $\Psi_r$ coincides with the continuous map $(y',x')\mapsto y'_r\,\mathbf 1\{r=p^\circ\}$.
Hence the discontinuity set of $\Psi_r$ is contained in
\[
  D:=\bigl\{(y,x)\in\R^P\times[0,1]:\ \arg\max_p y_p\ \text{is not unique}\bigr\}.
\]
Take $V$ independent of $\xi$. As in the proof of Theorem~\ref{thm:null-mdi-perfect-block}, $(V_N,\xi)\xrightarrow{d}(V,\xi)$. By Lemma~\ref{lem:blockmax}(i), $V$ has an
almost surely unique maximal coordinate, so $\mathbb P\bigl((V,\xi)\in D\bigr)=0$.
The mapping theorem gives
$\tfrac{N}{\sigma^2}\MDI_T(r)\xrightarrow{d}\Psi_r(V,\xi)$ for every feature $r$.

Moreover, $0 \le \frac{N}{\sigma^2}\mathrm{MDI}_T(r) \le \max_p \frac{N}{\sigma^2}\widehat\Delta_t(p)$.
The bound $\sup_N \E[M_N^2] \le 3P^2$ in the proof of Theorem~\ref{thm:null-mdi-perfect-block}, with $M_N = \max_p \frac{N}{\sigma^2}\widehat\Delta_t(p)$, uses only Lemma~\ref{lem:gauss-rep} and assumptions \textup{(A0)} and \textup{(A1)}, so it applies here.
Hence $\big(\frac{N}{\sigma^2}\mathrm{MDI}_T(r)\big)_N$ is uniformly integrable, and \citep[Theorem~3.5]{billingsleyConvergenceProbabilityMeasures1999} gives $\frac{N}{\sigma^2}\E[\mathrm{MDI}_T(r)] \to \E[\Psi_r(V,\xi)]$.

It remains to identify these limits. By Lemma~\ref{lem:blockmax}(i), almost surely
$V$ has a unique maximal coordinate. On this event
$\Psi_r(V,\xi)=W_r^2\,\mathbf 1\{W_r^2>W_q^2\text{ for all }q\ne r\}$. By
Lemma~\ref{lem:blockmax}(ii), applied to $W$, the expectation of the right-hand side
equals $\mu_U(s)$ for $r\in U$ and $\mu_C(s)$ for $r\in C$. Hence, for $p\in U$
and $q\in C$,
\begin{equation}\label{eq:featmono-transfer}
  \frac{N}{\sigma^2}\,\E[\MDI_T(p)]\longrightarrow\mu_U(s),
  \qquad
  \frac{N}{\sigma^2}\,\E[\MDI_T(q)]\longrightarrow\mu_C(s).
\end{equation}

The same mapping argument applies to the bounded map $(y,x)\mapsto\mathbf{1}\{\tau(\arg\max_p y_p,x)=r\}$, whose discontinuity set is also contained in $D$.
As $v(t)=p^*_N$, this gives $\mathbb{P}(v(t)=r)\to\mathbb{P}(W_r^2>W_q^2\text{ for all }q\neq r)$, which equals $\pi_U(s)$ for $r\in U$ and $\pi_C(s)$ for $r\in C$ by Lemma~\ref{lem:blockmax}(ii). The limiting ratio is the proxy ratio. 
Since $s<1$, Proposition~\ref{prop:proxy-ratio} gives $\mu_C(s),\pi_U(s),\pi_C(s)>0$, so $\mathbb{E}[\mathrm{MDI}_T(q)]$, $\mathbb{P}(v(t)=p)$ and $\mathbb{P}(v(t)=q)$ are positive for all large $N$.
At the root $\mathrm{MDI}_T(r)=\widehat\Delta_t(r)\,\mathbf{1}\{v(t)=r\}$, so $\mathbb{E}[\mathrm{MDI}_T(r)]=\mathbb{P}(v(t)=r)\,\mathbb{E}[\widehat\Delta_t(r)\mid v(t)=r]$.
By~\eqref{eq:featmono-transfer}, the MDI ratio converges to $R(s)$, the selection factor to $\pi_U(s)/\pi_C(s)$, and the attribution factor to their quotient.
Together with the first part of the proof, all three limits exist for every $\rho\in[0,1]$, and
\begin{equation}\label{eq:f-representation}
f(\rho)=
\begin{cases}
R\bigl(g_\theta(\rho)\bigr), & \rho\in[0,1),\\
c, & \rho=1,
\end{cases}
\qquad
\lim_{N\to\infty}\frac{\mathbb{P}(v(t)=p)}{\mathbb{P}(v(t)=q)}=
\begin{cases}
\dfrac{\pi_U\bigl(g_\theta(\rho)\bigr)}{\pi_C\bigl(g_\theta(\rho)\bigr)}, & \rho\in[0,1),\\[2ex]
c, & \rho=1,
\end{cases}
\end{equation}
where $g_\theta$ is the map of Lemma~\ref{lem:block-laws},
$\mu_U$, $\mu_C$, $\pi_U$ and $\pi_C$ are defined in Lemma~\ref{lem:blockmax}
and $R$ in Proposition~\ref{prop:proxy-ratio}.

Monotonicity and the endpoints now follow from the proxy.
By Lemma~\ref{lem:block-laws}, $g_\theta$ is nondecreasing on $[0,1)$ with values in $[0,1)$, $g_\theta(0)=0$ and $g_\theta(\rho)\to1$ as $\rho\uparrow1$.
By Proposition~\ref{prop:proxy-ratio}, $R$ and $\pi_U/\pi_C$ are nondecreasing on $[0,1)$, equal $1$ at $s=0$ and tend to $c$ as $s\uparrow1$.
Hence $f$ and the selection limit are nondecreasing on $[0,1)$, equal $1$ at $\rho=0$ and tend to $c$ as $\rho\uparrow1$.

Finally we include $\rho=1$. Both functions are increasing on $[0,1)$ and tend to $c$, which is their value at $\rho=1$, so both are nondecreasing on $[0,1]$.
The attribution limit is $f$ divided by the selection limit.
It therefore equals $1$ at $\rho=0$ and $\rho=1$ and tends to $1$ as $\rho\uparrow1$.
A monotone function with equal endpoints is constant, so the attribution limit is either constant or not monotone on $[0,1]$.
\end{proof} 
\subsection{Proof of Theorem~\ref{thm:losaw}}
The proofs in this section use the coefficients $u^p_i$, the scale $c^p$, and $\kappa^p$
from Equation~\eqref{eq:kappa}. For two features $p$ and $q$ we define
their \emph{weighted overlap} as
\begin{equation}
  \omega^{p,q}
  := \frac{\sum_{i\in I_t} u^p_i\,u^q_i}{\sqrt{c^p\,c^q}}.
  \label{eq:overlap}
\end{equation}
\begin{lemma}[Weighted Gaussian representation and conditional correlation]
\label{lem:losaw-gauss-rep}
Let Assumptions (M0) and (M1) hold. Fix a node $t$ whose index set $I_t$ is
$\sigma(X_1,\dots,X_N)$-measurable, and let $p,q$ be two features whose candidate splits
$(p,S_p),(q,S_q)$ have $\sigma(X_1,\dots,X_N)$-measurable partitions. Then, conditional on
$X_1,\dots,X_N$, the following hold almost surely on the event
$\{W^p_{t_L},W^p_{t_R},W^q_{t_L},W^q_{t_R}>0\}$.
\begin{enumerate}
\item[(i)]
The standardized contrasts
$\widetilde Z_p:=\bigl(\widetilde Y^p_{t_L}-\widetilde Y^p_{t_R}\bigr)/\bigl(\sigma\sqrt{c^p}\bigr)$ and
$\widetilde Z_q:=\bigl(\widetilde Y^q_{t_L}-\widetilde Y^q_{t_R}\bigr)/\bigl(\sigma\sqrt{c^q}\bigr)$
are jointly centered Gaussian with unit variances and
$\Corr(\widetilde Z_p,\widetilde Z_q\mid X_1,\dots,X_N)=\omega^{p,q}$.
\item[(ii)] $\dw_t(p)=\sigma^2\kappa^p\,\widetilde Z_p^{\,2}$. Hence
$\dw_t(p)\mid X_1,\dots,X_N\sim\sigma^2\kappa^p\,\chi^2_1$, with
$\E[\dw_t(p)\mid X_1,\dots,X_N]=\sigma^2\kappa^p$ and
$\Var(\dw_t(p)\mid X_1,\dots,X_N)=2\sigma^4(\kappa^p)^2$.
\item[(iii)]
$\operatorname{Cov}\bigl(\dw_t(p),\dw_t(q)\mid X_1,\dots,X_N\bigr)
 =2\sigma^4\kappa^p\kappa^q\,(\omega^{p,q})^2$ and
$\Corr\bigl(\dw_t(p),\dw_t(q)\mid X_1,\dots,X_N\bigr)=(\omega^{p,q})^2$.
\end{enumerate}
\end{lemma}

\begin{proof}
The event $\{W^p_{t_L},W^p_{t_R},W^q_{t_L},W^q_{t_R}>0\}$, the weights, the masses and the
coefficients $u^p_i,u^q_i$ are $\sigma(X_1,\dots,X_N)$-measurable, and we work on this
event throughout. By (M0) and (M1), the vector $(Y_1,\dots,Y_N)$ is
$\mathcal N(0,\sigma^2 I_N)$ and independent of $(X_1,\dots,X_N)$.

\emph{(i).} Since $W^p_{t_L}>0$, some $u^p_i$ is positive, so $c^p>0$, and likewise $c^q>0$. Each $i\in I_t$ lies in
exactly one child, so
\[
  \widetilde Y^p_{t_L}-\widetilde Y^p_{t_R}
  =\sum_{i\in I_t}w_p(X_i)\Bigl(\tfrac{\mathbf 1\{i\in I^p_{t_L}\}}{W^p_{t_L}}
      -\tfrac{\mathbf 1\{i\in I^p_{t_R}\}}{W^p_{t_R}}\Bigr)Y_i
  =\sum_{i\in I_t}u^p_i\,Y_i ,
\]
and likewise for $q$. The pair $(\widetilde Z_p,\widetilde Z_q)$ is therefore a linear image of
$(Y_1,\dots,Y_N)$ with $\sigma(X_1,\dots,X_N)$-measurable coefficients. Conditional on
$X_1,\dots,X_N$ it is centered bivariate Gaussian. Its conditional variances are
$\sigma^2\sum_{i\in I_t}(u^p_i)^2/(\sigma^2c^p)=1$ and $1$. Its conditional covariance is
$\sum_{i\in I_t}u^p_iu^q_i/\sqrt{c^pc^q}=\omega^{p,q}$ by~\eqref{eq:overlap}.

\emph{(ii).} The law of total variance for the empirical distribution of $(Y_i)_{i\in I_t}$ with weights $w_p(X_i)/W^p_t$, grouped by child, gives $\widetilde\Delta_t(p) = \sum_{A\in\{L,R\}} \frac{W^p_{t_A}}{W^p_t}\big(\widetilde Y^p_{t_A} - \widetilde Y^p_t\big)^2$.
Inserting $\widetilde Y^p_{t_L} - \widetilde Y^p_t = \frac{W^p_{t_R}}{W^p_t}\big(\widetilde Y^p_{t_L} - \widetilde Y^p_{t_R}\big)$ and $\widetilde Y^p_{t_R} - \widetilde Y^p_t = -\frac{W^p_{t_L}}{W^p_t}\big(\widetilde Y^p_{t_L} - \widetilde Y^p_{t_R}\big)$ gives $\widetilde\Delta_t(p) = \frac{W^p_{t_L}W^p_{t_R}}{(W^p_t)^2}\big(\widetilde Y^p_{t_L} - \widetilde Y^p_{t_R}\big)^2$. Note that this is the weighted analogue of the standard difference-of-means identity.
Substituting $\widetilde Y^p_{t_L}-\widetilde Y^p_{t_R}=\sigma\sqrt{c^p}\,\widetilde Z_p$ and
using~\eqref{eq:kappa} gives $\dw_t(p)=\sigma^2\kappa^p\widetilde Z_p^{\,2}$. Here $\kappa^p$ is
$\sigma(X_1,\dots,X_N)$-measurable, and $\widetilde Z_p^{\,2}\mid X_1,\dots,X_N\sim\chi^2_1$ by (i).
Hence $\dw_t(p)\mid X_1,\dots,X_N\sim\sigma^2\kappa^p\chi^2_1$. The moments follow from
$\E[\chi^2_1]=1$ and $\Var(\chi^2_1)=2$.

\emph{(iii).} By (i), conditional on $X_1,\dots,X_N$ the pair $(\widetilde Z_p,\widetilde Z_q)$ is centered bivariate Gaussian with unit variances and correlation $\omega^{p,q}$.
Isserlis' theorem gives $\mathrm{Cov}(\widetilde Z_p^2,\widetilde Z_q^2 \mid X_1,\dots,X_N) = 2(\omega^{p,q})^2$.
With (ii), $\mathrm{Cov}(\widetilde\Delta_t(p),\widetilde\Delta_t(q) \mid X_1,\dots,X_N) = 2\sigma^4\kappa^p\kappa^q(\omega^{p,q})^2$.
The conditional standard deviations $\sqrt2\,\sigma^2\kappa^p$ and $\sqrt2\,\sigma^2\kappa^q$ from (ii) are positive, since $c^p,c^q>0$ and all child masses are positive.
Dividing by them yields $\mathrm{Corr}(\widetilde\Delta_t(p),\widetilde\Delta_t(q) \mid X_1,\dots,X_N) = (\omega^{p,q})^2$.
\end{proof} %
\begin{lemma}[Root-node scaling]\label{lem:losaw-root-scaling}
Let Assumptions (M0) and (M1) hold, and let $t$ be the root, so $I_t=\{1,\dots,N\}$. Fix a
feature $p$ with deterministic threshold $S_p$ and $\pi^p_{t_L}\in(0,1)$, and assume
$\mathbb E[w_p(X)^2]<\infty$. Set $Q^p_{t_L}:=\sum_{i\in I^p_{t_L}}w_p(X_i)^2$ and
$Q^p_{t_R}:=\sum_{i\in I^p_{t_R}}w_p(X_i)^2$. Then, as $N\to\infty$,
\[
  \frac{W^p_{t_A}}{N}\xrightarrow{\ \Pb\ }\pi^p_{t_A},\qquad
  \frac{Q^p_{t_A}}{N}\xrightarrow{\ \Pb\ }\pi^p_{t_A}\,m^p_{t_A}\quad(A\in\{L,R\}),
  \qquad\frac{W^p_t}{N}\xrightarrow{\ \Pb\ }1.
\]
Consequently,
$N\,c^p\overset{\mathbb P}{\to}\dfrac{m^p_{t_L}}{\pi^p_{t_L}}+\dfrac{m^p_{t_R}}{\pi^p_{t_R}}$
and $N\,\kappa^p\overset{\mathbb P}{\to}\lambda^p$, and therefore
\[
  N\,\mathbb E[\dw_t(p)\mid X_1,\dots,X_N]\overset{\mathbb P}{\to}\sigma^2\lambda^p,
  \qquad
  N^2\operatorname{Var}(\dw_t(p)\mid X_1,\dots,X_N)\overset{\mathbb P}{\to}2\sigma^4(\lambda^p)^2 .
\]
Moreover,
\[
  \lambda^p
  = 1 + \pi^p_{t_R}\operatorname{Var}\big(w_p(X) \mid X_p \le S_p\big)
      + \pi^p_{t_L}\operatorname{Var}\big(w_p(X) \mid X_p > S_p\big)
  \;\ge\; 1,
\]
with equality if and only if $X_p$ is independent of $X_{-p}$.
\end{lemma}

\begin{proof}
By~\eqref{eq:losaw-weight}, $w_p(\cdot,x_{-p})$ is the density of $\Pb_{X_p}$ with respect to
$\Pb_{X_p\mid X_{-p}=x_{-p}}$. Conditioning on $X_{-p}$ therefore gives, for every Borel set $B$,
\[
  \mathbb E\bigl[w_p(X)\mathbf 1\{X_p\in B\}\bigr]=\mathbb P(X_p\in B).
\]
In particular, $\mathbb E[w_p(X)]=1$,
$\mathbb E[w_p(X)\mathbf 1\{X_p\le S_p\}]=\pi^p_{t_L}$ and
$\mathbb E[w_p(X)\mathbf 1\{X_p> S_p\}]=\pi^p_{t_R}$.

By (M0) and $\E[w_p(X)^2]<\infty$, the weak law of large numbers gives these limits,
since $\E[w_p(X)^2\1\{X_p\le S_p\}]=\pi^p_{t_L}m^p_{t_L}$ and likewise for the right
child.

The children are disjoint, so
$(u^p_i)^2=w_p(X_i)^2\bigl(\tfrac{\mathbf 1\{i\in I^p_{t_L}\}}{(W^p_{t_L})^2}
 +\tfrac{\mathbf 1\{i\in I^p_{t_R}\}}{(W^p_{t_R})^2}\bigr)$. By~\eqref{eq:kappa},
\[
  c^p=\sum_{i\in I_t}(u^p_i)^2
  =\frac{Q^p_{t_L}}{\bigl(W^p_{t_L}\bigr)^2}+\frac{Q^p_{t_R}}{\bigl(W^p_{t_R}\bigr)^2}.
\]
Since $\pi^p_{t_L},\pi^p_{t_R}>0$, the event $\{W^p_{t_L},W^p_{t_R}>0\}$ has probability tending
to one, so it suffices to consider this event. Writing
$N\,c^p=\dfrac{Q^p_{t_L}/N}{(W^p_{t_L}/N)^2}+\dfrac{Q^p_{t_R}/N}{(W^p_{t_R}/N)^2}$
and applying the continuous mapping theorem,
\[
  N\,c^p\overset{\mathbb P}{\to}
  \frac{\pi^p_{t_L} m^p_{t_L}}{(\pi^p_{t_L})^2}+\frac{\pi^p_{t_R} m^p_{t_R}}{(\pi^p_{t_R})^2}
  =\frac{m^p_{t_L}}{\pi^p_{t_L}}+\frac{m^p_{t_R}}{\pi^p_{t_R}}.
\]
Since $\kappa^p=\tfrac{W^p_{t_L}W^p_{t_R}}{(W^p_t)^2}c^p$ and
$\tfrac{(W^p_{t_L}/N)(W^p_{t_R}/N)}{(W^p_t/N)^2}\overset{\mathbb P}{\to}\pi^p_{t_L}\pi^p_{t_R}$,
\[
  N\,\kappa^p\overset{\mathbb P}{\to}
  \pi^p_{t_L}\pi^p_{t_R}\Bigl(\frac{m^p_{t_L}}{\pi^p_{t_L}}+\frac{m^p_{t_R}}{\pi^p_{t_R}}\Bigr)
  =\pi^p_{t_R} m^p_{t_L}+\pi^p_{t_L} m^p_{t_R}=\lambda^p.
\]
At the root $I_t$ is deterministic. Since $S_p$ is deterministic, the partition of $(p,S_p)$ is
$\sigma(X_1,\dots,X_N)$-measurable. On $\{W^p_{t_L},W^p_{t_R}>0\}$,
Lemma~\ref{lem:losaw-gauss-rep}(ii) with $q=p$ gives
$\mathbb E[\dw_t(p)\mid X_1,\dots,X_N]=\sigma^2\kappa^p$ and
$\operatorname{Var}(\dw_t(p)\mid X_1,\dots,X_N)=2\sigma^4(\kappa^p)^2$. Hence
$N\,\mathbb E[\dw_t(p)\mid X_1,\dots,X_N]=\sigma^2\,N\kappa^p
 \overset{\mathbb P}{\to}\sigma^2\lambda^p$ and
$N^2\operatorname{Var}(\dw_t(p)\mid X_1,\dots,X_N)=2\sigma^4\bigl(N\kappa^p\bigr)^2
 \overset{\mathbb P}{\to}2\sigma^4(\lambda^p)^2$.

For the identity for $\lambda^p$, the first display gives
$\mathbb E[w_p(X)\mid X_p\le S_p]=\mathbb E[w_p(X)\mid X_p> S_p]=1$. Hence
$m^p_{t_L}=1+\operatorname{Var}(w_p(X)\mid X_p\le S_p)$ and
$m^p_{t_R}=1+\operatorname{Var}(w_p(X)\mid X_p> S_p)$. With $\pi^p_{t_L}+\pi^p_{t_R}=1$,
\[
  \lambda^p
  =\pi^p_{t_R}m^p_{t_L}+\pi^p_{t_L}m^p_{t_R}
  =1+\pi^p_{t_R}\operatorname{Var}\big(w_p(X)\mid X_p\le S_p\big)
    +\pi^p_{t_L}\operatorname{Var}\big(w_p(X)\mid X_p> S_p\big)
  \ge 1 .
\]
Since $\pi^p_{t_L},\pi^p_{t_R}>0$, equality holds if and only if both conditional variances
vanish. As both conditional means equal one, this is equivalent to $w_p(X)=1$ almost surely.
By~\eqref{eq:losaw-weight} and the mutual absolute continuity of
$\Pb_{X_p\mid X_{-p}=x_{-p}}$ and $\Pb_{X_p}$, this holds if and only if
$\Pb_{X_p\mid X_{-p}=x_{-p}}=\Pb_{X_p}$ for $\Pb_{X_{-p}}$-almost every $x_{-p}$. This is the
independence of $X_p$ and $X_{-p}$.
\end{proof}
\begin{proof}[Proof of Theorem~\ref{thm:losaw}]
Part (i) is Lemma~\ref{lem:losaw-gauss-rep}(ii) with $q=p$, whose assumptions
are those of the theorem. For parts (ii) and (iii), $t$ is the root node and
$S_p$ is deterministic with $\pi^p_{t_L}\in(0,1)$ and
$\mathbb{E}[w_p(X)^2]<\infty$. Hence Lemma~\ref{lem:losaw-root-scaling} applies. It
gives $N\kappa^p\xrightarrow{P}\lambda^p$ and
Equation~\eqref{eq:asymp}, which is part (ii). It also gives the
identity for $\lambda^p$, the bound $\lambda^p\ge 1$ and the characterization
of equality, which is part (iii).
\end{proof} \subsection{Proof of Example~\ref{ex:bernoulli}}
\label{app:proof-ex}
\begin{proof}[Proof of Example~\ref{ex:bernoulli}]
Throughout we work at the root node, so $I_t=\{1,\dots,N\}$ and $n_t=N$. Every feature
uses the split point $S_p=\tfrac12$. Since $X_p\in\{0,1\}$, the split $(p,\tfrac12)$ has the
children $I^p_{t_L}=\{i:X_{i,p}=0\}$ and $I^p_{t_R}=\{i:X_{i,p}=1\}$. All limits are as $N\to\infty$. By (M0) we may use
the law of large numbers.

Since $(E^p_N)^c$ means that all $X_{i,p}$ coincide, $\Pb(E_N)\ge1-3\cdot2^{1-N}\to1$, so
it suffices to prove the statements about $u^p_i$, $c^p$ and $\omega^{p,q}$ on $E_N$,
where all child weight masses are positive, and off $E^p_N$ we use our conventions.

\medskip
\noindent\emph{Step 0: the Losaw weights.} Since $\E[X_1X_2]=\frac14(1+\rho)$ and the margins are
symmetric,
\begin{equation}\label{eq:bern-joint}
\PP(X_1=x_1,X_2=x_2)=
\begin{cases}
\tfrac14(1+\rho), & x_1=x_2,\\[1mm]
\tfrac14(1-\rho), & x_1\ne x_2.
\end{cases}
\end{equation}
Hence $\Pb(X_1=x_1\mid X_2=x_2)=\frac12(1\pm\rho)>0$ for $x_1=x_2$ and $x_1\ne x_2$,
respectively. Since $X_3$ is independent of $(X_1,X_2)$, Equation~\eqref{eq:losaw-weight}
gives the weight $w_1$ of Example~\ref{ex:bernoulli}. The law
\eqref{eq:bern-joint} is exchangeable, so $w_2=w_1$, in particular $w_1w_2=w_1^2$, and
$w_3\equiv1$. All three weights satisfy
\begin{equation}\label{eq:w-bounds}
(1+\rho)^{-1}\le w_p\le(1-\rho)^{-1},\qquad p\in\{1,2,3\}.
\end{equation}

\medskip
\noindent\emph{Step 1: null scale and mean inflation.}
For every $p$ we have $\pi^p_{t_L}=\pi^p_{t_R}=\tfrac12$. For $p=1$,
\eqref{eq:bern-joint} gives $\PP(X_2=0\mid X_1=0)=\tfrac12(1+\rho)$, so
\[
m^1_{t_L}=\E\bigl[w_1(X)^2\mid X_1=0\bigr]
=\frac{1+\rho}{2}\,(1+\rho)^{-2}+\frac{1-\rho}{2}\,(1-\rho)^{-2}
=\frac{1}{2(1+\rho)}+\frac{1}{2(1-\rho)}=\frac{1}{1-\rho^2},
\]
and identically $m^1_{t_R}=\tfrac{1}{1-\rho^2}$. By \eqref{eq:lambda},
\[
\lambda^1=\tfrac12\cdot\tfrac{1}{1-\rho^2}+\tfrac12\cdot\tfrac{1}{1-\rho^2}
=\frac{1}{1-\rho^2}=:\gamma_\rho ,
\]
and $\lambda^2=\gamma_\rho$ by exchangeability. For $p=3$, $w_3\equiv1$ gives
$m^3_{t_L}=m^3_{t_R}=1$ and $\lambda^3=1$.

The weights are bounded, so $\E[w_p(X)^2]<\infty$ and Lemma~\ref{lem:losaw-root-scaling}
applies to all three splits. It gives
\begin{equation}\label{eq:masses}
\frac{W^p_{t_L}}{N}\pto\tfrac12,\qquad \frac{W^p_{t_R}}{N}\pto\tfrac12,\qquad \frac{W^p_t}{N}\pto1,
\end{equation}
together with $Nc^p\pto m^p_{t_L}/\pi^p_{t_L}+m^p_{t_R}/\pi^p_{t_R}$ and $N\kappa^p\pto\lambda^p$.
Hence
\begin{equation}\label{eq:Nc}
Nc^1\pto\frac{4}{1-\rho^2},\qquad Nc^2\pto\frac{4}{1-\rho^2},\qquad Nc^3\pto4,
\end{equation}
\begin{equation}\label{eq:Nkappa}
N\kappa^1\pto\gamma_\rho,\qquad N\kappa^2\pto\gamma_\rho,\qquad N\kappa^3\pto1 .
\end{equation}
Theorem~\ref{thm:losaw}(i) and (ii) give
$N\,\E[\dw_t(p)\mid X_1,\ldots,X_N]\pto\sigma^2\lambda^p$. For uniform weights,
$N\kappa^p=1$ on $E^p_N$ (Remark~\ref{rem:general-weights}), so Theorem~\ref{thm:losaw}(i) gives
$\E[\widehat\Delta_t(p)\mid X_1,\ldots,X_N]=\sigma^2/N$ on $E^p_N$ for every $p$. Taking ratios gives
the conditional versions of \eqref{eq:bern-ratios}, where the first ratio equals one on
$E^1_N\cap E^3_N$. The limit $\gamma_\rho$ is strictly increasing in $\rho$ and diverges as
$\rho\uparrow1$.

The scale $N\kappa^p$ is also bounded deterministically. The two children of one split are
disjoint, so $c^p=Q^p_{t_L}/(W^p_{t_L})^2+Q^p_{t_R}/(W^p_{t_R})^2$, as in the proof of
Lemma~\ref{lem:losaw-root-scaling}. On $E^p_N$, \eqref{eq:kappa} therefore gives
\[
N\kappa^p=\frac{N}{(W^p_t)^2}\left(\frac{W^p_{t_R}\,Q^p_{t_L}}{W^p_{t_L}}+\frac{W^p_{t_L}\,Q^p_{t_R}}{W^p_{t_R}}\right).
\]
By \eqref{eq:w-bounds}, $Q^p_{t_L}\le(1-\rho)^{-1}W^p_{t_L}$, $Q^p_{t_R}\le(1-\rho)^{-1}W^p_{t_R}$ and
$W^p_t\ge N(1+\rho)^{-1}$. Hence
\begin{equation}\label{eq:kappa-bound}
0\le N\kappa^p\le\frac{N(1-\rho)^{-1}}{W^p_t}\le\frac{1+\rho}{1-\rho}
\end{equation}
on $E^p_N$, and $\kappa^p=0$ off $E^p_N$. For $p=3$ the weights equal one, and the same
computation gives $N\kappa^3=1$ on $E^3_N$.

\medskip
\noindent\emph{Step 2: weighted overlaps and residual dependence.}
Recall $u^p_i$, $c^p$ and $\omega^{p,q}$ from \eqref{eq:kappa} and \eqref{eq:overlap}.
For $A,B\in\{L,R\}$ write
$Q^{pq}_{AB}:=\sum_{i\in I^p_{t_A}\cap I^q_{t_B}}w_p(X_i)w_q(X_i)$. Expanding the product
$u^p_iu^q_i$ gives
\begin{equation}\label{eq:cross-exact}
\sum_i u^p_i u^q_i
=\frac{Q^{pq}_{LL}}{W^p_{t_L}W^q_{t_L}}+\frac{Q^{pq}_{RR}}{W^p_{t_R}W^q_{t_R}}
-\frac{Q^{pq}_{LR}}{W^p_{t_L}W^q_{t_R}}-\frac{Q^{pq}_{RL}}{W^p_{t_R}W^q_{t_L}}.
\end{equation}
Each $Q^{pq}_{AB}/N$ is a bounded sample average. By the law of large numbers,
\eqref{eq:masses} and the continuous mapping theorem, each term of $N$ times
\eqref{eq:cross-exact} converges to $4$ times the limit of the corresponding
$Q^{pq}_{AB}/N$.

\emph{Overlap of the two correlated splits.}
The cells $I^1_{t_A}\cap I^2_{t_B}$ are the four Bernoulli cells, and on each cell
$w_1w_2=w_1^2$. By \eqref{eq:bern-joint},
\[
\frac{Q^{12}_{LL}}{N},\ \frac{Q^{12}_{RR}}{N}\pto\frac{1+\rho}{4}\,(1+\rho)^{-2}=\frac{1}{4(1+\rho)},
\qquad
\frac{Q^{12}_{LR}}{N},\ \frac{Q^{12}_{RL}}{N}\pto\frac{1-\rho}{4}\,(1-\rho)^{-2}=\frac{1}{4(1-\rho)}.
\]
Hence
\[
N\sum_i u^1_i u^2_i\pto\frac{2}{1+\rho}-\frac{2}{1-\rho}=-\frac{4\rho}{1-\rho^2},
\]
and with \eqref{eq:Nc},
\begin{equation}\label{eq:omega12}
\omega^{1,2}
=\frac{N\sum_i u^1_iu^2_i}{\sqrt{Nc^1\cdot Nc^2}}
\pto\frac{-4\rho/(1-\rho^2)}{4/(1-\rho^2)}=-\rho .
\end{equation}
By Lemma~\ref{lem:losaw-gauss-rep} (iii), on $E_N$ and for every $N$, the conditional correlation
equals $(\omega^{1,2})^2$. The continuous mapping theorem and \eqref{eq:omega12} yield
\[
\Corr\!\bigl(\dw_t(1),\dw_t(2)\mid X_1,\ldots,X_N\bigr)
=\bigl(\omega^{1,2}\bigr)^2\pto\rho^2>0 .
\]
Only the square of $\omega^{1,2}$ enters, so its sign plays no role. This proves that
Losaw does \emph{not} remove the dependence between the two weighted decreases.

\emph{Overlaps with the independent split.}
For $A,B\in\{L,R\}$ let $a,b\in\{0,1\}$ be the values of $X_1$ and $X_3$ in the children
$A$ and $B$. Since $w_1(X)$ is a function of $(X_1,X_2)$, $X_3$ is independent of
$(X_1,X_2)$ and $w_3\equiv1$,
\[
\frac{Q^{13}_{AB}}{N}\pto\E\bigl[w_1(X)\1\{X_1=a\}\bigr]\,\PP(X_3=b)=\tfrac12\cdot\tfrac12=\tfrac14,
\]
where $\E[w_1(X)\1\{X_1=a\}]=\tfrac12$ is the limit in \eqref{eq:masses}. Each term of $N$
times \eqref{eq:cross-exact} therefore converges to $1$, and
\[
N\sum_i u^1_i u^3_i\pto 1+1-1-1=0 .
\]
With \eqref{eq:Nc} this gives $\omega^{1,3}\pto0$. Since $w_2=w_1$ and $(X_1,X_2)$ is
exchangeable, the same computation gives $\omega^{2,3}\pto0$.

\emph{Unweighted decreases.} With uniform weights the same computation applies, with $Q^{12}_{AB}$ replaced by the cell counts. By \eqref{eq:bern-joint} these satisfy $Q^{12}_{LL}/N,\,Q^{12}_{RR}/N\pto\tfrac14(1+\rho)$ and $Q^{12}_{LR}/N,\,Q^{12}_{RL}/N\pto\tfrac14(1-\rho)$. Hence $N\sum_i u^1_iu^2_i\pto4\rho$, $Nc^1,Nc^2\pto4$, and $\omega^{1,2}\pto\rho$.

\emph{Unconditional moments.} We write the argument for $\dw_t$. For $\widehat\Delta_t$ it is the same with $w_p\equiv1$, where $N\kappa^p=\1_{E^p_N}$ and the previous paragraph gives $\omega^{1,2}\pto\rho$.
By Theorem~\ref{thm:losaw}(i), $\E[\dw_t(p)\mid X_1,\ldots,X_N]=\sigma^2\kappa^p$, also off $E^p_N$ where both sides vanish. Since $N\kappa^p$ is bounded by \eqref{eq:kappa-bound}, \eqref{eq:Nkappa} and bounded convergence give $N\,\E[\dw_t(p)]\to\sigma^2\lambda^p$. For uniform weights, $\E[\widehat\Delta_t(p)]=\sigma^2(1-2^{1-N})/N$ for every $p$ and $N$. This gives the unconditional versions of \eqref{eq:bern-ratios}.
By Lemma~\ref{lem:losaw-gauss-rep}, on $E_N$ we have $\Var(\dw_t(p)\mid X_1,\ldots,X_N)=2\sigma^4(\kappa^p)^2$ and $\Cov(\dw_t(1),\dw_t(2)\mid X_1,\ldots,X_N)=2\sigma^4\kappa^1\kappa^2(\omega^{1,2})^2$. By \eqref{eq:kappa-bound} and the Cauchy--Schwarz inequality, $N^2$ times these conditional moments is bounded everywhere, so the contribution of $E_N^c$ vanishes. The law of total covariance, bounded convergence, \eqref{eq:Nkappa} and \eqref{eq:omega12} give
\[
N^2\Cov\bigl(\dw_t(1),\dw_t(2)\bigr)=2\sigma^4\E\bigl[N^2\kappa^1\kappa^2(\omega^{1,2})^2\bigr]+\sigma^4\Cov\bigl(N\kappa^1,N\kappa^2\bigr)\to2\sigma^4\gamma_\rho^2\rho^2,
\]
and in the same way $N^2\Var(\dw_t(p))\to2\sigma^4\gamma_\rho^2$ for $p\in\{1,2\}$. Hence $\Corr(\dw_t(1),\dw_t(2))\to\rho^2$.

\emph{Mixing with uniform weights.} Let $w:=(1-\zeta)w_1+\zeta$ with $\zeta\in[0,1]$. Since $\E[w_1(X)]=1$ and $\E[w_1(X)^2]=\gamma_\rho$, we have
\[
\frac{1}{\mathrm{rESS}(w)}=\E\bigl[w(X)^2\bigr]=1+(1-\zeta)^2(\gamma_\rho-1),
\]
which decreases strictly continuously from $\gamma_\rho=1/(1-\rho^2)$ at $\zeta=0$ to $1$ at $\zeta=1$. If $\eta>1-\rho^2$, there is therefore a unique $\zeta$ with $\mathrm{rESS}(w)=\eta$. Otherwise the weights stay unchanged. In both cases $\mathrm{rESS}(w)=\max(\eta,1-\rho^2)$. The mixed weights satisfy $\E[w(X)\mid X_1]=1$ and \eqref{eq:w-bounds}, so Theorem~\ref{thm:losaw}(ii) applies by Remark~\ref{rem:general-weights}, and \eqref{eq:kappa-bound} still holds. Since the split is balanced, \eqref{eq:lambda-ress} gives $\lambda^1=1/\max(\eta,1-\rho^2)$. As above, bounded convergence gives $N\,\E[\dw_t(1)]\to\sigma^2\lambda^1$. The same holds for $p=2$, and $w_3\equiv1$ is not affected by the mixing. Hence the second limit in \eqref{eq:bern-ratios} becomes $1/\max(\eta,1-\rho^2)$.

\medskip
\noindent\emph{Step 3: joint chi-square representation of the stump competition.}
On $E^p_N$ let $\widetilde Z_p:=\sum_iu^p_iY_i/(\sigma\sqrt{c^p})$ be the standardized contrast of
Lemma~\ref{lem:losaw-gauss-rep}, and set $\widetilde Z_p:=0$ off $E^p_N$.
Lemma~\ref{lem:losaw-gauss-rep}(ii) gives $\dw_t(p)=\sigma^2\kappa^p\widetilde Z_p^2$ on $E^p_N$.
With the conventions above,
\begin{equation}\label{eq:VN-rep}
V_{N,p}:=\frac{N}{\sigma^2}\,\dw_t(p)=N\kappa^p\,\widetilde Z_p^2
\qquad\text{everywhere, } p\in\{1,2,3\}.
\end{equation}
By (M0) and (M1), the vector $(Y_1,\dots,Y_N)$ is $\mathcal N(0,\sigma^2I_N)$ and independent
of $X_1,\dots,X_N$. The three contrasts are linear in it. Hence, conditional on
$X_1,\dots,X_N$, the vector $(\widetilde Z_1,\widetilde Z_2,\widetilde Z_3)$ is centered Gaussian on $E_N$. By
Lemma~\ref{lem:losaw-gauss-rep}(i) it has unit variances and correlation matrix
$\Omega_N:=(\omega^{p,q})_{p,q=1}^3$.

Let $\Omega_\infty$ be the correlation matrix with off-diagonal entries
$\omega^{1,2}=-\rho$ and $\omega^{1,3}=\omega^{2,3}=0$. It is nonsingular, since
$\det\Omega_\infty=1-\rho^2>0$. By Step~2 and a union bound over the finitely many entries,
$\PP\bigl(E_N\cap\{\|\Omega_N-\Omega_\infty\|>\varepsilon\}\bigr)\to0$ for every $\varepsilon>0$. The proof
of Lemma~\ref{lem:weak-limit} uses only these properties together with $\PP(E_N)\to1$.
Repeating it with $\sigma(X_1,\dots,X_N)$ in place of $\mathcal G$ and
Lemma~\ref{lem:losaw-gauss-rep} in place of Lemma~\ref{lem:gauss-rep} gives
\[
(\widetilde Z_1,\widetilde Z_2,\widetilde Z_3)\dto H=(H_1,H_2,H_3)\sim\mathcal N(0,\Omega_\infty).
\]
Under $\Omega_\infty$, the pair $(H_1,H_2)$ is bivariate standard normal with correlation
$-\rho$, and $H_3\sim\mathcal N(0,1)$ is independent of $(H_1,H_2)$.

By \eqref{eq:Nkappa} and Slutsky's lemma,
$\bigl((N\kappa^p)_p,(\widetilde Z_p)_p\bigr)\dto\bigl((\gamma_\rho,\gamma_\rho,1),H\bigr)$. The
continuous mapping theorem applied to $(k,z)\mapsto(k_pz_p^2)_p$ and \eqref{eq:VN-rep} give
\begin{equation}\label{eq:VN-limit-ex1}
V_N=(V_{N,1},V_{N,2},V_{N,3})\;\dto\;
V:=(\gamma_\rho H_1^2,\;\gamma_\rho H_2^2,\;H_3^2).
\end{equation}

\medskip
\noindent\emph{Step 4: from selection to a ratio of expectations.}
Let $\tau$ and $\xi$ be as in the proof of Theorem~\ref{prop:ratio-increasing-in-rho}. So
$\xi\sim\mathrm{Unif}[0,1]$ is independent of the data, and the stump selects
$p^*_N:=\tau(A_N,\xi)$ with $A_N:=\arg\max_{p}\dw_t(p)$. At the root $n_t/N=1$, so
\eqref{eq:tree-losaw-mdi} gives $\MDIlo(r)=\dw_t(p^*_N)\,\1\{p^*_N=r\}$ for
$r\in\{1,2,3\}$. We show that the limit
\[
  f^{\mathrm{Losaw}}(\rho):=\lim_{N\to\infty}\frac{\E[\MDIlo(3)]}{\E[\MDIlo(1)]}
\]
exists for every $\rho\in(0,1)$ and that $f^{\mathrm{Losaw}}(\rho)\to0$ as $\rho\uparrow1$.
As in the proof of Theorem~\ref{prop:ratio-increasing-in-rho}, define for $y\in\R^3$ and
$x\in[0,1]$
\[
\Psi_r(y,x):=\Bigl(\max_p y_p\Bigr)\,\1\Bigl\{\tau\bigl(\arg\max_p y_p,\,x\bigr)=r\Bigr\}.
\]
Since $\arg\max_pV_{N,p}=A_N$, we have $\frac{N}{\sigma^2}\MDIlo(r)=\Psi_r(V_N,\xi)$. The
proof of Theorem~\ref{prop:ratio-increasing-in-rho} shows that the discontinuity set of $\Psi_r$ is
contained in
\[
D:=\bigl\{(y,x)\in\R^3\times[0,1]:\ \arg\max_p y_p\text{ is not unique}\bigr\}.
\]
The limit has no ties, since $H_1\mp H_2$ have the positive variances $2(1\pm\rho)$ and
$H_3$ is continuous and independent of $(H_1,H_2)$. Hence $V$ has an almost surely unique
maximal coordinate. Since $\xi$ is independent of $V_N$, we have
$(V_N,\xi)\dto(V,\xi)$, and $\PP((V,\xi)\in D)=0$. The mapping theorem gives
\[
\frac{N}{\sigma^2}\,\MDIlo(r)\dto\Psi_r(V,\xi)=V_r\,\1\{V_r>V_q\ \forall q\ne r\}
\quad\text{almost surely.}
\]

By \eqref{eq:VN-rep} and \eqref{eq:kappa-bound},
$0\le\Psi_r(V_N,\xi)\le\frac{1+\rho}{1-\rho}\sum_{p=1}^3\widetilde Z_p^2$.
By Lemma~\ref{lem:losaw-gauss-rep}(i), $\widetilde Z_p$ is conditionally $\mathcal N(0,1)$ on $E^p_N$ and
$\widetilde Z_p=0$ off $E^p_N$. The bound in the proof of Theorem~\ref{thm:null-mdi-perfect-block}
therefore shows that $\bigl(\frac{N}{\sigma^2}\MDIlo(r)\bigr)_N$ is bounded in $L^2$, hence uniformly
integrable. By \cite[Theorem~3.5]{billingsleyConvergenceProbabilityMeasures1999},
\[
\frac{N}{\sigma^2}\,\E\bigl[\MDIlo(r)\bigr]\longrightarrow
\mu^{\mathrm{Losaw}}_r:=\E\bigl[V_r\,\1\{V_r>V_q\ \forall q\ne r\}\bigr].
\]
We have $\mu^{\mathrm{Losaw}}_1>0$, since $V_1>V_3\ge0$ when $H$ lies in the open set
$\{z\in\R^3:z_1^2>z_2^2,\ \gamma_\rho z_1^2>z_3^2\}\ni(1,0,0)$, which happens with
positive probability because $\Omega_\infty$ is nonsingular. Hence $\E[\MDIlo(1)]>0$ for
all large $N$, the factor $\sigma^2/N$ cancels in the ratio, and
\begin{equation}\label{eq:RUC}
f^{\mathrm{Losaw}}(\rho)
=\frac{\mu^{\mathrm{Losaw}}_3}{\mu^{\mathrm{Losaw}}_1}
=\frac{\E\bigl[H_3^2\,\1\{H_3^2>\gamma_\rho H_1^2,\;H_3^2>\gamma_\rho H_2^2\}\bigr]}
{\gamma_\rho\,\E\bigl[H_1^2\,\1\{H_1^2>H_2^2,\;\gamma_\rho H_1^2>H_3^2\}\bigr]} .
\end{equation}
In particular, the limit defining $f^{\mathrm{Losaw}}(\rho)$ exists for every
$\rho\in(0,1)$.

\medskip
\noindent\emph{Step 5: the limit $\rho\uparrow1$.}  Let $\rho\uparrow1$, so $\gamma_\rho\to\infty$.
The numerator of \eqref{eq:RUC} is at most $\E[H_3^2]=1$. By exchangeability of
$(H_1,H_2)$ and $\Pb(|H_1|=|H_2|)=0$, $\E[H_1^2\1\{|H_1|>|H_2|\}]=\frac12\E[\max\{H_1^2,H_2^2\}]\ge\frac12$.
Put $h(a):=\E\bigl[H_1^2\1\{|H_3|\ge\sqrt a\,|H_1|\}\bigr]$. The law of $(H_1,H_3)$ is
$\mathcal N(0,I_2)$ for every $\rho$ and $H_1\ne0$ almost surely, so dominated
convergence gives $h(a)\to0$ as
$a\to\infty$. Hence $\mu^{\mathrm{Losaw}}_1\ge\gamma_\rho\bigl(\frac12-h(\gamma_\rho)\bigr)$
and, for $\rho$ close to one,
\[
  0\le f^{\mathrm{Losaw}}(\rho)\le\frac{1}{\gamma_\rho\bigl(\frac12-h(\gamma_\rho)\bigr)}
  \longrightarrow0 .
\]
\end{proof} 
 
\end{document}